\documentclass{article}

\usepackage[preprint]{neurips_2026}

\usepackage[utf8]{inputenc}
\usepackage[T1]{fontenc}
\usepackage{hyperref}
\usepackage{url}

\usepackage{enumitem}

\usepackage{microtype}

\usepackage{amsmath}
\usepackage{amssymb}
\usepackage{amsthm}
\usepackage{mathtools}
\usepackage{bm}

\usepackage{tikz,xcolor,amssymb}
\usetikzlibrary{arrows.meta,positioning,shapes.multipart,calc,fit}

\usepackage{graphicx}
\usepackage{booktabs}
\usepackage{adjustbox}
\usepackage{xspace}
\usepackage{tcolorbox}
\usepackage{float}
\usepackage{longtable}

\newtheorem{theorem}{Theorem}
\newtheorem{proposition}{Proposition}
\newtheorem{lemma}{Lemma}
\newtheorem{corollary}{Corollary}

\theoremstyle{remark}
\newtheorem{remark}{Remark}

\newtcolorbox{takeaway}{
  colback=blue!4!white,
  colframe=blue!45!black,
  boxrule=0.5pt,
  arc=1.5pt,
  left=4pt,
  right=4pt,
  top=2pt,
  bottom=2pt,
  fontupper=\small,
  before skip=6pt,
  after skip=8pt
}
\allowdisplaybreaks

\newcommand{\CA}{figures/cifar10_2class}

\newcommand{\VT}{figures/cifar10_2class_vit}
\newcommand{\GS}{figures/gpt2_pretrained}
\newcommand{\VTT}{figures/cifar10_3class_vit}
\newcommand{\RN}{figures/cifar100_resnet}
\newcommand{\nf}{c_0}

\usepackage{subcaption}

\usepackage{colortbl}
\definecolor{matchrow}{RGB}{222,234,250}

\usepackage[normalem]{ulem}
\usepackage{soul}
\usepackage{xcolor}

\IfFileExists{\VT/numbers.tex}{

\newcommand{\VitRatio}{3.2}

}{}
\IfFileExists{\VTT/numbers.tex}{

}{}
\IfFileExists{\GS/numbers.tex}{

\newcommand{\GptSeqGraftF}{15.3}

\newcommand{\GptSeqGraftLearn}{73.1}

\newcommand{\GptSeqAdamF}{29.9}

}{}

\usepackage{multirow}
\definecolor{softpurple}{RGB}{190,220,240}

\providecommand{\VitRatio}{\chk{XX}}

\providecommand{\GptSeqGraftF}{\chk{XX}}
\providecommand{\GptSeqGraftLearn}{\chk{XX}}

\providecommand{\GptSeqAdamF}{\chk{XX}}

\newcommand{\fig}[2]{%
  \IfFileExists{#1}{%
    \includegraphics[width=#2]{#1}%
  }{%
    {\setlength{\fboxsep}{0pt}%
    \fbox{\parbox[c][\dimexpr #2*6/10\relax][c]
    {\dimexpr #2-0.8pt\relax}{%
      \centering\scriptsize
      [Figure placeholder]\\
      \nolinkurl{#1}%
    }}}%
  }%
}

\newcommand{\tab}[1]{%
  \IfFileExists{#1}{%
    \input{#1}%
  }{%
    \fbox{\parbox[c][1.5cm][c]{0.9\columnwidth}{%
      \centering\small
      missing: \texttt{\detokenize{#1}}%
    }}%
  }%
}

\newcommand{\draftcolor}{black}
\providecommand{\mathcolor}[2]{{\color{#1}#2}}
\newcommand{\ntblack}{black}
\ifx\draftcolor\ntblack
  \newcommand{\nt}[1]{#1}
\else
  \newcommand{\nt}[1]{\mathcolor{\draftcolor}{#1}}
\fi

\newcommand{\mat}[1]{\bm{#1}}
\newcommand{\vct}[1]{\bm{#1}}
\newcommand{\tp}{\top}

\newcommand{\R}{\nt{\mathbb{R}}}

\newcommand{\Id}{\nt{\mathbf{I}}}

\newcommand{\tr}{\nt{\operatorname{tr}}}

\newcommand{\diag}{\nt{\operatorname{diag}}}
\newcommand{\polar}{\nt{\operatorname{polar}}}
\newcommand{\lmin}{\nt{\lambda_{\min}}}
\newcommand{\pow}{\nt{q}}

\DeclarePairedDelimiter{\norm}{\lVert}{\rVert}
\NewDocumentCommand{\frob}{o m}{\IfNoValueTF{#1}{\norm{#2}}{\norm[#1]{#2}}_{F}}
\NewDocumentCommand{\spec}{o m}{\IfNoValueTF{#1}{\norm{#2}}{\norm[#1]{#2}}_{2}}
\newcommand{\nuc}[1]{\norm{#1}_{*}}
\newcommand{\LRnorm}[1]{\norm{#1}_{\StatL,\StatR}}

\newcommand{\innerF}[2]{\langle #1,#2\rangle_{F}}
\newcommand{\inp}{\nt{\vct{x}}}

\newcommand{\logit}{\nt{f}}
\newcommand{\loss}{\nt{\ell}}
\newcommand{\WeightMat}{\nt{\mat{W}}}
\newcommand{\outdim}{\nt{m}}
\newcommand{\indim}{\nt{n}}
\newcommand{\act}{\nt{\vct{a}}}
\newcommand{\preact}{\nt{\vct{z}}}
\newcommand{\outsig}{\nt{\vct{\delta}}}
\newcommand{\Grad}{\nt{\mat{G}}}

\newcommand{\LeftSing}{\nt{\mat{U}}}
\newcommand{\RightSing}{\nt{\mat{V}}}
\newcommand{\SingMat}{\nt{\mat{\Sigma}}}
\newcommand{\sing}{\nt{\sigma}}

\newcommand{\step}{\nt{t}}
\newcommand{\lr}{\nt{\eta}}
\newcommand{\Step}{\nt{\mat{\Delta}}}
\newcommand{\dW}{\Step\WeightMat}
\newcommand{\StatL}{\nt{\mat{L}}}
\newcommand{\StatR}{\nt{\mat{R}}}
\newcommand{\ShExp}{\nt{p}}
\newcommand{\damp}{\nt{\epsilon}}

\newcommand{\EigVec}{\nt{\mat{Q}}}

\newcommand{\eigL}{\nt{\lambda}}
\newcommand{\eigR}{\nt{\gamma}}
\newcommand{\EigMatL}{\nt{\mat{\Lambda}}}
\newcommand{\EigMatR}{\nt{\mat{\Gamma}}}

\newcommand{\Gradmode}{\nt{\widetilde{\mat{G}}}}
\newcommand{\Jacmode}{\nt{\widetilde{\mat{J}}}}
\newcommand{\Stepmode}{\nt{\widetilde{\mat{\Delta}}}}

\newcommand{\statscale}{\nt{\tau}}
\newcommand{\StatLbar}{\nt{\bar{\mat{L}}}}
\newcommand{\StatRbar}{\nt{\bar{\mat{R}}}}

\newcommand{\old}{\mathrm{old}}

\newcommand{\Acc}{\nt{A}}
\newcommand{\Forget}{\nt{F}}

\newcommand{\Jac}{\nt{\mat{J}}}
\newcommand{\Jold}{\Jac_{\old}}
\newcommand{\yold}{\logit_{\old}}
\newcommand{\dold}{\outsig_{\old}}
\newcommand{\progress}{\nt{\nu}}

\newcommand{\GenX}{\nt{\mat{X}}}
\newcommand{\GenY}{\nt{\mat{Y}}}
\newcommand{\GenA}{\nt{\mat{A}}}
\newcommand{\GenB}{\nt{\mat{B}}}

\newcommand{\Proj}{\nt{\mat{P}}}
\newcommand{\lsv}{\nt{\vct{u}}}
\newcommand{\rsv}{\nt{\vct{v}}}

\newcommand{\GenM}{\nt{\mat{M}}}

\newcommand{\GenXel}{\nt{X}}
\newcommand{\GenYel}{\nt{Y}}
\newcommand{\Gradmodeel}{\nt{\widetilde{G}}}
\newcommand{\Jacmodeel}{\nt{\widetilde{J}}}
\newcommand{\Stepmodeel}{\nt{\widetilde{\Delta}}}

\newcommand{\FMINST}{\texttt{Fashion-MNIST}\xspace}
\newcommand{\cifarTEN}{\texttt{CIFAR-10}\xspace}
\newcommand{\cifarHUN}{\texttt{CIFAR-100}\xspace}
\newcommand{\resnet}{ResNet-18\xspace}
\newcommand{\gptTWO}{GPT-2\xspace}

\newcommand{\GenC}{\mat{C}}
\newcommand{\gmin}{\mathcolor{\draftcolor}{\gamma_{\min}}}        
\newcommand{\gmax}{\mathcolor{\draftcolor}{\gamma_{\max}}}     

\providecommand{\lmax}{\nt{\lambda_{\max}}}

\providecommand{\lmax}{\nt{\lambda_{\max}}}

\title{How Optimizer State Shapes Forgetting?}

\title{Optimizer State as Implicit Protection in Continual Learning}

\title{Optimizer State as Implicit Protection Against Catastrophic Forgetting}

\author{
  \textbf{Pegah Golestaneh} \qquad
  \textbf{Simon Lucey} \qquad
  \textbf{Hemanth Saratchandran} \\
  Australian Institute for Machine Learning, Adelaide University \\
  \texttt{\{pegah.golestaneh,~simon.lucey,~hemanth.saratchandran\}@adelaide.edu.au}
}

\begin{document}
\maketitle

\begin{abstract}
Continual learning methods typically limit forgetting through explicit mechanisms such as replay, regularization, or gradient projection. Many optimizers, however, already keep a state built from past gradients. We ask whether this state can itself provide memory across tasks. We revisit Shampoo in its original form, which sums matrix-valued gradient statistics over all steps and applies the preconditioned step without rescaling it to match another optimizer. We call it Ungrafted Shampoo. Practical Shampoo later replaced the sum with an exponential moving average (EMA) and added this rescaling, known as grafting, for faster single-task training. Using a first-order analysis of old-task outputs, we show that the accumulated statistics of Ungrafted Shampoo suppress updates along directions that received much gradient energy in the past. Under sum accumulation, this protection cannot weaken for a fixed old-task Jacobian, whereas under EMA accumulation it can decay over time. We also derive a lower bound on first-order progress, showing that Shampoo can still make progress along directions with little accumulated gradient energy. Across multilayer perceptrons, a Vision Transformer, a \resnet, and a pretrained GPT-2 model, Ungrafted Shampoo consistently forgets less than Muon and AdamW. By modifying Shampoo's state directly, we show that both the overall size of its updates (scale) and their direction-dependent weighting (geometry) contribute to retention. We further show that a compressed optimizer state that retains only a small number of leading directions and the exact trace largely preserves this protection. These results suggest that, in continual learning, the original form of Shampoo keeps a protection that later heuristics weaken, and that accumulated optimizer state can act as an implicit cross-task memory.
\end{abstract}

 \begin{figure}[t]
 \centering
 \fig{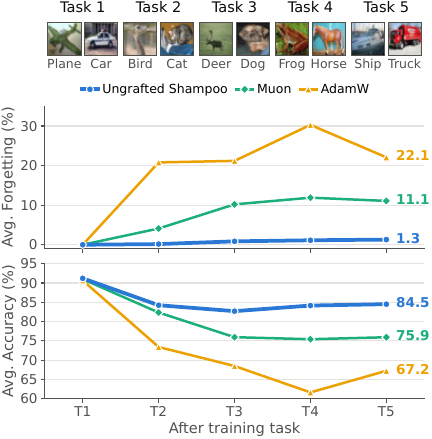}{0.6\textwidth}
\caption{We revisit Shampoo in its original form, without EMA statistics or grafting, and find that its accumulated state protects earlier tasks in continual learning. (Top) On Split \cifarTEN (MLP, five tasks of two classes; example test images above), Ungrafted Shampoo forgets $1.3\%$ of the earlier tasks by the end, compared with $11.1\%$ for Muon and $22.1\%$ for AdamW. (Bottom) Average accuracy over the tasks seen so far. Curves are means over three seeds.}
\label{fig:teaser}
\end{figure}

\section{Introduction}
\label{sec:intro}

When neural networks are trained sequentially on multiple tasks, they can substantially forget previously acquired knowledge \citep{mccloskey1989catastrophic,french1999catastrophic,delange2022continual}. A central challenge in continual learning is to retain knowledge from earlier tasks while learning new ones, a balance between stability and plasticity \citep{parisi2019continual,wang2024comprehensive}. Most existing approaches address this challenge through explicit mechanisms, such as penalizing changes to parameters important to earlier tasks \citep{kirkpatrick2017overcoming,zenke2017continual}, using stored examples to constrain updates \citep{lopez2017gradient}, or projecting updates away from directions associated with earlier tasks \citep{farajtabar2020orthogonal,saha2021gradient}. Beyond these explicit mechanisms, forgetting also depends on the training procedure itself~\citep{mirzadeh2020understanding}. Among the choices involved in training, the optimizer is particularly relevant to our study. Optimizers are typically designed and evaluated for their effectiveness in learning the current task~\citep{duchi2011adaptive,kingma2015adam,martens2015optimizing,gupta2018shampoo,anil2020scalable}, yet the updates they produce can also affect performance on earlier tasks.

Recent work suggests that optimizer choice can affect forgetting in continual learning \citep{pascanu2025optimizers}. In this context, Muon, which has attracted interest for efficient large-scale training \citep{jordan2024muon,liu2025muon}, has also been studied in terms of its update geometry and its role in continual learning \citep{muoninterference,sincari2026muon,lu2026muonogd}. These works primarily focus on the geometry of current-task updates, rather than the role of accumulated gradient history in shaping subsequent updates and forgetting. We discuss this line of work in more detail in Section~\ref{sec:rel_work}. This distinction motivates examining optimizers that retain gradient statistics across tasks, where updates on a new task can depend on gradients observed during earlier tasks.  Shampoo and Muon provide a useful contrast for studying this difference. In an idealized memoryless setting, Shampoo with exponent $1/4$ reduces to the same polar-factor update direction underlying Muon \citep{bernstein2024old}. Shampoo keeps two matrix-valued statistics, $\StatL_t$ and $\StatR_t$, which accumulate gradient information over the training trajectory~\citep{gupta2018shampoo,shi2023distributed}, whereas Muon has no analogous accumulated matrix-valued state. This motivates our central question:
\begin{center}
\emph{What does accumulated matrix-valued optimizer state add beyond the spectral geometry of the current update?}
\end{center}

 \begin{figure}[t]
 \centering
 \fig{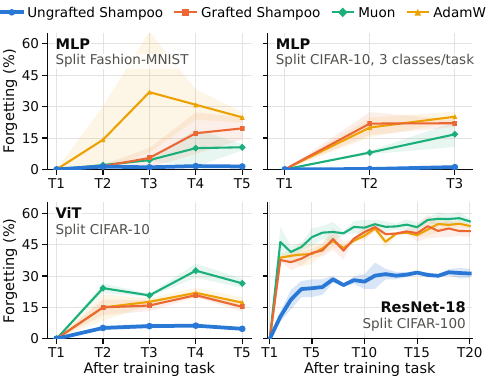}{0.6\textwidth}
\caption{Forgetting of the earlier tasks after training each task, for four experimental settings trained from scratch (lower is better). Each optimizer is shown at the learning rate of the main comparison, with the mean over three seeds and the standard deviation as a shaded band. In all four settings, Ungrafted Shampoo forgets markedly less than the other optimizers.}
\label{fig:Forget_scratch}
\end{figure}

We study this question using Shampoo in its original form~\citep{gupta2018shampoo}, which sums its statistics over all steps and carries them across task boundaries. It also applies the preconditioned step without rescaling it to the step size of another optimizer. We call it \emph{Ungrafted Shampoo}. Practical implementations later added two heuristics for faster single-task training: exponential moving average (EMA) statistics~\citep{shi2023distributed,eschenhagen2025purifying} and grafting, which rescales each step to the norm of the Adam step~\citep{agarwal2020disentangling,anil2020scalable}. We call this common configuration \emph{Grafted Shampoo}.

 We show that the accumulated statistics shape the Shampoo update through two channels. The \emph{scale} channel sets the overall size of the update, and the \emph{geometry} channel weights directions according to the history-dependent, anisotropic structure of the statistics (Section~\ref{sec:channels}). Grafting replaces the scale, and EMA statistics change both channels, so Grafted Shampoo differs from Ungrafted Shampoo in both. As is common in practice, our Grafted Shampoo also uses momentum. \textbf{Our theory and experiments indicate that, in continual learning, these changes increase forgetting relative to the original form}. We also compare with AdamW~\citep{loshchilov2019decoupled}, an element-wise adaptive method, and with AdaGrad~\citep{duchi2011adaptive}, which accumulates a diagonal state. Finally, we modify Shampoo's own state to isolate the effects of accumulated history, scale, and geometry (Section~\ref{sec:state}).
Figure~\ref{fig:teaser} shows that, on Split \cifarTEN, Ungrafted Shampoo forgets much less than Muon and AdamW. It learns each new task about as well as they do (Figure~\ref{fig:acccifar}), so it also keeps a higher average accuracy. This pattern holds across the other settings we study. Figure~\ref{fig:Forget_scratch} shows four settings trained from scratch: multilayer perceptrons (MLPs) on Split \FMINST{} and Split \cifarTEN with three classes per task, a Vision Transformer (ViT) on Split \cifarTEN, and a \resnet{} on twenty Split \cifarHUN{} tasks. In all four, the curve of Ungrafted Shampoo (blue, circles) stays below the others throughout the task sequence; it forgets much less than Muon, AdamW, and Grafted Shampoo~(Section~\ref{sec:exp} and Appendix~\ref{app:experiments}). For a pretrained \gptTWO fine-tuned on five text-classification datasets, it forgets $12.5$--$13.9$ points, compared with $21.7$--$24.1$ for Muon and $29.9$ for AdamW (see Appendix~\ref{app:gpt2}).

To understand the mechanism behind this retention advantage, we use a first-order Taylor expansion to analyze how a new-task update changes the outputs on a previously learned task. For Ungrafted Shampoo, this change is weighted by the accumulated statistics. The gradients of an earlier task lie largely along the directions that its outputs depend on, so these directions accumulate much gradient energy. Ungrafted Shampoo damps later updates along them, and the outputs of earlier tasks change less when new tasks are learned.

 Our main contributions are as follows:
 \begin{enumerate}\itemsep1pt
 \item \textbf{Optimizer memory as protection.}
 We show that, under sum accumulation, the protection that Ungrafted Shampoo's accumulated state gives to previously used directions cannot weaken as later gradients are added, providing a mechanism for its reduced forgetting (Theorem~\ref{thm:persistent}). We further address changes in the old-task Jacobian through a Jacobian-drift bound (Corollary~\ref{cor:drift}).
 \item \textbf{Scale and geometry of accumulated optimizer state.}
 We decompose Shampoo's accumulated state into a \emph{scale channel}, which controls the update magnitude, and a \emph{geometry channel}, which controls its direction through the anisotropic structure of the statistics (Section~\ref{sec:channels}). We show that removing the geometry channel while preserving the scale channel, or replacing the sum with an EMA, increases forgetting (Proposition~\ref{cor:ema}, Section~\ref{sec:state}).

 \item \textbf{Explaining optimizer-dependent forgetting.}
Our theoretical analysis offers an explanation for why Ungrafted Shampoo forgets less, and we show empirically that this advantage extends across architectures and learning regimes. More broadly, it also helps explain the greater forgetting of Muon and Grafted Shampoo by identifying which protective components of Shampoo's accumulated state they do not retain (Sections~\ref{sec:theory} and~\ref{sec:exp}).

\item \textbf{Compressed optimizer memory.}
We show that retaining a small number of \textbf{leading
directions} of the accumulated statistics together
with the \textbf{exact traces of the full accumulated statistics} largely preserves the
retention advantage of Ungrafted Shampoo across
architectures (Section~\ref{sec:lowrank}).
This suggests that the protection provided by
optimizer memory does not require storing the
full matrix-valued statistics.
 \end{enumerate}


\section{Related Work}\label{sec:rel_work}
Our work connects to three related directions, discussed in the following.

\paragraph{Optimizers and forgetting.}
\citet{pascanu2025optimizers} argue that different optimizers can induce different biases and effective model behavior, with consequences for catastrophic forgetting. Recent work on Muon has examined its behavior in continual learning from several perspectives: \citet{muoninterference} write the interference of an update with another task as its inner product with the Jacobian of that task's outputs, bound it by the spectral norm of the update, and argue that Muon reduces interference because it controls this norm by construction; \citet{sincari2026muon} relate continual-learning behavior to the distribution of update energy across singular directions; and \citet{lu2026muonogd} formulate Muon-based updates under spectral-norm geometry while enforcing orthogonality to directions associated with previous tasks. The Muon-focused studies largely emphasize the properties of the update taken on the current task. Our work, instead, asks how the information accumulated by the optimizer before that update can affect retention. For Shampoo, we derive both an exact expression, in which the contribution of each direction is reduced according to its accumulated gradient energy, and an upper bound whose history-dependent factor cannot increase when the statistics are summed (Theorem~\ref{thm:persistent}). Unlike a bound in terms of the current update alone, these results depend on the history of the optimizer, which helps explain why Ungrafted Shampoo and Muon behave differently in continual learning.

\paragraph{Optimizer state in continual learning.}
Several works have considered how optimizer state or information from earlier tasks can influence subsequent learning. Natural continual learning \citep{kao2021natural} combines a Bayesian weight regularizer with a Kronecker-factored preconditioner constructed from earlier tasks. \citet{kang2024continual} use Adam's diagonal second moments in continual learning and note that EMA gradually removes information contributed by earlier tasks. Related work on Adam's first-moment state finds that momentum history can itself contribute to forgetting \citep{ruscio2026step}. Our setting considers a different form of optimizer memory: Ungrafted Shampoo uses no momentum, and its accumulated statistics are matrix-valued and two-sided rather than diagonal. This memory is inherent to the optimizer state and builds up during training, rather than being introduced through an additional continual-learning mechanism.

\paragraph{Accumulated Shampoo statistics.}
 Recently, \citet{clarifyingshampoo} characterized accumulated Shampoo as a Muon-like matrix-sign update together with left- and right-side adaptation matrices induced by Shampoo's accumulated preconditioners. We consider a different consequence of this accumulated state: how it affects the retention of previously learned tasks as the model learns new tasks sequentially.


To the best of our knowledge, prior work has not combined a theoretical and an empirical characterization of accumulated matrix-valued optimizer state as a mechanism governing forgetting in continual learning, nor connected its scale and history-dependent geometry directly to the preservation of previously learned functions.


\section{Setting and Preliminaries}
\label{sec:setting}
We consider task-incremental learning~\citep{vandeven2019three}, in which tasks arrive one after another and the network consists of shared layers followed by a separate linear head for each task. A task is a classification problem over its own classes, and we minimize the standard cross-entropy loss. During training, only the current head receives gradients, and old heads remain frozen. After introducing the notation and the optimizer, we define two first-order quantities used throughout the paper: interference with a previously learned task and progress on the current task.

 \paragraph{Notation.} We write $\Grad_{\step}$ for the minibatch gradient at step $\step$ (or $\Grad$ when the step is clear), $\lr>0$ for the learning rate and $\dW_{\step}$ for the update at step $\step$. We use $\innerF{\GenX}{\GenY}=\tr(\GenX^{\tp}\GenY)$, the Frobenius norm $\frob{\cdot}$, the nuclear norm $\nuc{\cdot}$ (the sum of the singular values), the polar factor $\polar(\Grad)=\LeftSing\RightSing^{\tp}$ of $\Grad=\LeftSing\SingMat\RightSing^{\tp}$, and the $k\times k$ identity matrix $\Id_k$; the full notation is given in Appendix~\ref{app:geometry}.

\paragraph{One shared layer.} Our analysis focuses on a single shared weight matrix $\WeightMat\in\R^{\outdim\times\indim}$ of the network. In our MLP, the shared layers are the three hidden weight matrices, and $\WeightMat$ stands for any one of them. On an input $\inp$, this layer receives the activation $\act(\inp)\in\R^{\indim}$ from the previous layer and computes the pre-activation $\preact=\WeightMat\act(\inp)\in\R^{\outdim}$. We write $\loss(\inp;\WeightMat)$ for the loss on this sample, viewed as a function of $\WeightMat$ with all other parameters held fixed. By the chain rule, its gradient is
\begin{equation}
\Grad(\inp)=\nabla_{\WeightMat}\loss(\inp;\WeightMat)
=\outsig_{\loss}(\inp)\,\act(\inp)^{\tp}\,,~
\outsig_{\loss}=\frac{\partial\loss}{\partial\preact}\in\R^{\outdim}\,.
\label{eq:grad}
\end{equation}
Accordingly, every per-sample gradient is a rank-one matrix given by the outer product of the backpropagated error $\outsig_{\loss}$ and the input activation $\act$.
\begin{remark}
  This description does not depend on the surrounding architecture; it only requires a layer that acts linearly on its input. When a layer is applied at several positions of the same sample, as in a transformer block, its gradient and the Jacobian of a scalar output are sums of such rank-one terms.
\end{remark}

We study Ungrafted Shampoo with sum accumulation, which at the current step $\step$ keeps
\begin{equation}
\StatL_t=\damp\Id_m+\sum_{s\le t}\Grad_s\Grad_s^{\tp},\qquad
\StatR_t=\damp\Id_n+\sum_{s\le t}\Grad_s^{\tp}\Grad_s\,,
\label{eq:stats}
\end{equation}
and applies
\begin{equation}
\dW_t=-\lr\StatL_t^{-\ShExp}\Grad_t\StatR_t^{-\ShExp},\qquad \ShExp=1/4\,.
\end{equation}
The statistics are summed over all steps, carried across task boundaries and never reset, so they contain gradient information from earlier tasks; we call them \emph{persistent}. Grafted Shampoo keeps the direction of each Shampoo step but rescales it to the norm of the Adam update (Appendix~\ref{app:details}). With the optimizer update specified, we next examine its first-order effect on the current task before turning to its effect on previously learned tasks.

\paragraph{First-order progress on the current task.} Let $\bar\loss(\WeightMat)$ be the average of $\loss(\inp;\WeightMat)$ over the current minibatch, so that $\Grad=\nabla_{\WeightMat}\bar\loss(\WeightMat)$. A step $\dW$ gives the first-order change

\begin{equation}
\bar\loss(\WeightMat+\dW)-\bar\loss(\WeightMat)
=
\innerF{\Grad}{\dW}
+
O\bigl(\frob{\dW}^2\bigr)\,.
\end{equation}

When the step decreases the current loss to first order, we denote the corresponding first-order progress by

\begin{equation}
\progress
\coloneqq
-\innerF{\Grad}{\dW}
=
\innerF{\Grad}{-\dW}\,,
\end{equation}
which is positive. We use this quantity later to compare how Muon and Ungrafted Shampoo make progress on the current task (the paragraph on plasticity in Section~\ref{subsec:plasticity}). 

\paragraph{First-order interference with an old task.} To measure the effect of the same step $\dW$ on a previously learned task, we consider an old-task input $\inp_{\old}$ and a logit $\yold(\inp_{\old};\WeightMat)$ of its frozen head, viewed as a function of the shared matrix $\WeightMat$ while all other parameters are held fixed. Its Jacobian with respect to this layer is
\begin{equation}
\Jold=\nabla_{\WeightMat}\yold(\inp_{\old};\WeightMat)
=\dold\,\act(\inp_{\old})^{\tp}\,,
\end{equation}
where $\dold=\partial\yold/\partial\preact$ is the backpropagated signal of the old logit. Using a first-order Taylor approximation around $\WeightMat$, the same step $\dW$ changes the old output by
\begin{equation}
\begin{split}
&\yold(\inp_{\old};\WeightMat+\dW)-\yold(\inp_{\old};\WeightMat)\\
&\qquad=\innerF{\dW}{\Jold}+O\bigl(\frob{\dW}^2\bigr)\,.
\end{split}
\label{eq:interference}
\end{equation}
We use $\innerF{\dW}{\Jold}$ to quantify first-order interference with the old-task Jacobian, following related first-order analyses of interference in continual learning \citep{farajtabar2020orthogonal,muoninterference}. The old-task Jacobian has the same rank-one structure as the per-sample gradient. In particular,
\begin{equation}
\begin{gathered}
\Grad(\inp)\Grad(\inp)^{\tp}
=\norm{\act}^2\,\outsig_{\loss}\outsig_{\loss}^{\tp}\,,\\
\Grad(\inp)^{\tp}\Grad(\inp)
=\norm{\outsig_{\loss}}^2\,\act\act^{\tp}\,.
\end{gathered}
\end{equation}

Therefore, for a single sample, $\StatL$ accumulates output-side directions and $\StatR$ accumulates input-side directions, which are exactly the two factors of $\Jold$. For minibatch gradients, the gradient is a sum of rank-one terms, so the corresponding left and right statistics also contain cross-sample contributions. The single-sample factorization therefore provides the clearest view of the geometric connection underlying the analysis below.

\section{Optimizer Memory and Interference: Theoretical Analysis}
\label{sec:theory}
In this section, we analyze how accumulated optimizer state affects interference with earlier tasks and progress on new ones. We first relate memoryless Shampoo to Muon and show how persistent statistics protect the directions used by earlier tasks (Section~\ref{sec:persist}). We then describe the history-weighted geometry behind this protection and the plasticity it leaves (Section~\ref{sec:twonorms}), and finally separate the scale and geometry channels and examine how an EMA changes them (Section~\ref{sec:channels}).\footnote{Throughout this paper, \emph{memory} refers to optimizer history retained in its state, not to model capacity or computational memory.}

\subsection{From Memoryless to Persistent Shampoo}
We compare Shampoo with and without accumulated statistics. Without them, Shampoo reduces to the update direction of Muon; with them, its factors carry gradient information from earlier tasks, which protects the directions used by those tasks.

\label{sec:persist}
\paragraph{Without memory, Shampoo recovers Muon.} Let
$\Grad=\LeftSing\SingMat\RightSing^{\tp}$ be the compact singular value decomposition of the current gradient. If Shampoo's statistics contain
only the current gradient and $\damp=0$, then, using pseudo-inverse
fractional powers on the support of $\Grad$,
\begin{equation}
(\Grad\Grad^{\tp})^{-1/4}\Grad(\Grad^{\tp}\Grad)^{-1/4}
=
\polar(\Grad)\,.
\label{eq:memoryless}
\end{equation}
Thus, memoryless Shampoo with exponent $1/4$ recovers the polar-factor
direction used by Muon \citep{bernstein2024old}. In this idealized
comparison, the main difference lies in \textbf{Shampoo's accumulated matrix-valued state carried across optimization steps}.

\paragraph{Persistent historical protection.} With accumulated statistics, Shampoo's left and right factors contain gradients from previous tasks. Recall from Equation~\eqref{eq:interference} that the first-order interference of a new-task step with an old task is measured by $\innerF{\dW}{\Jold}$. In Section~\ref{sec:setting}, $\Jold$ is the rank-one Jacobian of one old-task output on one sample, and it changes as the network is trained. The following theorem shows how Shampoo's persistent state enters this quantity and how the corresponding protection evolves under sum accumulation. It is stated for an arbitrary fixed matrix $\Jac$ of the same shape as $\WeightMat$, and the rank-one case is recovered in Appendix~\ref {app:rankres}.
\begin{theorem}[Persistent protection of fixed historical directions]
\label{thm:persistent}
Let $\Jac\in\R^{m\times n}$ be any fixed matrix of the same shape as $\WeightMat$, for example an old-task Jacobian evaluated at a fixed step, or the gradient of a scalar old-task objective with respect to $\WeightMat$. Let $0<\ShExp\le1/2$, and let Shampoo use the sum-accumulated statistics in Equation~\eqref{eq:stats}. At a given step $t$,
\begin{equation}
\StatL_t=\EigVec_{\StatL}\diag(\eigL_i)\EigVec_{\StatL}^{\tp},
\qquad
\StatR_t=\EigVec_{\StatR}\diag(\eigR_j)\EigVec_{\StatR}^{\tp}\,,
\end{equation}
where $i=1,\ldots,m$ and $j=1,\ldots,n$ index the eigenvectors of
$\StatL_t$ and $\StatR_t$, respectively, with corresponding eigenvalues
$\eigL_i$ and $\eigR_j$. Then
\begin{enumerate}\itemsep1pt
\item[(a)] the first-order interference can be computed exactly as
\begin{equation}
\innerF{\dW_t}{\Jac}
=-\lr\sum_{i,j}\frac{\Gradmodeel_{ij}\Jacmodeel_{ij}}{(\eigL_i\eigR_j)^{\ShExp}}\,,
\label{eq:modewise}
\end{equation}
where $\Gradmode\coloneqq\EigVec_{\StatL}^{\tp}\Grad_t\EigVec_{\StatR}\,, \Jacmode\coloneqq\EigVec_{\StatL}^{\tp}\Jac\EigVec_{\StatR}$.
\item[(b)] the absolute value of the first-order interference can be upper bounded by 
\begin{equation}
\bigl|\innerF{\dW_t}{\Jac}\bigr|
\le
\lr\frob{\Grad_t}\kappa_t(\Jac)\,,
\label{eq:general-interference}
\end{equation}
where
$
\kappa_t(\Jac)
\coloneqq
\frob{\StatL_t^{-\ShExp}\Jac\StatR_t^{-\ShExp}}$.
\item[(c)] for any steps $0 < s \le t$,
\begin{equation}
\kappa_t(\Jac)\le\kappa_s(\Jac)\,.
\label{eq:general-monotonicity}
\end{equation}
\end{enumerate}
\end{theorem}
Equation~\eqref{eq:modewise} gives a mode-wise interpretation of the accumulated state, where a mode is a pair of left and right eigenvectors of the accumulated factors: \textbf{modes with larger left and right energies contribute less to first-order interference}. Moreover, $\kappa_t(\Jac)$ is non-increasing under sum accumulation, so the protection of a fixed historical matrix cannot weaken as later gradients are added. The factor $\kappa_t(\Jac)$ depends on the full accumulated matrices and therefore combines their overall scale and anisotropic geometry. When the historical matrix is clear from the context, we abbreviate $\kappa_t(\Jac)$ by $\kappa_t$.

For an old task, we take $\Jac=\Jold^{(s)}$, the Jacobian at the step $s$ at which the task was learned. Part~(c) then states that the current factors protect these directions at least as strongly as the factors at step $s$. The old-task Jacobian, however, keeps changing during later training; Corollary~\ref{cor:drift} in Appendix~\ref{app:driftres} accounts for this change with an additional drift term.
The proofs of Theorem~\ref{thm:persistent} and Corollary~\ref{cor:drift} are provided in Appendix~\ref{app:persist} and~\ref{app:drift}. The monotonicity also holds for the inverse roots that are recomputed only every few steps in practice (see Remark~\ref{rem:stale-roots} in Appendix~\ref{app:proofs}).

\subsection{History-Weighted Geometry: Protection and Plasticity}
\label{sec:twonorms}
\label{subsec:plasticity}
The accumulated statistics define a history-dependent geometry for the Shampoo step, which makes some directions more costly than others. We show that this geometry protects the directions used by earlier tasks, while still allowing progress along new ones.

\paragraph{Protection through a history-weighted norm.}
Previous work has characterized Muon's polar-factor update as the steepest descent under the spectral norm \citep{bernstein2024old}. For Shampoo, we use the corresponding fixed-factor steepest-descent characterization under a different, history-dependent norm:

\begin{equation}
\LRnorm{\dW}\coloneqq\frob{\StatL^{\ShExp/2}\dW\StatR^{\ShExp/2}}\,.
\end{equation}

In the eigenbases of $\StatL$ and $\StatR$, we define
$\Stepmode\coloneqq~\EigVec_{\StatL}^{\tp}\dW\EigVec_{\StatR}$.
Then, $\LRnorm{\dW}^2$ can be written as

\begin{equation}
\LRnorm{\dW}^2
=
\sum_{i,j}
(\eigL_i\eigR_j)^{\ShExp}
\Stepmodeel_{ij}^2\,.
\label{eq:price}
\end{equation}
Recall that $\eigL_i$ and $\eigR_j$ denote the eigenvalues of $\StatL$ and $\StatR$, respectively. Thus, update components corresponding to the \textbf{larger accumulated eigenvalues receive larger weights $(\eigL_i\eigR_j)^{\ShExp}$ in the history-weighted norm, which makes them more expensive}. Appendix~\ref{app:geometry} provides the formal steepest-descent characterization.

\paragraph{Plasticity along low-history directions.}

A complementary concern is whether the higher cost assigned to directions with large accumulated historical energy limits Shampoo's ability to make progress on new tasks. For idealized Muon, the first-order progress is exact: 
\begin{equation}
\progress^{\mathrm{Muon}}
=
\innerF{\Grad_t}{-\dW_t^{\mathrm{Muon}}}
=
\lr\,\nuc{\Grad_t}\,,
\end{equation}
as $\dW_t^{\mathrm{Muon}}=-\lr\,\polar(\Grad_t)$.  Shampoo differs in that its progress depends on the accumulated factors in a way that does not uniformly suppress learning: a lower bound on first-order progress (Appendix~\ref{app:fresh}) shows that \emph{progress remains larger in directions with lower accumulated historical energy}, which may be particularly relevant when new tasks introduce different gradient directions. We now show that the step of Ungrafted Shampoo can be decomposed into a scale channel and a geometry channel.

\subsection{Separating Scale and Geometry}
\label{sec:channels}
We can decompose Ungrafted Shampoo's preconditioned gradient
into a scalar scale term and a history-dependent geometry term:
\begin{equation}
\StatL^{-\ShExp}\Grad\StatR^{-\ShExp}
={\color{black}\underbrace{\color{black}(\statscale_{\StatL}\statscale_{\StatR})^{-\ShExp}}_{\text{Scale}}}\,
{\color{black}\underbrace{\color{black}\StatLbar^{-\ShExp}\Grad\StatRbar^{-\ShExp}}_{\text{Geometry}}}\,,
\label{eq:scaleshape-main}
\end{equation}
where $\statscale_{\StatL}=\tr(\StatL)/\outdim$ and $\statscale_{\StatR}=\tr(\StatR)/\indim$ are the mean eigenvalues of the two factors, and $\StatLbar=\StatL/\statscale_{\StatL}$ and $\StatRbar=\StatR/\statscale_{\StatR}$ are the normalized factors. Recall that $\outdim$ and $\indim$ denote the output and input dimensions of the weight matrix. The scalar prefactor defines the \emph{scale channel}, and the normalized statistics define the \emph{geometry channel}.
We use this decomposition to examine how replacing the sum by an EMA changes each channel, and which channels Muon and Grafted Shampoo keep.
\paragraph{Finite memory under EMA.}
Under sum accumulation (Equation~\eqref{eq:stats}), contributions from earlier gradients remain in the optimizer state at all later steps. With an EMA, the statistics are instead updated as
\begin{equation}
\mat{S}^{L}_t=\beta_2\mat{S}^{L}_{t-1}+(1-\beta_2)\Grad_t\Grad_t^{\tp}\,,
\label{eq:ema-stats}
\end{equation}
and the right statistic $\mat{S}^{R}_t$ analogously with $\Grad_t^{\tp}\Grad_t$, usually with bias correction, $\widehat{\mat{S}}_t=\mat{S}_t/(1-\beta_2^t)$. This change affects both channels: it weakens the protection of earlier directions, since older contributions are gradually discounted, and it removes the cumulative scale, since a bias-corrected average no longer grows with the number of steps (see Appendix~\ref{app:ema} for details). We next use these two channels to explain part of the differences in forgetting across optimizers.

\paragraph{What Muon, Grafted and Ungrafted Shampoo keep.} Muon keeps neither part of Shampoo's memory: its polar map has no accumulated scale and no history-dependent direction. Furthermore, practical Muon differs from Shampoo in momentum, scaling, and parameter grouping,\footnote{Some parameter types may be handled by Muon while others are updated with a different optimizer~\citep{jordan2024muon}.} so we use it as a history-free reference rather than a causal ablation. For fixed factors, Grafted Shampoo keeps a history-dependent direction but replaces the scale channel with the step norm of Adam \citep{agarwal2020disentangling}, as is common in practical Shampoo \citep{eschenhagen2025purifying}; in our configuration, it also uses momentum and EMA statistics, so this comparison alone does not isolate the role of the scale. Thus, in Section~\ref{sec:state}, we modify the two channels of Shampoo's own state directly. Ungrafted Shampoo keeps both channels, which helps explain why it forgets less than Muon, Grafted Shampoo, and these modified variants of its own state.


\section{Experiments}
\label{sec:exp}

Our theoretical analysis is formulated at the level of shared weight matrices and is not tied to a particular network architecture. Here, we examine its predictions empirically on MLPs, a ViT, and a \resnet trained from scratch, and on a pretrained \gptTWO model; full results for all settings are given in Appendix~\ref{app:experiments}.

\subsection{Protocol}
All experiments use the task-incremental setting of Section~\ref{sec:setting}. We first identify candidate learning rates using Task~1 accuracy only, without considering retention: for each optimizer, we run the full task sequence at the rates whose Task~1 accuracy is close to the best of that optimizer and keep those that are stable on all seeds.\footnote{We call a learning rate stable if training neither diverges nor breaks down abruptly at a task boundary.} Each baseline is reported at its stable rate with the least forgetting, and Ungrafted Shampoo at its stable rate with the most forgetting. Our main metric is final forgetting \citep{chaudhry2018riemannian},


\begin{equation}
\Forget_T=\frac{1}{T-1}\sum_{k<T}\max_{k\le s<T}\bigl(\Acc_{s,k}-\Acc_{T,k}\bigr)\,,
\end{equation}
which we abbreviate as $\Forget$, where $\Acc_{s,k}$ denotes the accuracy on task $k$ after training task $s$, and $\Acc_{T,k}$ is the final accuracy on task $k$ after completing all $T$ tasks. We also report final accuracy and \emph{learning accuracy}, the mean accuracy of each task directly after it is learned \citep{riemer2019learning}, which reflects plasticity~\citep{dohare2024loss} and serves as the empirical counterpart of the first-order progress in Section~\ref{sec:twonorms}. The optimizer configurations, evaluation protocol,
hyperparameter selection, and implementation details
are given in Appendix~\ref{app:experiments}.



\subsection{Ungrafted Shampoo Forgets Less}
\label{sec:main}

We first compare Ungrafted Shampoo with the baselines at the learning rates selected in the protocol, on MLPs and on a \resnet with a much longer task sequence, and then summarize three further settings.

\paragraph{MLP settings.} We use the task-incremental Split \FMINST~\citep{xiao2017fashion} and Split \cifarTEN~\citep{krizhevsky2009learning} with two classes per task. The shared model is a three-hidden-layer ReLU MLP of width 256. The task splits are given in Appendix~\ref{app:details}.
\begin{table}[t]
\caption{\textbf{Ungrafted Shampoo forgets the least on Split \FMINST.} Three-hidden-layer MLP, five tasks. Final forgetting, final accuracy, and learning accuracy (\%), mean over three seeds with the standard deviation in small type. Ungrafted Shampoo is shown at its stable learning rate with the most forgetting, and the baselines at their stable rate with the least forgetting.}
\label{tab:main}
\centering\small
\newcommand{\sd}[1]{{\scriptsize$\,\pm#1$}}
\setlength{\tabcolsep}{4pt}
\begin{adjustbox}{max width=\columnwidth}
\begin{tabular}{@{}lcccc@{}}
\toprule
 & & Forgetting & \multicolumn{2}{c}{Accuracy}\\
\cmidrule(lr){3-3}\cmidrule(l){4-5}
\textbf{Optimizer} & \textbf{lr} & \textbf{F}\,$\downarrow$ & \textbf{Final}\,$\uparrow$ & \textbf{Learn}\,$\uparrow$\\
\midrule
\rowcolor{softpurple} Ungrafted Shampoo & $0.05$ & $\mathbf{1.4}$\sd{0.8} & $\mathbf{97.9}$\sd{0.6} & $99.0$\sd{0.1}\\
Grafted Shampoo & $3{\times}10^{-5}$ & $19.6$\sd{5.3} & $83.3$\sd{4.3} & $99.0$\sd{0.0}\\
Muon & $0.01$ & $10.6$\sd{1.5} & $90.5$\sd{1.2} & $98.9$\sd{0.1}\\
AdamW & $3{\times}10^{-5}$ & $24.9$\sd{2.6} & $79.1$\sd{2.0} & $99.0$\sd{0.0}\\
AdaGrad & $0.03$ & $11.0$\sd{10.9} & $90.1$\sd{8.7} & $98.9$\sd{0.1}\\
\bottomrule
\end{tabular}
\end{adjustbox}
\end{table}


\begin{figure}[t]
\centering
\fig{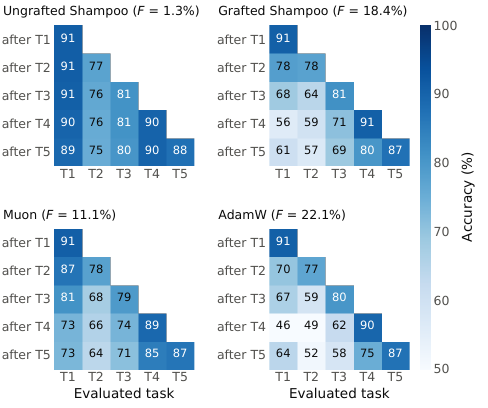}{0.6\textwidth}
\caption{Split \cifarTEN. Test accuracy on each task (columns) after training each task (rows), mean over three seeds; $\Forget$ is final forgetting, averaged over the earlier tasks.}
\label{fig:acccifar}
\end{figure}

The difference in forgetting between Ungrafted Shampoo and the baselines is large and consistent across the two MLP datasets. On \FMINST, Ungrafted Shampoo forgets $1.4\%\pm0.8\%$ at its stable rate with the most forgetting; every baseline forgets more, by a large margin (Table~\ref{tab:main} and Table~\ref{tab:alllr} in Appendix~\ref{app:details}). On \cifarTEN, Ungrafted Shampoo forgets $1.3\%\pm0.1\%$, compared with $11.1\%\pm1.7\%$ for Muon, $18.4\%\pm3.1\%$ for Grafted Shampoo, and $22.1\%\pm1.7\%$ for AdamW (Figure~\ref{fig:acccifar}). These differences are not explained by weaker task learning: on \cifarTEN the mean accuracy of a task when it is learned is between $84.9\%$ and $85.5\%$ across the four optimizers. We examine AdaGrad separately in Section~\ref{sec:state}.

We also compare Ungrafted Shampoo with established
continual-learning methods (EWC, SI, and ER) on
the \cifarTEN MLP. Without explicit replay or
task-specific regularization, Ungrafted Shampoo
achieves the highest final accuracy among these
methods (Appendix~\ref{app:clmethods}).

\paragraph{\resnet setting.} We repeat the comparison on a deeper model and a longer sequence. We use a \resnet architecture following \citet{lopez2017gradient}, with 20 base channels and GroupNorm~\citep{wu2018group}, trained on Split \cifarHUN with 20 tasks of five classes (details in Appendix~\ref{app:resnet}).
As a supplementary diagnostic, we also report chance-normalized forgetting: for each old task, its drop from the best accuracy divided by the distance of that best accuracy from chance ($20\%$). 
\begin{table}[t]
\caption{\textbf{Retention at matched learning accuracy on Split \cifarHUN.} \resnet, twenty tasks of five classes. Final forgetting (F), chance-normalized forgetting (norm.F), final and learning accuracy (\%). The two smallest Muon rates match the learning accuracy of Ungrafted Shampoo; $^*$ marks one matched pair.}
\label{tab:resnet}
\centering\small
\setlength{\tabcolsep}{4pt}
\begin{adjustbox}{max width=0.7\textwidth}
\begin{tabular}{@{}lccccc@{}}
\toprule
 & & \multicolumn{2}{c}{Forgetting\,$\downarrow$} & \multicolumn{2}{c}{Accuracy\,$\uparrow$}\\
\cmidrule(lr){3-4}\cmidrule(l){5-6}
\textbf{Optimizer} & \textbf{lr} & \textbf{F} & \textbf{norm.F} & \textbf{Final} & \textbf{Learn}\\
\midrule
\rowcolor{softpurple} Ungrafted Shampoo & $0.003$ & $\mathbf{24.6}$ & $\mathbf{49.2}$ & $\mathbf{47.4}$ & $70.8$\\
 Ungrafted Shampoo$^*$  & $0.007$ & $31.1$ & $66.2$ & $37.3$ & $66.9$\\
Ungrafted Shampoo & $0.015$ & $30.9$ & $65.5$ & $38.0$ & $67.4$\\
Grafted Shampoo & $0.001$ & $51.4$ & $82.6$ & $33.8$ & $82.6$\\
Muon & $0.01$ & $56.1$ & $95.5$ & $25.6$ & $78.9$\\
Muon & $0.05$ & $57.3$ & $96.7$ & $25.2$ & $79.6$\\
Muon & $2{\times}10^{-4}$ & $46.4$ & $95.3$ & $25.0$ & $69.1$\\
 Muon$^*$  & $1{\times}10^{-4}$ & $42.4$ & $93.1$ & $25.5$ & $65.8$\\
AdamW & $0.001$ & $53.9$ & $90.1$ & $29.1$ & $80.3$\\
\bottomrule
\end{tabular}
\end{adjustbox}
\end{table}

 At its stable rate with the most forgetting, Ungrafted Shampoo forgets $31.1\%$, and at its rate with the least forgetting, $24.6\%$; at their learning rates with the least forgetting, Grafted Shampoo, AdamW, and Muon forget $51.4\%$, $53.9\%$, and $56.1\%$, respectively (Table~\ref{tab:resnet}). As Table~\ref{tab:resnet} shows, Ungrafted Shampoo learns the incoming tasks less well: at $\lr=7\times10^{-3}$, its learning accuracy is $66.9\%$, compared with $78.9\%$ for Muon. However, this $12$-point difference is much smaller than the corresponding gap in chance-normalized forgetting ($66.2\%$ versus $95.5\%$). At a matched learning accuracy, Ungrafted Shampoo still forgets much less than Muon (rows marked $^*$ in Table~\ref{tab:resnet}). This suggests that \emph{the retention advantage of Ungrafted Shampoo is not simply a consequence of weaker new-task learning}.
 We also ran the full sequence with Muon at learning rates from $5\times10^{-5}$ to $0.2$; none of them brings its forgetting down to that of Ungrafted Shampoo (Table~\ref{tab:resnetall} in Appendix~\ref{app:resnet}). 

\paragraph{Further settings.} 
Three further settings show the same ordering (Appendix~\ref{app:experiments}): MLPs with three classes per task, a ViT~\citep{dosovitskiy2021image} trained from scratch on Split \cifarTEN, and a pretrained \gptTWO~\citep{radford2019language} fine-tuned sequentially on five text-classification datasets. In \gptTWO, Muon and Ungrafted Shampoo learn equally well; however, Muon forgets about $1.6$ times as much, while the gap between Grafted and Ungrafted Shampoo is much smaller than in the experiments trained from scratch (see Appendix~\ref{app:gpt2}, Table~\ref{tab:gpt2all}).

\begin{table}[t]
\caption{\textbf{Ablations of the optimizer state.} Final forgetting and learning accuracy (\%), mean over three seeds. Each ablation is compared with Ungrafted Shampoo (shaded) at the same learning rate; bold marks the lowest forgetting in each block.}
\label{tab:ablations}
\centering\small
\setlength{\tabcolsep}{4pt}
\begin{adjustbox}{max width=0.95\columnwidth}
\begin{tabular}{llccc}
\toprule
\textbf{Setting} & \textbf{Condition} & \textbf{lr} & \textbf{F}\,$\downarrow$ & \textbf{Learn}\,$\uparrow$\\
\midrule
\rowcolor{softpurple} \FMINST MLP & Ungrafted Shampoo & $0.05$ & $\mathbf{1.4}$ & $99.0$\\
 & Isotropic reset & $0.05$ & $17.6$ & $99.0$\\
\midrule
\rowcolor{softpurple} \FMINST MLP & Ungrafted Shampoo & $0.002$ & $\mathbf{1.0}$ & $98.5$\\
 & EMA & $0.002$ & $7.5$ & $99.0$\\
 & EMA geometry, sum scale & $0.002$ & $2.3$ & $97.9$\\
\midrule
\rowcolor{softpurple} \cifarTEN ViT & Ungrafted Shampoo & $0.003$ & $\mathbf{4.7}$ & $86.7$\\
 & EMA & $0.003$ & $20.3$ & $83.8$\\
\midrule
\rowcolor{softpurple} \cifarHUN \resnet & Ungrafted Shampoo & $0.003$ & $24.6$ & $70.8$\\
 & EMA & $0.003$ & $41.0$ & $70.5$\\
 & EMA geometry, sum scale & $0.003$ & $\mathbf{24.4}$ & $70.0$\\
\bottomrule
\end{tabular}
\end{adjustbox}
\end{table}

\subsection{Which Parts of the Optimizer State Matter?}
\label{sec:state}
The comparisons above establish empirical differences among the optimizers. We now use controlled modifications of \emph{Shampoo's own state} to examine which components of the accumulated state contribute to retention. These state ablations are implemented on the \FMINST MLP, where every shared weight matrix has the form analyzed in Section~\ref{sec:setting}; EMA is also tested on the ViT and the \resnet, and its variant with a summed scale on the \resnet. Implementation details and full results are given in Appendices~\ref{app:ablations} and~\ref{app:resnet}.
\paragraph{Matrix geometry.} Shampoo can be viewed as a Kronecker-factored approximation of full-matrix AdaGrad \citep{gupta2018shampoo,duchi2011adaptive}, but the AdaGrad used in practice and in our experiments keeps only the diagonal of these statistics. Like Shampoo, it accumulates its statistics over all steps and carries them across tasks, so it satisfies the analogue of Theorem~\ref{thm:persistent}. Yet on \FMINST, it forgets $11.0\%\pm10.9\%$, about as much as Muon, which accumulates no statistics, and even its best seed forgets more than twice the $1.4\%$ of Ungrafted Shampoo (Tables~\ref{tab:main} and~\ref{tab:alllr}). This suggests that retention depends not only on accumulating the statistics but also on their matrix-valued structure. We test this within Shampoo itself with an isotropic reset: at every task boundary, we replace each Kronecker factor of the shared weight matrices by the multiple of the identity with the same trace, which keeps the scale term of Equation~\eqref{eq:scaleshape-main} and removes the geometry term; the step counter and the preconditioning schedule are kept (Appendix~\ref{app:ablations}). At $\lr=0.05$, this increases forgetting from $1.4\%$ to $17.6\%$, with the learning accuracy unchanged at $99.0\%$ (Table~\ref{tab:ablations}). The test indicates that cumulative scale alone, without matrix geometry, does not reproduce the low forgetting of Ungrafted Shampoo. However, because the trace is large after many steps, the identity term dominates the new gradients, so this control removes most of the matrix geometry, not only the geometry of earlier tasks.


\paragraph{Scale of the statistics.} 
Replacing the sum with an EMA changes both channels and removes the guarantee of Theorem~\ref{thm:persistent} (see Proposition~\ref{cor:ema}). Table~\ref{tab:ablations} shows that this replacement increases forgetting on all three architectures we test (further values of $\beta_2$ in Appendix~\ref{app:resnet}).\footnote{On the MLP, EMA is stable only up to $\lr=2\times10^{-3}$, so it is compared with the sum at this rate.}
To separate the two channels, we keep EMA statistics for the geometry term and take only the scale term of Equation~\eqref{eq:scaleshape-main} from the sum; we can track this term from gradient norms alone (Appendix~\ref{app:ablations}). Relative to EMA, this hybrid variant changes only the scale; it is a control, not a proposed optimizer. This control lowers forgetting on the MLP from $7.5\%$ to $2.3\%$ and on the \resnet from $41.0\%$ back to $24.4\%$, the level of the sum, at similar learning accuracy (Table~\ref{tab:ablations}). This suggests that most of the additional forgetting of EMA comes from its scale. Together with the isotropic reset, these results indicate that \emph{both channels contribute to the retention of Ungrafted Shampoo: losing either the matrix geometry or the cumulative scale increases forgetting}.

\subsection{How Much of the State Is Needed?}
\label{sec:lowrank}
The scale channel can be tracked from gradient norms alone, so the cost of the accumulated state lies in its geometry, which requires the full factors. We ask how much of this geometry is needed. For every Kronecker factor of dimension larger than $512$, we replace the summed statistic $\StatL_t$ by a compressed factor that keeps only its leading directions and its exact trace,
\begin{equation}
\widetilde{\StatL}_t=\EigVec_r\diag(\eigL_1,\ldots,\eigL_r)\EigVec_r^{\tp}
+\bar\lambda_t\bigl(\Id_m-\EigVec_r\EigVec_r^{\tp}\bigr),\quad
\bar\lambda_t=\frac{\tr(\StatL_t)-\sum_{i\le r}\eigL_i}{m-r}\,,
\label{eq:lowrank}
\end{equation}
and $\StatR_t$ in the same way. Here $\eigL_1\ge\dots\ge\eigL_r$ are the estimated
leading eigenvalues of the summed factor, with
corresponding eigenvectors given by $\EigVec_r$. We choose $r$ as the smallest number of stored
directions that capture at least $90\%$ of its
trace, subject to a storage cap of $128$ ($256$
for \gptTWO). If this threshold cannot be reached,
all stored directions are used. Since $\tr(\widetilde{\StatL}_t)=\tr(\StatL_t)$, the compressed factor has the same scale as the full one, so the scale channel of Equation~\eqref{eq:scaleshape-main} is unchanged; only the geometry outside the $r$ leading directions is replaced by its mean. Smaller factors and vector parameters keep their exact statistics (Appendix~\ref{app:lowrank}).

\begin{table}[t]
\caption{\textbf{A few directions and the exact trace largely preserve the protection.} Ungrafted Shampoo with full factors and with the compressed factors of Equation~\eqref{eq:lowrank}, at the learning rate of the main comparison of each setting. Final forgetting, final accuracy, and learning accuracy (\%), mean over three seeds; $r$ is the range of active directions per compressed factor.}
\label{tab:lowrank}
\centering\small
\setlength{\tabcolsep}{3pt}
\begin{adjustbox}{max width=\columnwidth}
\begin{tabular}{@{}llcccc@{}}
\toprule
\textbf{Setting} & \textbf{State} & \textbf{F}\,$\downarrow$ & \textbf{Final}\,$\uparrow$ & \textbf{Learn}\,$\uparrow$ & $r$ / dim.\\
\midrule
\cifarTEN MLP & full & $1.3$ & $84.5$ & $85.5$ & $3072$\\
 & compressed & $1.0$ & $84.7$ & $85.5$ & $62$--$91$\\
\midrule
\cifarHUN \resnet & full & $24.6$ & $47.4$ & $70.8$ & $720$--$1440$\\
 & compressed & $23.3$ & $48.4$ & $70.6$ & $9$--$29$\\
\midrule
\cifarTEN ViT & full & $4.7$ & $82.9$ & $86.7$ & $1152$--$1536$\\
 & compressed & $4.9$ & $82.7$ & $86.6$ & $7$--$128$\\
\midrule
\gptTWO & full & $13.9$ & $59.4$ & $70.5$ & $768$--$3072$\\
 & compressed & $14.0$ & $60.3$ & $71.5$ & $5$--$256$\\
\bottomrule
\end{tabular}
\end{adjustbox}
\end{table}

Table~\ref{tab:lowrank} shows that the compressed
state largely preserves the protection of the full
state in all four settings: forgetting increases
by at most $0.2$ percentage points and decreases
on the MLP and the \resnet, while learning and final accuracy
remain within one percentage point of their
full-state counterparts. The compressed factors keep between $5$ and $256$ directions, depending on the architecture,
for dimensions up to $3072$. This suggests that preserving the full matrix geometry
is not necessary for retention in these settings. Although the monotonicity guarantee of
Theorem~\ref{thm:persistent} applies to the exact
summed statistics, our empirical results indicate
that retaining the directions with large accumulated
gradient energy, together with the exact scale,
is sufficient to preserve most of the protection
with substantially less memory.
\section{Discussion}
\label{sec:discussion}
This paper uses a first-order analysis of old-task outputs to show that the statistics of Shampoo, when accumulated without decay rather than with an EMA,  protect the directions used by earlier tasks, and that for a fixed old-task Jacobian,
this protection cannot weaken as later gradients
are added. Our lower bound on first-order progress also shows that this protection does not necessarily freeze learning, as directions with little accumulated gradient energy remain open to new tasks. Our empirical findings support these conclusions and indicate that, across architectures and for models trained from scratch as well as pretrained, Ungrafted Shampoo forgets less than Muon and AdamW. Furthermore, our interventions on Shampoo's state demonstrate that both the scale and the geometry of the accumulated statistics contribute to retention. 

This protection is not free: persistent accumulation can reduce learning on new tasks and requires additional computation and storage. Since the scale channel can be tracked from gradient norms alone at almost no extra cost, the expensive part is the geometry, which requires computing the inverse fourth roots of the two matrix-valued gradient statistics. Section~\ref{sec:lowrank} shows that retaining
a small number of leading directions of each
factor together with its exact trace largely
preserves this protection, while reducing
the optimizer state size by approximately
$47\%$ for ViT and $62\%$ for \gptTWO.
This suggests that continual-learning optimizers
with a substantially smaller persistent state
are possible. More broadly, our results suggest that the optimizer state is not only a tool for learning the current task but also a component of continual learning in its own right, to be considered alongside replay, regularization, and gradient projection.
\pagebreak
\section{Acknowledgment}
This work was supported by the Commonwealth Bank of Australia and the Australian Research Council (ARC).

\section*{LLM Usage Statement}
Generative AI tools were used to assist in language polishing and code development. They were not used to draft complete sections, generate mathematical proofs, or perform the analysis or interpretation of results. All mathematical proofs, analyses, and interpretation of results were carried out by the authors. However, generative AI was occasionally used to assist with rephrasing, restructuring, and presentation of author-developed proofs, without altering their mathematical content. The authors reviewed and verified all AI-assisted content and take full responsibility for the manuscript.

{\small
\bibliographystyle{plainnat}
\bibliography{main}
}

\appendix
\appendix
\onecolumn\raggedbottom
\begin{center}\Large\textbf{Appendix}\end{center}

In this appendix, we provide additional theoretical results (Appendix~\ref{app:geometry}), the proofs of all theoretical results (Appendix~\ref{app:proofs}), the experimental details and further results for each architecture (Appendix~\ref{app:experiments}). The experiments cover the MLP experiments (Appendix~\ref{app:details}), including the ablations of Section~\ref{sec:state} (Appendix~\ref{app:ablations}), the MLP comparison with three classes per task (Appendix~\ref{app:three}), the ViT, \resnet, and pretrained \gptTWO{} experiments (Appendices~\ref{app:vit}, \ref{app:resnet}, and~\ref{app:gpt2}), and the compressed statistics of Section~\ref{sec:lowrank} (Appendix~\ref{app:lowrank}).
Appendix~\ref{app:clmethods} also compares Ungrafted Shampoo with continual learning methods, namely elastic weight consolidation (EWC), synaptic intelligence (SI), and experience replay (ER).
\textit{Throughout this appendix, Shampoo means Ungrafted Shampoo with sum accumulation (the original form), and we name other variants, such as Grafted Shampoo, explicitly.}

\section{FURTHER THEORETICAL RESULTS}
\label{app:geometry}

In this section, we provide several further theoretical results used by the main analysis: the rank-one case of Theorem~\ref{thm:persistent}, an extension of Theorem~\ref{thm:persistent} to an evolving old-task Jacobian, steepest-descent characterizations of Muon and Shampoo, an upper bound on the scale channel, the finite-memory behavior of the statistics under EMA, and a lower bound on the first-order progress of Shampoo along fresh directions. The proofs are provided in Appendix~\ref{app:proofs}. We first introduce the notation used throughout the paper and then turn to the rank-one case of Theorem~\ref{thm:persistent}.

\paragraph{Notation.} 
We write matrices in bold capitals, vectors in bold lowercase letters, and scalars in plain italic. For an input $\inp$, $\Grad(\inp)$ is the per-sample gradient in Equation~\eqref{eq:grad}; $\Grad_{\step}$ is its average over the minibatch at step $\step$, and we write $\Grad$ when the step is clear from context. $\lr>0$ denotes the learning rate and $\dW_{\step}$ denotes the update at step $\step$, so we have $\WeightMat_{\step+1}=\WeightMat_{\step}+\dW_{\step}$. For matrices of equal size, $\innerF{ \GenX}{\GenY}=\tr(\GenX^{\tp}\GenY)=\sum_{ij}\GenXel_{ij}\GenYel_{ij}$, where $\tr(\cdot)$ denotes the matrix trace. For the compact singular value decomposition $\Grad=\LeftSing\SingMat \RightSing^{\tp}$ ($\LeftSing,\RightSing$ with orthonormal columns, $\SingMat$ diagonal with the positive singular values $\sing_i$), the polar factor is $\polar(\Grad)=\LeftSing \RightSing^{\tp}$, and we use the Frobenius norm $\frob{\Grad}=(\sum_i\sing_i^2)^{1/2}$, the spectral norm $\spec{\Grad}=\max_i\sing_i$ and the nuclear norm $\nuc{\Grad}=\sum_i\sing_i$. For a vector $\vct{v}$, $\norm{\vct{v}}=(\vct{v}^{\tp}\vct{v})^{1/2}$ is the Euclidean norm. $\Id_k$ is the $k\times k$ identity matrix, and $\diag(\cdot)$ is the diagonal matrix with the given entries. For a symmetric positive definite matrix $\GenA=\EigVec\diag(\alpha_i)\EigVec^{\tp}$ and a real number $\pow$, the power is $\GenA^{\pow}=\EigVec\diag(\alpha_i^{\pow})\EigVec^{\tp}$; $\lmin(\GenA)$ and $\lmax(\GenA)$ are its smallest and largest eigenvalues. For the left and right factors, we write $\eigL$ for eigenvalues of $\StatL$ and $\eigR$ for eigenvalues of $\StatR$, with $\gmin$ and $\gmax$ for the extreme eigenvalues of $\StatR$. $\GenA\succeq\GenB$ means that $\GenA-\GenB$ is positive semidefinite. 

\subsection{Rank-one Old-task Jacobians}
\label{app:rankres}
In Section~\ref{sec:setting}, the old-task Jacobian of one output on one sample is rank one. The following remark specializes Theorem~\ref{thm:persistent} to cover this case.
\begin{remark}[Rank-one special case]
\label{rem:rankone}
If $\Jac=\dold\act^{\tp}$ is rank one, as for the per-sample Jacobian of Section~\ref{sec:setting} with $\act=\act(\inp_{\old})$, then
\begin{equation}
\kappa_t(\Jac)=\norm{\StatL_t^{-\ShExp}\dold}\,\norm{\StatR_t^{-\ShExp}\act}\,,
\end{equation}
so $\StatL_t$ acts on the backpropagated signal and $\StatR_t$ on the input activation. In this case, the bound in Theorem~\ref{thm:persistent}(b) can be sharpened to
\begin{equation}
\bigl|\innerF{\dW_t}{\Jac}\bigr|\le\lr\spec{\Grad_t}\kappa_t(\Jac)\,.
\end{equation}
The proof is given in Appendix~\ref{app:rankone}.
\end{remark}

\subsection{Evolving Old-Task Jacobian}
\label{app:driftres}
Theorem~\ref{thm:persistent} holds for a fixed matrix $\Jac$, whereas the old-task Jacobian changes as the weights move along the training trajectory. The following corollary relates the interference with the current old-task Jacobian to the protection of the Jacobian at an earlier step.
\begin{corollary}[Evolving old-task Jacobian]
\label{cor:drift}
Let
\begin{equation}
\Jold^{(s)}=\Jold(\WeightMat_s)
\qquad\text{and}\quad
\Jold^{(t)}=\Jold(\WeightMat_t)
\end{equation}
denote an old-task Jacobian matrix evaluated at the parameters of two steps $s\le t$ of the training trajectory. Then
\begin{equation}
\kappa_t\!\bigl(\Jold^{(t)}\bigr)
\le
\kappa_s\!\bigl(\Jold^{(s)}\bigr)
+
\frob[\big]{\StatL_t^{-\ShExp}\bigl(\Jold^{(t)}-\Jold^{(s)}\bigr)\StatR_t^{-\ShExp}}\,,
\label{eq:drift}
\end{equation}
where we call the second term on the right-hand side the drift term. Consequently,
\begin{equation}
\bigl|\innerF{\dW_t}{\Jold^{(t)}}\bigr|
\le
\lr\frob{\Grad_t}\,\kappa_s\!\bigl(\Jold^{(s)}\bigr) +\lr\frob{\Grad_t}\frob[\big]{\StatL_t^{-\ShExp}(\Jold^{(t)}-\Jold^{(s)})\StatR_t^{-\ShExp}}\,.
\end{equation}
\end{corollary}

The drift term is measured in the current preconditioned geometry, so components aligned with directions carrying large accumulated left and right energy are weakened by the corresponding inverse powers. Consequently, the corollary separates persistent historical protection from Jacobian drift along the training trajectory. The proof of Corollary~\ref{cor:drift}
is given in Appendix~\ref{app:drift}.
\subsection{Steepest Descent and the Scale Channel}
\label{app:sdscale}
In this section, we first write the Muon and Shampoo updates as solutions to steepest-descent problems under different norms. We then bound the spectral norm of the Shampoo step, which gives the scale channel of Section~\ref{sec:channels}.
\begin{proposition}[Muon and Shampoo as steepest descent]
\label{prop:steepest}
Let $\Grad$ be the current gradient and let $\dW$ be an update to the weight matrix. Then, for $\lr >0$, 

(a) Muon solves
\begin{equation}
-\lr\,\polar(\Grad)\in\operatorname*{arg\,min}_{\spec{\dW}\le\lr}\innerF{\Grad}{\dW}\,,
\label{eq:sd_muon}
\end{equation}
with optimal decrease $\lr\nuc{\Grad}$.

(b) Shampoo solves
\begin{equation}
\operatorname*{arg\,min}_{\dW}
\left\{
\innerF{\Grad}{\dW}
+\frac{1}{2\lr}\LRnorm{\dW}^2
\right\}
=
-\lr\StatL^{-\ShExp}\Grad\StatR^{-\ShExp}\,,
\end{equation}
where $\LRnorm{\dW}$ is the history-weighted norm of Equation~\eqref{eq:price}.
\end{proposition}

We next bound the spectral norm of the preconditioned Shampoo step, which quantifies the scale channel of Section~\ref{sec:channels}.
\begin{proposition}[Scale channel]
\label{prop:scale}
Assume $\Grad_t\neq0$. Let $\mathcal{S}_t=\operatorname{range}(\StatL_t-\damp\Id_m)$ and $\mathcal{T}_t=\operatorname{range}(\StatR_t-\damp\Id_n)$ be the subspaces spanned by the accumulated left and right gradient directions, and let $\lmin(\StatL_t|\mathcal{S}_t)$ and $\gmin(\StatR_t|\mathcal{T}_t)$ denote the smallest eigenvalues of $\StatL_t$ and $\StatR_t$ on these subspaces. Then
\begin{align}
\spec{\StatL_t^{-\ShExp}\Grad_t\StatR_t^{-\ShExp}}
&\le
\frac{\spec{\Grad_t}}{\bigl(\lmin(\StatL_t|\mathcal{S}_t)\,\gmin(\StatR_t|\mathcal{T}_t)\bigr)^{\ShExp}}\\
&\le
\frac{\spec{\Grad_t}}{\bigl(\lmin(\StatL_t)\,\gmin(\StatR_t)\bigr)^{\ShExp}}\,.
\end{align}
\end{proposition}

As in Theorem~\ref{thm:persistent}, we use current statistics $\StatL_t$ and $\StatR_t$; Remark~\ref{rem:stale-roots} discusses roots that are refreshed only periodically. The proofs of Propositions~\ref{prop:steepest} and \ref{prop:scale} are given in Appendices~\ref{proof:steepest} and \ref{proof:scale}.
\subsection{Finite Memory under EMA}
\label{app:ema}
Under sum accumulation, Theorem~\ref{thm:persistent}(c) guarantees that $\kappa_t$ is non-increasing. The following proposition shows that EMA weakens this guarantee. Over $k=t-s$ steps, $\kappa_t$ may grow by at most a factor that is exponential in $k$. In the rank-one case, part~(c) shows that this growth occurs when the old directions are not refreshed.
\begin{proposition}[Finite memory under EMA]
\label{cor:ema}
Let $0<\ShExp\le1/2$, $0<\beta_2<1$, and let $s\le t$ with $k=t-s$. Suppose the undamped left and right statistics satisfy the recursions
\begin{equation}
\begin{aligned}
\mat{S}^{L}_t
&=
\beta_2\mat{S}^{L}_{t-1}
+
(1-\beta_2)\Grad_t\Grad_t^{\tp},
\\
\mat{S}^{R}_t
&=
\beta_2\mat{S}^{R}_{t-1}
+
(1-\beta_2)\Grad_t^{\tp}\Grad_t\,,
\end{aligned}
\end{equation}
with
\begin{equation}
\StatL_t=\damp\Id_m+\mat{S}^{L}_t,
\qquad
\StatR_t=\damp\Id_n+\mat{S}^{R}_t\,.
\end{equation}
(a) For any fixed matrix $\Jac\in\R^{m\times n}$,
\begin{equation}
\kappa_t(\Jac)
\le
\beta_2^{-2\ShExp k}\kappa_s(\Jac)\,,
\label{eq:ema-general}
\end{equation}
where $
\kappa_t(\Jac)
=
\frob{\StatL_t^{-\ShExp}\Jac\StatR_t^{-\ShExp}}$. 

\noindent (b) For the evolving old-task Jacobian of Corollary~\ref{cor:drift}, the bound of part~(a) holds with an additional drift term,
\begin{equation}
\kappa_t\bigl(\Jold^{(t)}\bigr)
\le
\beta_2^{-2\ShExp k}\kappa_s\bigl(\Jold^{(s)}\bigr)
+\frob[\big]{\StatL_t^{-\ShExp}(\Jold^{(t)}-\Jold^{(s)})\StatR_t^{-\ShExp}}\,.
\label{eq:ema-drift}
\end{equation}
(c) Moreover, consider the rank-one case of Remark~\ref{rem:rankone},
\begin{equation}
\Jac=\dold\act^{\tp}\,.
\end{equation}
Suppose
\begin{equation}
\mat{S}^{L}_s\dold=\omega\dold,
\qquad
\mat{S}^{R}_s\act=\omega'\act\,,
\end{equation}
where $\omega$ and $\omega'$ are the eigenvalues of $\mat{S}^{L}_s$ and $\mat{S}^{R}_s$
associated with $\dold$ and $\act$, respectively, and assume that for every $s<r\le t$,
\begin{equation}
\Grad_r^{\tp}\dold=0,
\qquad
\Grad_r\act=0\,.
\end{equation}
Then, for the uncorrected EMA recursion,
\begin{equation}
\frac{\kappa_t(\Jac)}{\kappa_s(\Jac)}
=
\left(
\frac{\damp+\omega}{\damp+\beta_2^k\omega}
\frac{\damp+\omega'}{\damp+\beta_2^k\omega'}
\right)^{\ShExp}\,.
\label{eq:ema-pure-decay}
\end{equation}
\end{proposition}
The proof of Proposition~\ref{cor:ema} is given in Appendix~\ref{app:emaproof}.

\noindent Replacing the sum by an EMA affects Shampoo in two ways:
\begin{enumerate}[label=(\roman*)]
    \item It weakens the protection of earlier directions: older contributions are gradually discounted, and the monotonicity of Theorem~\ref{thm:persistent} no longer holds. Proposition~\ref{cor:ema} makes this precise: after $k$ steps, the protection of a fixed matrix can weaken by at most a factor $\beta_2^{-2\ShExp k}$, and a historical direction that is not refreshed by later gradients keeps only a fraction $\beta_2^{k}$ of its accumulated energy, that is, by about $e^{-1}$ every $1/(1-\beta_2)$ steps. For example, with $\beta_2=0.999$, an unrefreshed contribution decays to about $37\%$ of its previous value after roughly $1000$ steps.
    \item It changes the scale channel: a bias-corrected average no longer grows with the number of steps, so it does not shrink the preconditioned step as the sum does.
\end{enumerate}
The exact ratio in Equation~\eqref{eq:ema-pure-decay} holds for the uncorrected EMA recursion; with bias correction, it changes by the correction factors, while the same exponential forgetting remains, as we show in the proof.

\subsection{Progress Along Fresh Directions}
\label{app:fresh}
The above results concern the protection of earlier tasks. We now turn to the complementary question of whether persistent statistics still allow Shampoo to learn new tasks. To answer it, we derive a lower bound on its first-order progress on the current task. As a reference, idealized Muon, without momentum, has the exact first-order progress
\begin{equation}
\progress^{\mathrm{Muon}}
=
\innerF{\Grad_t}{-\dW_t^{\mathrm{Muon}}}
=
\lr\,\nuc{\Grad_t}\,,
\label{eq:muon-progress}
\end{equation}
by $\dW_t^{\mathrm{Muon}}=-\lr\,\polar(\Grad_t)$ and spectral--nuclear duality. Thus, Muon's progress is determined by the current gradient and has no accumulated-state factor. For Shampoo, the corresponding progress depends on the historical preconditioners; the proposition below establishes a lower bound and shows that this bound is larger on subspaces with smaller accumulated energy.

\begin{proposition}[Global progress and fresh-direction plasticity]
\label{prop:fresh}
For every step $t$, the first-order progress of Shampoo satisfies the following bounds.

\begin{enumerate}
\item[(a)] \textbf{Global bound.}
Without any assumption on the direction of the current gradient,
\begin{equation}
\progress^{\mathrm{Shampoo}}
=
\innerF{\Grad_t}{-\dW_t}
\ge
\lr
\bigl(
\lmax(\StatL_t)\gmax(\StatR_t)
\bigr)^{-\ShExp}
\frob{\Grad_t}^2\,.
\label{eq:fresh-global}
\end{equation}
This is a worst-case bound over the full parameter space.

\item[(b)] \textbf{Sharper bound on low-history subspaces.}
Suppose the columns of $\Grad_t$ lie in an invariant subspace of $\StatL_t$ with largest eigenvalue $\lambda_{\mathrm{fresh}}$, and the rows of $\Grad_t$ lie in an invariant subspace of $\StatR_t$ with largest eigenvalue $\gamma_{\mathrm{fresh}}$. Then
\begin{equation}
\progress^{\mathrm{Shampoo}}
=
\innerF{\Grad_t}{-\dW_t}
\ge
\lr
\bigl(
\lambda_{\mathrm{fresh}}
\gamma_{\mathrm{fresh}}
\bigr)^{-\ShExp}
\frob{\Grad_t}^2\,.
\label{eq:fresh-main}
\end{equation}
\end{enumerate}
\end{proposition}
This bound is at least as tight as the global bound in part~(a), and can be substantially tighter when the current gradient lies in directions with low accumulated historical energy. The proof of Proposition~\ref{prop:fresh} is given in Appendix~\ref{app:freshproof}.

\section{PROOFS}
\label{app:proofs}

In this section, we provide the proofs of the theoretical results stated in the main text and in Appendix~\ref{app:geometry}. We first provide the matrix facts used throughout our paper. We then prove the memoryless identity, the mode-wise form of the history-weighted norm, the steepest-descent, scale-channel results, and finally the persistent-protection, drift, finite-memory, and plasticity results.

\subsection{Preliminaries}
\label{app:prelim}

\paragraph{Conventions.} All matrices are real, and we use the notation of Appendix~\ref{app:geometry}. The statistics $\StatL$ and $\StatR$ are symmetric positive definite, with eigendecompositions
\begin{equation}
\StatL=\EigVec_{\StatL}\EigMatL\EigVec_{\StatL}^{\tp},\quad \EigMatL=\diag(\eigL_i),
\qquad\qquad
\StatR=\EigVec_{\StatR}\EigMatR\EigVec_{\StatR}^{\tp},\quad \EigMatR=\diag(\eigR_j)\,,
\end{equation}
where $\EigVec_{\StatL}$ and $\EigVec_{\StatR}$ are orthogonal and $\eigL_i,\eigR_j>0$, since $\damp>0$ and the accumulated sums are positive semidefinite. For a symmetric positive definite matrix $\GenA=\EigVec\diag(\alpha_i)\EigVec^{\tp}$, the power $\GenA^{\pow}=\EigVec\diag(\alpha_i^{\pow})\EigVec^{\tp}$ is again symmetric. Since all powers share the eigenvectors $\EigVec$, they satisfy $\GenA^{\pow}\GenA^{\pow'}=\GenA^{\pow+\pow'}$, and $(c\,\GenA)^{\pow}=c^{\pow}\GenA^{\pow}$ for all scalars $c>0$.
We next state several elementary facts that are used repeatedly in the proofs below.
\paragraph{Fact 1 (Moving factors across the inner product).} For matrices of compatible sizes,
\begin{equation}
\innerF{\GenA_1\GenX\GenA_2}{\GenY}=\innerF{\GenX}{\GenA_1^{\tp}\GenY\GenA_2^{\tp}}\,.
\label{eq:adjoint}
\end{equation}
We can 1.~use the definition of the Frobenius inner product, 2.~apply the cyclic property of the trace, and 3.~use the definition of the Frobenius inner product again to obtain
\begin{align}
\innerF{\GenA_1\GenX\GenA_2}{\GenY}
&=\tr(\GenA_2^{\tp}\GenX^{\tp}\GenA_1^{\tp}\GenY)\\
&=\tr(\GenX^{\tp}\GenA_1^{\tp}\GenY\GenA_2^{\tp})\\
&=\innerF{\GenX}{\GenA_1^{\tp}\GenY\GenA_2^{\tp}}\,.
\end{align}
When $\GenA_1$ and $\GenA_2$ are symmetric, as all powers of $\StatL$ and $\StatR$ are, we have $\GenA_1^{\tp}=\GenA_1$ and $\GenA_2^{\tp}=\GenA_2$, so the transposes can be omitted.

\paragraph{Fact 2 (Orthogonal invariance).} If $\EigVec_1\in\R^{m\times m}$ and $\EigVec_2\in\R^{n\times n}$ are orthogonal matrices, we can 1.~apply Equation~\eqref{eq:adjoint}, and 2.~use $\EigVec_1^{\tp}\EigVec_1=\Id_m$ and $\EigVec_2^{\tp}\EigVec_2=\Id_n$ to obtain
\begin{equation}
\begin{aligned}
\innerF{\EigVec_1\GenX\EigVec_2^{\tp}}{\EigVec_1\GenY\EigVec_2^{\tp}}
&=\innerF{\GenX}{\EigVec_1^{\tp}\EigVec_1\GenY\EigVec_2^{\tp}\EigVec_2}\\
&=\innerF{\GenX}{\GenY}\,.
\end{aligned}
\label{eq:orthinv}
\end{equation}
In particular, $\frob{\EigVec_1\GenX\EigVec_2^{\tp}}=\frob{\GenX}$.

\paragraph{Fact 3 (Spectral--nuclear duality).} The third fact is the matrix analogue of H\"older's inequality~\citep{bhatia1997matrix}.

\begin{lemma}[Spectral--nuclear duality]
\label{lem:holder}
Let $\GenX$ and $\GenY$ be matrices of the same size, and let $\GenA_1,\GenA_2$ be matrices such that the product $\GenA_1\GenY\GenA_2$ is defined. Then
\begin{enumerate}\itemsep0pt
\item[(a)] $|\innerF{\GenX}{\GenY}|\le\spec{\GenX}\,\nuc{\GenY}$;
\item[(b)] $\nuc{\GenY}=\max_{\spec{\GenX}\le1}\innerF{\GenX}{\GenY}$, and the maximum can be obtained at $\GenX=\polar(\GenY)$;
\item[(c)] $\nuc{\GenA_1\GenY\GenA_2}\le\spec{\GenA_1}\,\nuc{\GenY}\,\spec{\GenA_2}$.
\end{enumerate}
\end{lemma}
\begin{proof}
In part~(a), we bound the absolute value of the inner product by the spectral norm of one argument and the nuclear norm of the other. Write $\GenY=\sum_i\sing_i\lsv_i\rsv_i^{\tp}$, with singular values $\sing_i\ge0$ and unit vectors $\lsv_i$, $\rsv_i$. We can 1.~insert this decomposition and use linearity of the inner product, 2.~apply the cyclic property of the trace, use that the trace of a scalar is the scalar itself, and that a scalar equals its transpose, $\tr(\GenX^{\tp}\lsv_i\rsv_i^{\tp})=\tr(\rsv_i^{\tp}\GenX^{\tp}\lsv_i)=\rsv_i^{\tp}\GenX^{\tp}\lsv_i=\lsv_i^{\tp}\GenX\rsv_i$, 3.~apply the triangle inequality, 4.~use the Cauchy--Schwarz inequality and the definition of the spectral norm, $|\lsv_i^{\tp}\GenX\rsv_i|\le\norm{\lsv_i}\,\norm{\GenX\rsv_i}\le\spec{\GenX}$, and 5.~use the definition of the nuclear norm to obtain
\begin{align}
|\innerF{\GenX}{\GenY}|
&=\Bigl|\sum_i\sing_i\,\tr(\GenX^{\tp}\lsv_i\rsv_i^{\tp})\Bigr|\\
&=\Bigl|\sum_i\sing_i\,\lsv_i^{\tp}\GenX\rsv_i\Bigr|\\
&\le\sum_i\sing_i\,|\lsv_i^{\tp}\GenX\rsv_i|\\
&\le\spec{\GenX}\sum_i\sing_i\\
&=\spec{\GenX}\,\nuc{\GenY}\,.
\end{align}

In part~(b), we show that the bound of part~(a) is obtained on the spectral-norm unit ball. Invoking part~(a), we see that every $\GenX$ with $\spec{\GenX}\le1$ satisfies $\innerF{\GenX}{\GenY}\le\nuc{\GenY}$. Let $\GenY=\LeftSing_{\GenY}\SingMat_{\GenY}\RightSing_{\GenY}^{\tp}$ be the compact singular value decomposition, with $r$ as the rank of $\GenY$, and take $\GenX=\polar(\GenY)=\LeftSing_{\GenY}\RightSing_{\GenY}^{\tp}$, which has $\spec{\GenX}=1$. We can 1.~use the definition of the Frobenius inner product, 2.~use $\LeftSing_{\GenY}^{\tp}\LeftSing_{\GenY}=\Id_r$ and the cyclic property of the trace, 3.~use $\RightSing_{\GenY}^{\tp}\RightSing_{\GenY}=\Id_r$, and 4.~use the definition of the nuclear norm to obtain
\begin{align}
\innerF{\polar(\GenY)}{\GenY}
&=\tr(\RightSing_{\GenY}\LeftSing_{\GenY}^{\tp}\LeftSing_{\GenY}\SingMat_{\GenY}\RightSing_{\GenY}^{\tp})\\
&=\tr(\SingMat_{\GenY}\RightSing_{\GenY}^{\tp}\RightSing_{\GenY})\\
&=\tr(\SingMat_{\GenY})\\
&=\nuc{\GenY}\,.
\end{align}

In part~(c), we find an upper bound for the nuclear norm of a product. We can 1.~apply part~(b) to $\GenA_1\GenY\GenA_2$, 2.~move the two side factors across the inner product with Equation~\eqref{eq:adjoint}, 3.~apply part~(a), and 4.~use that the spectral norm is submultiplicative, $\spec{\GenA\GenB}\le\spec{\GenA}\spec{\GenB}$, and invariant under transposition, $\spec{\GenA^{\tp}}=\spec{\GenA}$, together with $\spec{\GenX}\le1$, to obtain
\begin{align}
\nuc{\GenA_1\GenY\GenA_2}
&=\max_{\spec{\GenX}\le1}\innerF{\GenX}{\GenA_1\GenY\GenA_2}\\
&=\max_{\spec{\GenX}\le1}\innerF{\GenA_1^{\tp}\GenX\GenA_2^{\tp}}{\GenY}\\
&\le\max_{\spec{\GenX}\le1}\spec{\GenA_1^{\tp}\GenX\GenA_2^{\tp}}\,\nuc{\GenY}\\
&\le\spec{\GenA_1}\,\nuc{\GenY}\,\spec{\GenA_2}\,.\qedhere
\end{align}
\end{proof}

\paragraph{Fact 4 (Matrix order).} The following two results on the L\"owner order are used in the proofs of Theorem~\ref{thm:persistent} and Proposition~\ref{cor:ema}.

\begin{lemma}[L\"owner--Heinz order monotonicity]
\label{lem:loewner-heinz}
Let $\GenA\succeq\GenB\succ0$ and $0<\pow\le1$. Then
\begin{equation}
\GenA^{\pow}\succeq\GenB^{\pow}\,.
\end{equation}
Consequently, since inversion reverses the L\"owner order on positive definite matrices,
\begin{equation}
\GenA^{-\pow}\preceq\GenB^{-\pow}\,.
\end{equation}
\end{lemma}

We use Lemma~\ref{lem:loewner-heinz} without proof; see \citet{bhatia1997matrix}.

\begin{lemma}[Monotonicity of a two-sided trace form]
\label{lem:tracemono}
For a matrix $\GenM\in\R^{\outdim\times\indim}$ and positive semidefinite matrices $\GenA\in\R^{\outdim\times\outdim}$ and $\GenB\in\R^{\indim\times\indim}$, let
\begin{equation}
\phi_{\GenM}(\GenA,\GenB)\coloneqq\tr(\GenM^{\tp}\GenA\GenM\GenB)\,.
\end{equation}
If $\GenA\succeq\GenA'\succeq0$, then $\phi_{\GenM}(\GenA,\GenB)\ge\phi_{\GenM}(\GenA',\GenB)$. If $\GenB\succeq\GenB'\succeq0$, then $\phi_{\GenM}(\GenA,\GenB)\ge\phi_{\GenM}(\GenA,\GenB')$.
\end{lemma}
\begin{proof}
We need to show that the difference of the two trace forms is a squared Frobenius norm. For the first argument, we can 1.~use linearity of the trace, 2.~write $\GenA-\GenA'=(\GenA-\GenA')^{1/2}(\GenA-\GenA')^{1/2}$ and apply the cyclic property of the trace, 3.~write $\GenB=\GenB^{1/2}\GenB^{1/2}$ and use that $\tr(\GenC\GenC^{\tp})=\frob{\GenC}^2$ for $\GenC=(\GenA-\GenA')^{1/2}\GenM\GenB^{1/2}$, and 4.~use that a squared norm is nonnegative to obtain
\begin{align}
\phi_{\GenM}(\GenA,\GenB)-\phi_{\GenM}(\GenA',\GenB)
&=\tr\bigl(\GenM^{\tp}(\GenA-\GenA')\GenM\GenB\bigr)\\
&=\tr\bigl((\GenA-\GenA')^{1/2}\GenM\GenB\GenM^{\tp}(\GenA-\GenA')^{1/2}\bigr)\\
&=\frob{(\GenA-\GenA')^{1/2}\GenM\GenB^{1/2}}^2\\
&\ge0\,.
\end{align}
For the second argument, the cyclic property of the trace gives $\phi_{\GenM}(\GenA,\GenB)=\tr(\GenM\GenB\GenM^{\tp}\GenA)=\phi_{\GenM^{\tp}}(\GenB,\GenA)$, so applying the same argument to $\GenM^{\tp}$, with the roles of the two arguments exchanged, gives $\phi_{\GenM}(\GenA,\GenB)\ge\phi_{\GenM}(\GenA,\GenB')$,
as desired.
\end{proof}

\subsection{History-Weighted Norm in Mode Coordinates}
\label{app:price}
We now prove Equation~\eqref{eq:price}, which writes the history-weighted norm of the update $\dW$ in the eigenbases of $\StatL$ and $\StatR$. With $\Stepmode=\EigVec_{\StatL}^{\tp}\dW\EigVec_{\StatR}$, the component of $\dW$ along the left eigenvector $i$ and the right eigenvector $j$ is $\Stepmodeel_{ij}$, and the equation states that $\LRnorm{\dW}^2=\sum_{i,j}(\eigL_i\eigR_j)^{\ShExp}\,\Stepmodeel_{ij}^{2}$.
\begin{proof} 
We can 1.~use the definition of the history-weighted norm, 2.~insert $\dW=\EigVec_{\StatL}\Stepmode\EigVec_{\StatR}^{\tp}$ and the eigendecompositions of $\StatL^{\ShExp/2}$ and $\StatR^{\ShExp/2}$, 3.~use $\EigVec_{\StatL}^{\tp}\EigVec_{\StatL}=\Id_m$ and $\EigVec_{\StatR}^{\tp}\EigVec_{\StatR}=\Id_n$, 4.~apply the orthogonal invariance Equation~\eqref{eq:orthinv}, and 5.~use that $\EigMatL^{\ShExp/2}$ and $\EigMatR^{\ShExp/2}$ are diagonal, so that the $(i,j)$ entry of $\EigMatL^{\ShExp/2}\Stepmode\EigMatR^{\ShExp/2}$ is $\eigL_i^{\ShExp/2}\Stepmodeel_{ij}\eigR_j^{\ShExp/2}$, to obtain
\begin{align}
\LRnorm{\dW}^2
&=\frob[\big]{\StatL^{\ShExp/2}\dW\StatR^{\ShExp/2}}^2\\
&=\frob[\big]{\EigVec_{\StatL}\EigMatL^{\ShExp/2}\EigVec_{\StatL}^{\tp}\,\EigVec_{\StatL}\Stepmode\EigVec_{\StatR}^{\tp}\,\EigVec_{\StatR}\EigMatR^{\ShExp/2}\EigVec_{\StatR}^{\tp}}^2\\
&=\frob[\big]{\EigVec_{\StatL}\EigMatL^{\ShExp/2}\Stepmode\EigMatR^{\ShExp/2}\EigVec_{\StatR}^{\tp}}^2\\
&=\frob[\big]{\EigMatL^{\ShExp/2}\Stepmode\EigMatR^{\ShExp/2}}^2\\
&=\sum_{i,j}(\eigL_i\eigR_j)^{\ShExp}\,\Stepmodeel_{ij}^{2}\,.
\end{align}
\qedhere
\end{proof}

\subsection{Proof of Proposition~\ref{prop:steepest} (Steepest Descent)}
\label{proof:steepest}
\begin{proof}
In part~(a), we show that the Muon step $-\lr\,\polar(\Grad)$ minimizes $\innerF{\Grad}{\dW}$ over all steps with $\spec{\dW}\le\lr$, with minimum value $-\lr\nuc{\Grad}$. We first derive a lower bound on $\innerF{\Grad}{\dW}$ over the spectral-norm ball and then show that the Muon step achieves this lower bound. For every step with $\spec{\dW}\le\lr$, we can 1.~apply Lemma~\ref{lem:holder}(a), and 2.~use the constraint $\spec{\dW}\le\lr$ to obtain
\begin{align}
\innerF{\Grad}{\dW}
&\ge-\nuc{\Grad}\,\spec{\dW}\\
&\ge-\lr\,\nuc{\Grad}\,.
\end{align}
For the Muon step, which has spectral norm $\lr$, we can 1.~take the scalar out of the inner product, and 2.~apply Lemma~\ref{lem:holder}(b)  to obtain
\begin{align}
\innerF{\Grad}{-\lr\,\polar(\Grad)}
&=-\lr\,\innerF{\polar(\Grad)}{\Grad}\\
&=-\lr\,\nuc{\Grad}\,.
\end{align}
Hence the Muon step is a minimizer and the optimal decrease is $\lr\nuc{\Grad}$. The minimizer is unique when $\Grad$ has full rank; otherwise, the minimizer is not unique.

In part~(b), we show that the unique minimizer of
\begin{equation}
\phi(\dW)=\innerF{\Grad}{\dW}+\frac{1}{2\lr}\LRnorm{\dW}^2
\end{equation}
over all matrices $\dW$ is $\dW^\star=-\lr\,\StatL^{-\ShExp}\Grad\StatR^{-\ShExp}$. We first show that $\phi$ is strictly convex and then solve its first-order optimality condition. The map $\dW\mapsto\StatL^{\ShExp/2}\dW\StatR^{\ShExp/2}$ is linear and injective because $\StatL$ and $\StatR$ are positive definite. Hence $\LRnorm{\dW}^2=\frob{\StatL^{\ShExp/2}\dW\StatR^{\ShExp/2}}^2$ is a strictly convex quadratic function of $\dW$, and adding the linear term $\innerF{\Grad}{\dW}$ preserves strict convexity, so a stationary point of $\phi$ is its unique global minimizer. By Equation~\eqref{eq:adjoint} and the symmetry of $\StatL^{\ShExp/2}$ and $\StatR^{\ShExp/2}$, the penalty term can be written as
\begin{equation}
\LRnorm{\dW}^2
=\innerF{\StatL^{\ShExp/2}\dW\StatR^{\ShExp/2}}{\StatL^{\ShExp/2}\dW\StatR^{\ShExp/2}}
=\innerF{\dW}{\StatL^{\ShExp}\dW\StatR^{\ShExp}}\,,
\end{equation}
whose gradient with respect to $\dW$ is $2\StatL^{\ShExp}\dW\StatR^{\ShExp}$. Setting the gradient of $\phi$ to zero at $\dW^\star$ then gives
\begin{align}
0
&=\nabla_{\dW}\phi(\dW^\star)\\
&=\Grad+\frac{1}{\lr}\StatL^{\ShExp}\dW^\star\StatR^{\ShExp}\,.
\end{align}
Multiplying this identity from the left by $\StatL^{-\ShExp}$ and from the right by $\StatR^{-\ShExp}$ gives $\dW^\star=-\lr\,\StatL^{-\ShExp}\Grad\StatR^{-\ShExp}$.
\end{proof}

\subsection{Proof of Proposition~\ref{prop:scale} (Scale Channel)}
\label{proof:scale}
\begin{proof}
Here, we derive an upper bound on the spectral norm of the Shampoo step in terms of the energy carried by the accumulated gradient statistics on the subspaces spanned by the gradients. Let ${\Proj_{\mathcal{S}}}$ and ${\Proj_{\mathcal{T}}}$ be the orthogonal projectors onto $\mathcal{S}_t$ and $\mathcal{T}_t$. Since $\mathcal{S}_t=\operatorname{range}(\StatL_t-\damp\Id_m)$ is spanned by eigenvectors of $\StatL_t$, the projector $\Proj_{\mathcal{S}}$ commutes with $\StatL_t^{-\ShExp}$. Moreover, the columns of $\Grad_t$ lie in $\mathcal{S}_t$ because $\Grad_t\Grad_t^{\tp}$ is one of the positive semidefinite summands of $\StatL_t-\damp\Id_m$ in Equation~\ref{eq:stats}, so $\Proj_{\mathcal{S}}\Grad_t=\Grad_t$. The analogous argument on the right gives $\Grad_t\Proj_{\mathcal{T}}=\Grad_t$, and therefore $\Proj_{\mathcal{S}}\Grad_t\Proj_{\mathcal{T}} = \Grad_t$.
 Consequently, we can 1.~insert the two projectors, 2.~use submultiplicativity of the spectral norm, 3.~use that $\StatL_t^{-\ShExp}{\Proj_{\mathcal{S}}}$ has eigenvalues $\eigL_i^{-\ShExp}$ on $\mathcal{S}_t$ and zero elsewhere, and similarly on the right, and 4.~use that the smallest eigenvalues of $\StatL_t$ on $\mathcal{S}_t$ and of $\StatR_t$ on $\mathcal{T}_t$ are at least as large as their corresponding global smallest eigenvalues, to obtain
\begin{align}
\spec{\StatL_t^{-\ShExp}\Grad_t\StatR_t^{-\ShExp}}
&=\spec[\big]{\bigl(\StatL_t^{-\ShExp}{\Proj_{\mathcal{S}}}\bigr)\,\Grad_t\,\bigl({\Proj_{\mathcal{T}}}\StatR_t^{-\ShExp}\bigr)}\\
&\le\spec[\big]{\StatL_t^{-\ShExp}{\Proj_{\mathcal{S}}}}\,\spec{\Grad_t}\,\spec[\big]{{\Proj_{\mathcal{T}}}\StatR_t^{-\ShExp}}\\
&=\frac{\spec{\Grad_t}}{\bigl(\lmin(\StatL_t|\mathcal{S}_t)\,\gmin(\StatR_t|\mathcal{T}_t)\bigr)^{\ShExp}}\\
&\le\frac{\spec{\Grad_t}}{\bigl(\lmin(\StatL_t)\,\gmin(\StatR_t)\bigr)^{\ShExp}}\,.
\end{align}
For comparison with Muon, if $\Grad_t=\LeftSing\SingMat\RightSing^{\tp}$ is the compact singular value decomposition, then for $c>0$ the matrix $c\,\Grad_t=\LeftSing(c\,\SingMat)\RightSing^{\tp}$ has the same singular vectors, so $\polar(c\,\Grad_t)=\polar(\Grad_t)$ and the Muon step has spectral norm $\lr$ regardless of the size of the gradient. With momentum, Muon applies the polar map to its momentum buffer, and the same argument applies to the buffer.

\end{proof}

\begin{takeaway}
The spectral norm of the Ungrafted Shampoo step is upper bounded in terms of the accumulated energy of the directions that the gradients have used. For a fixed gradient norm, larger minimum eigenvalues
on these subspaces reduce this bound. In contrast, the idealized Muon step has spectral norm $\lr$ for a nonzero gradient, so Muon has no analogous history-dependent scale channel.
\end{takeaway}

\subsection{Proof of Theorem~\ref{thm:persistent} (Persistent Protection)}
\label{app:persist}

\begin{proof}
In part~(a),
we express the interference in the eigenbases of the accumulated factors. We can 1.~insert the Shampoo update, 2.~move the symmetric preconditioners onto $\Jac$ using the fact of moving factors across the inner product (Equation~\eqref{eq:adjoint}), 3.~insert the eigendecompositions $\StatL_t^{-\ShExp}=\EigVec_{\StatL}\EigMatL^{-\ShExp}\EigVec_{\StatL}^{\tp}$ and $\StatR_t^{-\ShExp}=\EigVec_{\StatR}\EigMatR^{-\ShExp}\EigVec_{\StatR}^{\tp}$, 4.~move $\EigVec_{\StatL}$ and $\EigVec_{\StatR}^{\tp}$ onto $\Grad_t$ with Equation~\eqref{eq:adjoint}, 5.~use the definitions of $\Gradmode$ and $\Jacmode$, and 6.~use that $\EigMatL^{-\ShExp}$ and $\EigMatR^{-\ShExp}$ are diagonal to expand the inner product entrywise and obtain
\begin{align}
\innerF{\dW_t}{\Jac}
&=-\lr\innerF{\StatL_t^{-\ShExp}\Grad_t\StatR_t^{-\ShExp}}{\Jac}\\
&=-\lr\innerF{\Grad_t}{\StatL_t^{-\ShExp}\Jac\StatR_t^{-\ShExp}}\\
&=-\lr\innerF{\Grad_t}{\EigVec_{\StatL}\EigMatL^{-\ShExp}\EigVec_{\StatL}^{\tp}\Jac\EigVec_{\StatR}\EigMatR^{-\ShExp}\EigVec_{\StatR}^{\tp}}\\
&=-\lr\innerF{\EigVec_{\StatL}^{\tp}\Grad_t\EigVec_{\StatR}}{\EigMatL^{-\ShExp}\bigl(\EigVec_{\StatL}^{\tp}\Jac\EigVec_{\StatR}\bigr)\EigMatR^{-\ShExp}}\\
&=-\lr\innerF{\Gradmode}{\EigMatL^{-\ShExp}\Jacmode\EigMatR^{-\ShExp}}\\
&=-\lr\sum_{i,j}\frac{\Gradmodeel_{ij}\Jacmodeel_{ij}}{(\eigL_i\eigR_j)^{\ShExp}}\,,
\end{align}

In part~(b), 
we find an upper bound for the absolute value of our defined interference term using the preconditioned size of $\Jac$. We can 1.~use the first two steps of part~(a), 2.~apply the Cauchy--Schwarz inequality for the Frobenius inner product, and 3.~use the definition of $\kappa_t(\Jac)$ to obtain
\begin{align}
\bigl|\innerF{\dW_t}{\Jac}\bigr|
&=\lr\,\bigl|\innerF{\Grad_t}{\StatL_t^{-\ShExp}\Jac\StatR_t^{-\ShExp}}\bigr|\\
&\le\lr\frob{\Grad_t}\frob[\big]{\StatL_t^{-\ShExp}\Jac\StatR_t^{-\ShExp}}\\
&=\lr\frob{\Grad_t}\kappa_t(\Jac)\,.
\end{align}

In part~(c), we show that the sum accumulation cannot increase $\kappa_t(\Jac)$. For $s\le t$, the accumulated statistics grow in the L\"owner order, $\StatL_t-\StatL_s=\sum_{s<r\le t}\Grad_r\Grad_r^{\tp}\succeq0$ and $\StatR_t-\StatR_s=\sum_{s<r\le t}\Grad_r^{\tp}\Grad_r\succeq0$. Since $0<2\ShExp\le1$, Lemma~\ref{lem:loewner-heinz} gives $\StatL_t^{-2\ShExp}\preceq\StatL_s^{-2\ShExp}$ and $\StatR_t^{-2\ShExp}\preceq\StatR_s^{-2\ShExp}$. We can 1.~use the definition of $\kappa_t(\Jac)$, 2.~write the squared Frobenius norm as a trace and use the cyclic property and the symmetry of the factors, 3.~apply Lemma~\ref{lem:tracemono} in the first argument, 4.~apply Lemma~\ref{lem:tracemono} in the second argument, and 5.~use the first two steps in reverse at step $s$ to obtain
\begin{align}
\kappa_t(\Jac)^2
&=\frob[\big]{\StatL_t^{-\ShExp}\Jac\StatR_t^{-\ShExp}}^2\\
&=\tr\bigl(\Jac^{\tp}\StatL_t^{-2\ShExp}\Jac\StatR_t^{-2\ShExp}\bigr)\\
&\le\tr\bigl(\Jac^{\tp}\StatL_s^{-2\ShExp}\Jac\StatR_t^{-2\ShExp}\bigr)\\
&\le\tr\bigl(\Jac^{\tp}\StatL_s^{-2\ShExp}\Jac\StatR_s^{-2\ShExp}\bigr)\\
&=\kappa_s(\Jac)^2\,.
\end{align}
Taking square roots gives $\kappa_t(\Jac)\le\kappa_s(\Jac)$.
\end{proof}

\begin{remark}[Stale inverse roots]
\label{rem:stale-roots}
If the inverse roots are refreshed only at steps $\tau(t)\le t$, the applied update uses $\StatL_{\tau(t)}$ and $\StatR_{\tau(t)}$. Since $\tau(t)$ is non-decreasing and the underlying statistics use sum accumulation, Theorem~\ref{thm:persistent}(c) implies that the corresponding protection factor is piecewise constant between refreshes and non-increasing at refresh times. The result applies once preconditioning begins.
\end{remark}
\subsection{Proof of Remark~\ref{rem:rankone} (Rank-One Case)}
\label{app:rankone}
\begin{proof}
We need to evaluate $\kappa_t(\Jac)$ for a rank-one Jacobian and to tighten the bound of Theorem~\ref{thm:persistent}(b). For $\Jac=\dold\act^{\tp}$, we can 1.~use the definition of $\kappa_t$, 2.~regroup the product as an outer product of two vectors, and 3.~use that the Frobenius norm of an outer product is the product of the two vector norms to obtain
\begin{align}
\kappa_t(\Jac)
&=\frob[\big]{\StatL_t^{-\ShExp}\dold\act^{\tp}\StatR_t^{-\ShExp}}\\
&=\frob[\big]{\bigl(\StatL_t^{-\ShExp}\dold\bigr)\bigl(\StatR_t^{-\ShExp}\act\bigr)^{\tp}}\\
&=\norm{\StatL_t^{-\ShExp}\dold}\,\norm{\StatR_t^{-\ShExp}\act}\,.
\end{align}
For the tighter bound, we can 1.~use the first two steps of the proof of Theorem~\ref{thm:persistent}(a), 2.~write the inner product with the rank-one matrix as a bilinear form, using the symmetry of the factors, 3.~apply $|\vct{u}^{\tp}\Grad_t\vct{v}|\le\spec{\Grad_t}\norm{\vct{u}}\,\norm{\vct{v}}$, and 4.~use the expression for $\kappa_t(\Jac)$ above to obtain
\begin{align}
\bigl|\innerF{\dW_t}{\Jac}\bigr|
&=\lr\,\bigl|\innerF{\Grad_t}{\StatL_t^{-\ShExp}\dold\act^{\tp}\StatR_t^{-\ShExp}}\bigr|\\
&=\lr\,\bigl|\bigl(\StatL_t^{-\ShExp}\dold\bigr)^{\tp}\Grad_t\bigl(\StatR_t^{-\ShExp}\act\bigr)\bigr|\\
&\le\lr\,\spec{\Grad_t}\,\norm{\StatL_t^{-\ShExp}\dold}\,\norm{\StatR_t^{-\ShExp}\act}\\
&=\lr\,\spec{\Grad_t}\,\kappa_t(\Jac)\,.\qedhere
\end{align}
Compare with Theorem~\ref{thm:persistent}(b).

\end{proof}

\subsection{Proof of Corollary~\ref{cor:drift} (Evolving Old-Task Jacobian)}
\label{app:drift}

\begin{proof}
We need to separate the persistent protection of the earlier Jacobian from the change of the Jacobian along the trajectory. We can 1.~use the definition of $\kappa_t$, 2.~add and subtract $\Jold^{(s)}$, 3.~apply the triangle inequality and the definition of $\kappa_t$, and 4.~apply Theorem~\ref{thm:persistent}(c) to the fixed matrix $\Jold^{(s)}$ to obtain
\begin{align}
\kappa_t\bigl(\Jold^{(t)}\bigr)
&=\frob[\big]{\StatL_t^{-\ShExp}\Jold^{(t)}\StatR_t^{-\ShExp}}\\
&=\frob[\big]{\StatL_t^{-\ShExp}\bigl(\Jold^{(s)}+\Jold^{(t)}-\Jold^{(s)}\bigr)\StatR_t^{-\ShExp}}\\
&\le\kappa_t\bigl(\Jold^{(s)}\bigr)+\frob[\big]{\StatL_t^{-\ShExp}(\Jold^{(t)}-\Jold^{(s)})\StatR_t^{-\ShExp}}\\
&\le\kappa_s\bigl(\Jold^{(s)}\bigr)+\frob[\big]{\StatL_t^{-\ShExp}(\Jold^{(t)}-\Jold^{(s)})\StatR_t^{-\ShExp}}\,.
\end{align}
The interference bound follows by inserting this into Theorem~\ref{thm:persistent}(b) applied to $\Jold^{(t)}$.
\end{proof}

\subsection{Proof of Proposition~\ref{cor:ema} (Finite Memory under EMA)}
\label{app:emaproof}

\begin{proof}
In part~(a), we show that an EMA can increase $\kappa_t(\Jac)$ by at most the factor $\beta_2^{-2\ShExp k}$. We first compare the damped factors in the L\"owner order. We can 1.~use the definition of $\StatL_t$, 2.~unroll the recursion from $s$ to $t$, 3.~drop the positive semidefinite sum of later gradients, 4.~use $\beta_2^k\le1$ for the damping term, and 5.~use the definition of $\StatL_s$ to obtain
\begin{align}
\StatL_t
&=\damp\Id_m+\mat{S}^{L}_t\\
&=\damp\Id_m+\beta_2^k\mat{S}^{L}_s+(1-\beta_2)\sum_{s<r\le t}\beta_2^{t-r}\Grad_r\Grad_r^{\tp}\\
&\succeq\damp\Id_m+\beta_2^k\mat{S}^{L}_s\\
&\succeq\beta_2^k\bigl(\damp\Id_m+\mat{S}^{L}_s\bigr)\\
&=\beta_2^k\StatL_s\,.
\end{align}
In the same way, $\StatR_t\succeq\beta_2^k\StatR_s$. Since $0<2\ShExp\le1$, Lemma~\ref{lem:loewner-heinz} gives $\StatL_t^{-2\ShExp}\preceq\beta_2^{-2\ShExp k}\StatL_s^{-2\ShExp}$ and $\StatR_t^{-2\ShExp}\preceq\beta_2^{-2\ShExp k}\StatR_s^{-2\ShExp}$. We can then 1.~write $\kappa_t(\Jac)^2$ as a trace, as in the proof of Theorem~\ref{thm:persistent}(c), 2.~apply Lemma~\ref{lem:tracemono} in the first argument, 3.~apply Lemma~\ref{lem:tracemono} in the second argument, and 4.~use the definition of $\kappa_s(\Jac)$ to obtain
\begin{align}
\kappa_t(\Jac)^2
&=\tr\bigl(\Jac^{\tp}\StatL_t^{-2\ShExp}\Jac\StatR_t^{-2\ShExp}\bigr)\\
&\le\beta_2^{-2\ShExp k}\tr\bigl(\Jac^{\tp}\StatL_s^{-2\ShExp}\Jac\StatR_t^{-2\ShExp}\bigr)\\
&\le\beta_2^{-4\ShExp k}\tr\bigl(\Jac^{\tp}\StatL_s^{-2\ShExp}\Jac\StatR_s^{-2\ShExp}\bigr)\\
&=\beta_2^{-4\ShExp k}\kappa_s(\Jac)^2\,.
\end{align}
Taking square roots proves Equation~\eqref{eq:ema-general}.

In part~(b), we can 1.~use the definition of $\kappa_t$ and add and subtract $\Jold^{(s)}$ term, 2.~apply the triangle inequality and the definition of $\kappa_t$, and 3.~apply part~(a) to the fixed matrix $\Jold^{(s)}$ to obtain
\begin{align}
\kappa_t\bigl(\Jold^{(t)}\bigr)
&=\frob[\big]{\StatL_t^{-\ShExp}\bigl(\Jold^{(s)}+\Jold^{(t)}-\Jold^{(s)}\bigr)\StatR_t^{-\ShExp}}\\
&\le\kappa_t\bigl(\Jold^{(s)}\bigr)+\frob[\big]{\StatL_t^{-\ShExp}(\Jold^{(t)}-\Jold^{(s)})\StatR_t^{-\ShExp}}\\
&\le\beta_2^{-2\ShExp k}\kappa_s\bigl(\Jold^{(s)}\bigr)+\frob[\big]{\StatL_t^{-\ShExp}(\Jold^{(t)}-\Jold^{(s)})\StatR_t^{-\ShExp}}\,.
\end{align}

In part~(c), we compute the exact ratio when the two directions of a rank-one $\Jac$ are not refreshed. We can 1.~unroll the left recursion and apply it to $\dold$, and 2.~use $\Grad_r^{\tp}\dold=0$ for $s<r\le t$ together with $\mat{S}^{L}_s\dold=\omega\dold$ to obtain
\begin{align}
\mat{S}^{L}_t\dold
&=\beta_2^k\mat{S}^{L}_s\dold+(1-\beta_2)\sum_{s<r\le t}\beta_2^{t-r}\Grad_r\bigl(\Grad_r^{\tp}\dold\bigr)\\
&=\beta_2^k\omega\,\dold\,.
\end{align}
Thus $\dold$ is an eigenvector of $\StatL_t$ with eigenvalue $\damp+\beta_2^k\omega$ and of $\StatL_s$ with eigenvalue $\damp+\omega$. We can 1.~evaluate the two inverse powers on this eigenvector, and 2.~cancel $\norm{\dold}$ to obtain
\begin{align}
\frac{\norm{\StatL_t^{-\ShExp}\dold}}{\norm{\StatL_s^{-\ShExp}\dold}}
&=\frac{(\damp+\beta_2^k\omega)^{-\ShExp}\norm{\dold}}{(\damp+\omega)^{-\ShExp}\norm{\dold}}\\
&=\left(\frac{\damp+\omega}{\damp+\beta_2^k\omega}\right)^{\ShExp}\,.
\end{align}
The same argument with $\Grad_r\act=0$ gives the right-hand ratio with $\omega'$. By Remark~\ref{rem:rankone}, $\kappa_t(\Jac)=\norm{\StatL_t^{-\ShExp}\dold}\,\norm{\StatR_t^{-\ShExp}\act}$, so multiplying the two ratios proves Equation~\eqref{eq:ema-pure-decay}.

The proposition considers the uncorrected EMA states. With bias correction, $\widehat{\mat{S}}^{L}_t=\mat{S}^{L}_t/(1-\beta_2^t)$ and similarly on the right. Unrolling gives
$\widehat{\mat{S}}^{L}_t\succeq c\beta_2^k\widehat{\mat{S}}^{L}_s$ with $c=(1-\beta_2^s)/(1-\beta_2^t)\in(0,1]$; so the same argument applies replacing
$\beta_2^k$ by $c\beta_2^k$. Bias correction changes the finite-step constants but not the exponential decay rate of an unrefreshed EMA contribution.
\end{proof}
\begin{takeaway}
Under EMA, historical protection is temporary: if an old-task direction is not revisited by 
subsequent gradients, the corresponding accumulated statistics decay geometrically as $\beta_2^k$. As a result, the inverse 
preconditioners become less suppressive along that direction, and $\kappa_t(J)$ can increase over time. Thus, unlike sum accumulation, EMA provides only finite-memory protection of previously learned directions.
\end{takeaway}

\subsection{Proof of Proposition~\ref{prop:fresh} (Fresh-Direction Plasticity)}
\label{app:freshproof}
\begin{proof}
 We derive a lower bound on the first-order progress of the current step in terms of the energy that the accumulated factors carry along the current gradient. In part~(a), we can 1.~use the definition of progress, 2.~apply Theorem~\ref{thm:persistent}(a) with $\Jac$ replaced by $\Grad_t$ and change the sign, 3.~use the lower bound $(\eigL_i\eigR_j)^{-\ShExp}\ge(\lmax(\StatL_t)\gmax(\StatR_t))^{-\ShExp}$, which holds because $\eigL_i\le\lmax(\StatL_t)$ and $\eigR_j\le\gmax(\StatR_t)$, and 4.~use orthogonal invariance, $\sum_{i,j}\Gradmodeel_{ij}^2=\frob{\Gradmode}^2=\frob{\Grad_t}^2$ for $\Gradmode=\EigVec_{\StatL}^{\tp}\Grad_t\EigVec_{\StatR}$, to obtain
\begin{align}
\progress^{\mathrm{Shampoo}}
&=\innerF{\Grad_t}{-\dW_t}\\
&=\lr\sum_{i,j}\Gradmodeel_{ij}^2(\eigL_i\eigR_j)^{-\ShExp}\\
&\ge\lr\bigl(\lmax(\StatL_t)\gmax(\StatR_t)\bigr)^{-\ShExp}\sum_{i,j}\Gradmodeel_{ij}^2\\
&=\lr\bigl(\lmax(\StatL_t)\gmax(\StatR_t)\bigr)^{-\ShExp}\frob{\Grad_t}^2\,.
\end{align}

In part~(b), we note that eigenvectors span every invariant subspace of a symmetric matrix, so we may choose the eigenbases of $\StatL_t$ and $\StatR_t$ to contain bases of the two invariant subspaces. In these bases $\Gradmodeel_{ij}\neq0$ only when $\eigL_i\le\lambda_{\mathrm{fresh}}$ and $\eigR_j\le\gamma_{\mathrm{fresh}}$. We can 1.~use the definition of progress, 2.~apply Theorem~\ref{thm:persistent}(a) with $\Jac$ replaced by $\Grad_t$ and change the sign, 3.~bound every weight of a nonzero term from below by $(\lambda_{\mathrm{fresh}}\gamma_{\mathrm{fresh}})^{-\ShExp}$, and 4.~use orthogonal invariance to obtain
\begin{align}
\progress^{\mathrm{Shampoo}}
&=\innerF{\Grad_t}{-\dW_t}\\
&=\lr\sum_{i,j}\Gradmodeel_{ij}^2(\eigL_i\eigR_j)^{-\ShExp}\\
&\ge\lr\bigl(\lambda_{\mathrm{fresh}}\gamma_{\mathrm{fresh}}\bigr)^{-\ShExp}\sum_{i,j}\Gradmodeel_{ij}^2\\
&=\lr\bigl(\lambda_{\mathrm{fresh}}\gamma_{\mathrm{fresh}}\bigr)^{-\ShExp}\frob{\Grad_t}^2\,.
\end{align}
\end{proof}

\section{Experimental Details and Further Results}
\label{app:experiments}
This section provides experimental details and further results for each architecture: MLPs with two and three classes per task, a ViT,  a \resnet, and a pretrained \gptTWO. We describe them in this order, starting with the setting of MLP experiments. All reported accuracies, including those used for
learning-rate and continual-learning hyperparameter
selection, are measured on the test split;
we do not use a separate validation set.

\subsection{MLP}
\label{app:details}

This subsection collects all experiments with the MLP. We first give the data, model, optimizers, and learning-rate selection. We then report the results on the full sequence at all learning rates, the ablations of the optimizer state (Appendix~\ref{app:ablations}), and the comparison with continual learning methods (Appendix~\ref{app:clmethods}).

\paragraph{Data.} We use \FMINST \citep{xiao2017fashion}, which is released under the MIT license,\footnote{\url{https://github.com/zalandoresearch/fashion-mnist}} and \cifarTEN \citep{krizhevsky2009learning}. Each \FMINST image has $28{\times}28$ pixels and is flattened into a vector of length $784$. Each \cifarTEN image has $32{\times}32{\times}3$ pixels; it is normalized per channel and flattened into a vector of length $3072$. Every task uses all training and test images of its classes: with two classes per task, this gives $12{,}000$ training and $2{,}000$ test images on \FMINST and $10{,}000$ training and $2{,}000$ test images on \cifarTEN. For Fashion-MNIST, the five tasks are defined by the class pairs $(0,8)$, $(3,4)$, $(1,7)$, $(5,2)$, and $(6,9)$. For CIFAR-10, the class pairs are $(0,1)$, $(2,3)$, $(4,5)$, $(6,7)$, and $(8,9)$.
Each task is trained for $100$ epochs with
a batch size of $256$.
\paragraph{Model.} We use a shared MLP with three hidden layers of uniform width 256 and ReLU activations. The input dimension is 784 for \FMINST and 3072 for \cifarTEN. Each task has a separate linear classification head that maps the shared representation to two logits, resulting in five task-specific heads.

\paragraph{Seeds and hardware.} Throughout this paper, every experiment uses the three seeds $10$, $50$ and $100$, which control the initialization and the order of the data. For a given seed, all optimizers start from the same initialization and see the same data stream. All experiments ran on a single NVIDIA RTX 4090.

\paragraph{Optimizers.}
\begin{itemize}\itemsep0pt
\item \emph{Ungrafted Shampoo:} Meta's Distributed Shampoo implementation \citep{shi2023distributed}, applied to all parameters. The statistics are summed over all steps ($\beta_1=0$, $\beta_2=1$) and carried across task boundaries, with damping $\damp=10^{-6}$, no weight decay, and no grafting. The inverse roots are refreshed every $50$ steps, starting at step $500$, and bias correction has no effect, since $\beta_1=0$ and $\beta_2=1$. The maximum preconditioner dimension is $1024$ for \FMINST and $3072$ for \cifarTEN.
\item \emph{Grafted Shampoo:} The same implementation as Ungrafted Shampoo, also applied to all parameters, with momentum $\beta_1=0.9$, EMA statistics with $\beta_2=0.999$, Adam grafting with $\beta_2=0.999$, and $\epsilon_{\mathrm{d}}=10^{-6}$. Grafting keeps the direction of each Shampoo step but replaces its size: in each block, the preconditioned Shampoo step is rescaled to have the same norm as the Adam update computed from the same gradient. Ungrafted Shampoo applies the preconditioned step directly, so the magnitude of its step is set based on the accumulated statistics (the scale channel of Section~\ref{sec:channels}).
\item \emph{Muon:} Muon is applied to the hidden weight matrices, with Nesterov momentum $0.95$ and five Newton--Schulz iterations; as in the reference implementation \citep{jordan2024muon}, each update of a matrix in $\R^{\outdim\times\indim}$ is scaled by $\max(1,\outdim/\indim)^{1/2}$. Biases and heads are trained by AdamW with learning rate $10^{-4}$ and $\beta=(0.9\,,0.95)$.
\item \emph{AdamW:} $\beta=(0.9\,,0.999)$, $\epsilon_{\mathrm{d}}=10^{-8}$ and no weight decay.
\item \emph{AdaGrad:} The PyTorch default settings with $\epsilon_{\mathrm{d}}=10^{-10}$; we also ran it with $\epsilon_{\mathrm{d}}=10^{-6}$.
\end{itemize}
Here, $\epsilon_{\mathrm{d}}$ denotes the small constant added to the denominator of diagonal updates, i.e., Adam grafting, AdamW, and AdaGrad.

\paragraph{Learning-rate grids.} The learning rates are chosen from the following grids:
\begin{itemize}\itemsep0pt
\item Ungrafted Shampoo: $\{5{\times}10^{-4}\,,10^{-3}\,,2{\times}10^{-3}\,,5{\times}10^{-3}\,,0.01\,,0.02\,,0.05\,,0.1\}$;
\item Grafted Shampoo and AdamW: $\{3{\times}10^{-5}\,,10^{-4}\,,3{\times}10^{-4}\,,10^{-3}\,,3{\times}10^{-3}\}$;
\item Muon: $\{5{\times}10^{-4}\,,10^{-3}\,,2{\times}10^{-3}\,,5{\times}10^{-3}\,,0.01\,,0.02\,,0.05\}$;
\item AdaGrad: $\{10^{-3}\,,3{\times}10^{-3}\,,0.01\,,0.03\,,0.1\}$.
\end{itemize}
We run the complete task sequence at every learning rate whose Task~1 accuracy is within $0.5$ percentage points of the best optimizer rate. This selection of candidate rates uses only Task~1, so each optimizer is tuned to learn as well as it can, and retention plays no role in it. 
In the selection step on \cifarTEN, the best Task~1 accuracies are $92.5\%$ (Muon), $91.2\%$ (Ungrafted Shampoo), $90.7\%$ (AdamW), and $90.7\%$ (Grafted Shampoo). Ungrafted Shampoo at $\lr\in\{0.02\,,0.05\,,0.1\}$ diverges on Task~2 and is not listed. 
Tables~\ref{tab:alllr} and~\ref{tab:alllrcifar} list all stable learning rate candidates in \FMINST and \cifarTEN, respectively. The shaded rows are the rates used in the comparison: the stable rate with the most forgetting for Ungrafted Shampoo and the stable rate with the least forgetting for each baseline, which favors the baselines.

\begin{figure}[t]
\centering
\includegraphics[width=\textwidth,height=0.80\textheight,keepaspectratio]{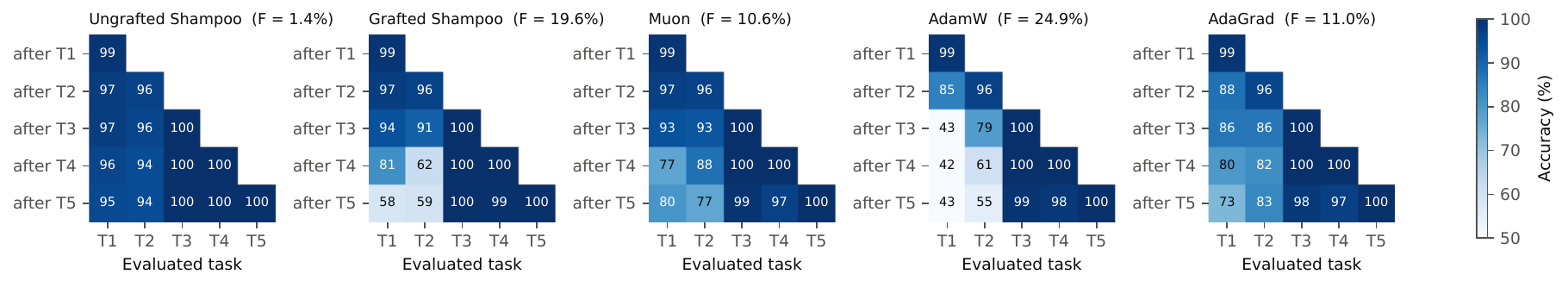}
\caption{\textbf{Accuracy matrices for the MLP on Split \FMINST, two classes per task.} Test accuracy (\%) on each task (columns) after training each task (rows), mean over three seeds, for all optimizers including AdaGrad. Each optimizer is shown at the rate reported in Table~\ref{tab:main}.}
\label{fig:accadagrad}
\end{figure}

\paragraph{Results on the full sequence, \FMINST.} Table~\ref{tab:alllr} gives final forgetting, final accuracy, and learning accuracy for every stable candidate rate, together with the forgetting of each seed. Figure~\ref{fig:accadagrad} shows the accuracy matrices at the reported learning rates, including AdaGrad. The diagonal entries are nearly identical across the optimizers, so all of them learn each new task equally well, and the differences appear in the columns. Under Ungrafted Shampoo, every earlier task stays close to the accuracy it had when it was learned. Under the baselines, the first two tasks lose much of their accuracy, and under AdamW, Task~1 falls close to chance. AdaGrad also accumulates a sum, but forgets more than Ungrafted Shampoo, in line with Section~\ref{sec:state}.

\begin{table}[t]
\caption{\textbf{Learning-rate sweep for the MLP on Split \FMINST, two classes per task.} Final forgetting, final accuracy, and learning accuracy (\%), mean $\pm$ s.d.\ over three seeds, and the forgetting of each seed, for all stable candidate rates. Shaded rows are the rates reported in Table~\ref{tab:main}.}
\label{tab:alllr}
\begin{center}\small
\resizebox{0.70\textwidth}{!}{%
\begin{tabular}{llcccl}
\toprule
 & & Forgetting\,$\downarrow$ & \multicolumn{2}{c}{Accuracy\,$\uparrow$} & \\
\cmidrule(lr){3-3}\cmidrule(lr){4-5}
\textbf{Optimizer} & \textbf{lr} & \textbf{F} & \textbf{Final} & \textbf{Learn} & \textbf{F per seed}\\
\midrule
Ungrafted Shampoo & 0.01 & 0.4 $\pm$ 0.1 & 98.6 $\pm$ 0.1 & 98.9 $\pm$ 0.0 & 0.4, 0.4, 0.5\\
Ungrafted Shampoo & 0.02 & 0.7 $\pm$ 0.1 & 98.4 $\pm$ 0.1 & 99.0 $\pm$ 0.0 & 0.8, 0.6, 0.7\\
\rowcolor{softpurple} Ungrafted Shampoo & 0.05 & 1.4 $\pm$ 0.8 & 97.9 $\pm$ 0.6 & 99.0 $\pm$ 0.1 & 1.2, 0.8, 2.3\\
\midrule
\rowcolor{softpurple} Grafted Shampoo & $3{\times}10^{-5}$ & 19.6 $\pm$ 5.3 & 83.3 $\pm$ 4.3 & 99.0 $\pm$ 0.0 & 13.6, 21.5, 23.8\\
Grafted Shampoo & $10^{-4}$ & 20.0 $\pm$ 5.8 & 83.0 $\pm$ 4.6 & 99.0 $\pm$ 0.0 & 13.4, 22.4, 24.3\\
Grafted Shampoo & $3{\times}10^{-4}$ & 37.2 $\pm$ 11.5 & 69.3 $\pm$ 9.2 & 99.0 $\pm$ 0.0 & 50.3, 28.7, 32.6\\
Grafted Shampoo & $10^{-3}$ & 29.4 $\pm$ 12.2 & 75.5 $\pm$ 9.8 & 99.0 $\pm$ 0.0 & 43.5, 20.8, 24.1\\
Grafted Shampoo & $3{\times}10^{-3}$ & 23.0 $\pm$ 7.1 & 80.5 $\pm$ 5.7 & 98.9 $\pm$ 0.1 & 21.3, 30.8, 17.0\\
\midrule
Muon & $5{\times}10^{-4}$ & 18.6 $\pm$ 1.0 & 84.3 $\pm$ 0.8 & 99.2 $\pm$ 0.0 & 19.2, 17.5, 19.1\\
Muon & $10^{-3}$ & 21.7 $\pm$ 6.3 & 81.8 $\pm$ 5.1 & 99.1 $\pm$ 0.0 & 28.9, 17.2, 18.9\\
Muon & $2{\times}10^{-3}$ & 15.6 $\pm$ 2.8 & 86.6 $\pm$ 2.2 & 99.1 $\pm$ 0.1 & 14.3, 18.8, 13.8\\
Muon & $5{\times}10^{-3}$ & 14.5 $\pm$ 1.4 & 87.4 $\pm$ 1.1 & 99.0 $\pm$ 0.1 & 14.8, 15.7, 13.0\\
\rowcolor{softpurple} Muon & 0.01 & 10.6 $\pm$ 1.5 & 90.5 $\pm$ 1.2 & 98.9 $\pm$ 0.1 & 11.3, 11.5, 8.9\\
Muon & 0.02 & 14.5 $\pm$ 1.7 & 87.4 $\pm$ 1.4 & 99.0 $\pm$ 0.1 & 14.5, 16.2, 12.8\\
Muon & 0.05 & 17.8 $\pm$ 9.2 & 84.7 $\pm$ 7.4 & 99.0 $\pm$ 0.0 & 23.3, 22.9, 7.1\\
\midrule
\rowcolor{softpurple} AdamW & $3{\times}10^{-5}$ & 24.9 $\pm$ 2.6 & 79.1 $\pm$ 2.0 & 99.0 $\pm$ 0.0 & 27.8, 23.6, 23.2\\
AdamW & $10^{-4}$ & 30.3 $\pm$ 13.5 & 74.6 $\pm$ 10.8 & 98.9 $\pm$ 0.0 & 46.0, 22.3, 22.7\\
AdamW & $3{\times}10^{-4}$ & 31.8 $\pm$ 11.7 & 73.5 $\pm$ 9.3 & 99.0 $\pm$ 0.0 & 45.2, 23.9, 26.4\\
AdamW & $10^{-3}$ & 25.6 $\pm$ 3.2 & 78.5 $\pm$ 2.5 & 99.0 $\pm$ 0.0 & 28.2, 22.1, 26.4\\
AdamW & $3{\times}10^{-3}$ & 27.6 $\pm$ 13.8 & 76.9 $\pm$ 11.0 & 98.9 $\pm$ 0.1 & 35.3, 11.6, 35.8\\
\midrule
AdaGrad & $10^{-3}$ & 14.1 $\pm$ 4.5 & 87.8 $\pm$ 3.6 & 99.0 $\pm$ 0.0 & 8.9, 17.3, 16.0\\
AdaGrad & $3{\times}10^{-3}$ & 21.2 $\pm$ 2.2 & 82.0 $\pm$ 1.7 & 99.0 $\pm$ 0.0 & 23.8, 20.0, 19.9\\
AdaGrad & 0.01 & 15.5 $\pm$ 2.2 & 86.6 $\pm$ 1.7 & 99.0 $\pm$ 0.1 & 17.1, 16.4, 13.0\\
\rowcolor{softpurple} AdaGrad & 0.03 & 11.0 $\pm$ 10.9 & 90.1 $\pm$ 8.7 & 98.9 $\pm$ 0.1 & 23.5, 5.8, 3.6\\
\bottomrule
\end{tabular}

}
\end{center}
\end{table}

\begin{table}[t]
\caption{\textbf{Learning-rate sweep for the MLP on Split \cifarTEN, two classes per task.} Final forgetting, final accuracy, and learning accuracy (\%), mean $\pm$ s.d.\ over three seeds, and the forgetting of each seed, for all stable candidate rates. Shaded rows are the rates reported in Figure~\ref{fig:acccifar}.}
\label{tab:alllrcifar}
\begin{center}\small
\resizebox{0.70\textwidth}{!}{%
\begin{tabular}{llcccl}
\toprule
 & & Forgetting\,$\downarrow$ & \multicolumn{2}{c}{Accuracy\,$\uparrow$} & \\
\cmidrule(lr){3-3}\cmidrule(lr){4-5}
\textbf{Optimizer} & \textbf{lr} & \textbf{F} & \textbf{Final} & \textbf{Learn} & \textbf{F per seed}\\
\midrule
\rowcolor{softpurple} Ungrafted Shampoo & 0.01 & 1.3 $\pm$ 0.1 & 84.5 $\pm$ 0.3 & 85.5 $\pm$ 0.3 & 1.3, 1.5, 1.2\\
\midrule
Grafted Shampoo & $3{\times}10^{-5}$ & 22.7 $\pm$ 5.5 & 67.0 $\pm$ 4.4 & 85.2 $\pm$ 0.1 & 19.4, 19.7, 29.0\\
Grafted Shampoo & $10^{-4}$ & 22.9 $\pm$ 3.4 & 67.0 $\pm$ 2.5 & 85.3 $\pm$ 0.2 & 24.1, 19.0, 25.5\\
\rowcolor{softpurple} Grafted Shampoo & $3{\times}10^{-4}$ & 18.4 $\pm$ 3.1 & 70.8 $\pm$ 2.5 & 85.5 $\pm$ 0.1 & 19.5, 20.8, 14.9\\
Grafted Shampoo & $10^{-3}$ & 24.0 $\pm$ 1.8 & 65.4 $\pm$ 1.3 & 84.6 $\pm$ 0.1 & 21.9, 24.7, 25.3\\
\midrule
Muon & $5{\times}10^{-4}$ & 19.8 $\pm$ 1.9 & 70.1 $\pm$ 1.4 & 85.9 $\pm$ 0.2 & 21.6, 17.8, 20.1\\
Muon & $10^{-3}$ & 16.9 $\pm$ 1.9 & 71.6 $\pm$ 1.2 & 85.1 $\pm$ 0.5 & 16.8, 18.9, 15.1\\
\rowcolor{softpurple} Muon & $2{\times}10^{-3}$ & 11.1 $\pm$ 1.7 & 75.9 $\pm$ 1.1 & 84.8 $\pm$ 0.3 & 11.1, 12.7, 9.4\\
Muon & $5{\times}10^{-3}$ & 14.0 $\pm$ 2.0 & 72.7 $\pm$ 1.7 & 84.0 $\pm$ 0.3 & 15.3, 15.1, 11.8\\
Muon & 0.01 & 18.6 $\pm$ 1.1 & 68.5 $\pm$ 0.8 & 83.4 $\pm$ 0.1 & 19.8, 18.5, 17.6\\
Muon & 0.02 & 18.2 $\pm$ 3.8 & 69.0 $\pm$ 2.8 & 83.5 $\pm$ 0.4 & 22.2, 14.6, 17.6\\
Muon & 0.05 & 20.0 $\pm$ 1.9 & 67.5 $\pm$ 1.6 & 83.5 $\pm$ 0.1 & 20.9, 21.2, 17.8\\
\midrule
AdamW & $3{\times}10^{-5}$ & 24.6 $\pm$ 6.0 & 64.7 $\pm$ 5.0 & 84.4 $\pm$ 0.2 & 31.4, 22.1, 20.2\\
\rowcolor{softpurple} AdamW & $10^{-4}$ & 22.1 $\pm$ 1.7 & 67.2 $\pm$ 1.1 & 84.9 $\pm$ 0.3 & 23.0, 23.1, 20.2\\
AdamW & $3{\times}10^{-4}$ & 24.8 $\pm$ 3.7 & 65.3 $\pm$ 2.9 & 85.2 $\pm$ 0.1 & 24.6, 28.6, 21.2\\
AdamW & $10^{-3}$ & 22.8 $\pm$ 4.8 & 66.4 $\pm$ 3.9 & 84.7 $\pm$ 0.1 & 24.9, 26.2, 17.2\\
\bottomrule
\multicolumn{6}{@{}l}{}\\
\end{tabular}

}
\end{center}
\end{table}

\paragraph{Results on the full sequence, \cifarTEN.} Table~\ref{tab:alllrcifar} gives final forgetting, final accuracy, and learning accuracy for every stable candidate rate, together with the forgetting of each seed. Figure~\ref{fig:acccifar} shows the accuracy matrices of the main comparison. Under Ungrafted Shampoo, the earlier tasks keep nearly the accuracy they had when they were learned, whereas under the baselines they lose between $11.1$ and $22.1$ points on average.

\subsubsection{Ablations of the Optimizer State}
\label{app:ablations}
This subsection provides the implementation details and the full results of the ablations in Section~\ref{sec:state}. Each ablation modifies the state of Ungrafted Shampoo on the \FMINST MLP, while all other settings are those of Appendix~\ref{app:details}, and is compared with the unchanged optimizer at the same learning rate. All results are mean $\pm$ s.d.\ over the seeds 10, 50, and 100.

\paragraph{Isotropic reset.} This ablation keeps the scale channel of Equation~\eqref{eq:scaleshape-main} and removes the geometry channel. At every task boundary, we replace the Kronecker factor $\StatL\in\R^{m{\times} m}$ of the hidden weight matrices by $(\tr(\StatL)/m)\,\Id_m$, and the factors $\StatR$ in the same way, which keeps their traces unchanged. We keep the step counter, the preconditioning schedule, and the cached inverse roots (the cached roots are replaced at the next refresh, at most $50$ steps later). At $\lr=0.05$, we also run Ungrafted Shampoo without the reset as a control. It forgets $1.4\%\pm0.8\%$, the same value as in Table~\ref{tab:main}. Under the isotropic reset, the model forgets $17.6\%\pm1.1\%$, and its learning accuracy, the mean accuracy of the tasks directly after they are learned, is $99.0\%$, the same value as for Ungrafted Shampoo. So, this reset does not hurt learning and only changes forgetting, and the result shows that cumulative scale alone does not reproduce the retention of Ungrafted Shampoo. Note that by construction, the reset removes more than the geometry of earlier tasks, and it may remove most of the geometry of the current task; after many steps the trace is large, and the identity term dominates the statistics of the new gradients. Therefore, geometry is needed, but this ablation does not separate the geometry of earlier tasks from that of the current task.

\paragraph{EMA statistics.} This ablation replaces cumulative statistics by finite-memory statistics, as in Proposition~\ref{cor:ema}. The sum is replaced by an EMA with $\beta_2=0.9999$ and bias correction, and all other settings are unchanged. EMA diverges at $\lr=0.05\,,0.01$, so it is compared with the sum at the learning rate $\lr=2{\times}10^{-3}$. Table~\ref{tab:ablations} shows that, with the sum, Ungrafted Shampoo forgets $1.0\%\pm1.0\%$ at a learning accuracy of $98.5\%$, whereas with EMA it forgets $7.5\%\pm4.9\%$ (per seed $2.7\%$, $12.5\%$ and $7.3\%$) at almost the same learning accuracy ($99.0\%$). EMA changes both the scale and the geometry channel. To separate their contributions, the next ablation combines the scale of the sum with the geometry of EMA.

\paragraph{Scale of the sum with the geometry of EMA.} This hybrid ablation keeps the geometry of EMA and restores the cumulative scale. The Distributed Shampoo state with $\beta_2=0.9999$ provides the normalized factors $\StatLbar$ and $\StatRbar$. The scalar factors $\statscale_{\StatL}$ and $\statscale_{\StatR}$ of the sum are tracked from the squared Frobenius norms of the gradients, and as $\tr(\StatL)$ and $\tr(\StatR)$ both grow by $\frob{\Grad}^2$ at every step, no second set of matrices is stored. These scalars are frozen at the steps at which the inverse roots are refreshed, so that the scale and the cached inverse roots come from the same step. The applied update is an EMA update multiplied by $\bigl(\statscale_{\StatL}^{\rm ema}\statscale_{\StatR}^{\rm ema}/(\statscale_{\StatL}^{\rm sum}\statscale_{\StatR}^{\rm sum})\bigr)^{1/4}$, which replaces the scale of EMA by that of the sum, and tensors preconditioned by one full factor use the corresponding ratio with exponent $1/2$. At $\lr=2{\times}10^{-3}$, this ablation forgets $2.3\%\pm1.2\%$, close to the $1.0\%$ of the sum and below the $7.5\%$ of EMA. As discussed in Section~\ref{sec:state}, this suggests that most of the additional forgetting of EMA comes from its scale. Together with the isotropic reset, these results suggest that both channels contribute to the retention of Ungrafted Shampoo. The \resnet{} result is given in Table~\ref{tab:ablations} and Appendix~\ref{app:resnet20}.

\subsubsection{Comparison With Continual Learning Methods}
\label{app:clmethods}
So far, we have compared Ungrafted Shampoo with other optimizers and studied ablations of its own state. We now take a step further and compare it with methods designed specifically for continual learning. For this comparison, we choose three standard methods, elastic weight consolidation (EWC) \citep{kirkpatrick2017overcoming}, synaptic intelligence (SI) \citep{zenke2017continual}, and experience replay (ER) \citep{chaudhry2019tiny}, and evaluate them on \cifarTEN{} with the MLP setting of Appendix~\ref{app:details}. The goal of this comparison is not to show that Ungrafted Shampoo outperforms these methods, but to measure how much protection its optimizer state provides implicitly, relative to methods that provide it explicitly.

\paragraph{Methods.} EWC and SI add a quadratic penalty
that keeps the shared hidden parameters close to their
values at the end of earlier tasks, weighted by a
per-parameter importance. EWC uses the diagonal Fisher
information, computed on $2{,}000$ samples per task,
and SI accumulates the importance along the training
path. ER stores a fixed number of training samples
per class and adds the loss of a minibatch of $64$
stored samples to each training step after the first
task. For ER, the heads of previous tasks are also
updated through replay, whereas they remain frozen
for the other methods. All three methods run on AdamW,
with the same model, data, task order, and seeds as
the main comparison. We also tune the learning rate
of each method, as described next.

\paragraph{Hyperparameters.} We first sweep the strength of each method at the AdamW rate of the main comparison, $\lr=10^{-4}$. The strengths are $\lambda\in\{10\,,10^{2}\,,10^{3}\,,10^{4}\,,10^{5}\}$ for EWC, $c\in\{0.1\,,1,10\,,100\}$ for SI, and $20$ or $100$ stored samples per class for ER. For each method, we then run its best strength at the other rates of the AdamW grid. A large penalty can push forgetting close to zero at the cost of learning. Thus, for each method we select the configuration with the highest final accuracy. Table~\ref{tab:clall} lists all configurations.

\begin{table}[t]
\centering
\caption{\textbf{Comparison with continual learning methods for the MLP on Split \cifarTEN, two classes per task.} Final forgetting, final accuracy, and learning accuracy (\%), mean $\pm$ s.d.\ over three seeds. The optimizers are shown at the rates of Table~\ref{tab:alllrcifar}. EWC, SI, and ER run on AdamW, each at its configuration with the highest final accuracy (Table~\ref{tab:clall}).}
\label{tab:clmain}
\resizebox{0.6\textwidth}{!}{%
\begin{tabular}{lllccc}
\toprule
 & & & Forgetting\,$\downarrow$ & \multicolumn{2}{c}{Accuracy\,$\uparrow$}\\
\cmidrule(lr){4-4}\cmidrule(lr){5-6}
\textbf{Method} & \textbf{Config} & \textbf{lr} & \textbf{F} & \textbf{Final} & \textbf{Learn}\\
\midrule
\rowcolor{softpurple} Ungrafted Shampoo & -- & 0.01 & 1.3 $\pm$ 0.1 & 84.5 $\pm$ 0.3 & 85.5 $\pm$ 0.3\\
\midrule
Muon & -- & $2{\times}10^{-3}$ & 11.1 $\pm$ 1.7 & 75.9 $\pm$ 1.1 & 84.8 $\pm$ 0.3\\
AdamW & -- & $10^{-4}$ & 22.1 $\pm$ 1.7 & 67.2 $\pm$ 1.1 & 84.9 $\pm$ 0.3\\
\midrule
AdamW + EWC & $\lambda=10^{3}$ & $10^{-4}$ & 3.0 $\pm$ 0.1 & 80.8 $\pm$ 0.3 & 83.1 $\pm$ 0.3\\
AdamW + SI & $c=100$ & $3{\times}10^{-4}$ & 1.0 $\pm$ 0.3 & 81.0 $\pm$ 0.6 & 81.4 $\pm$ 0.9\\
AdamW + ER & 100/class & $10^{-4}$ & 6.7 $\pm$ 1.6 & 79.5 $\pm$ 1.0 & 84.8 $\pm$ 0.4\\
\bottomrule
\end{tabular}
}
\end{table}

\begin{figure*}[t]
\centering
\includegraphics[width=0.6\textwidth]{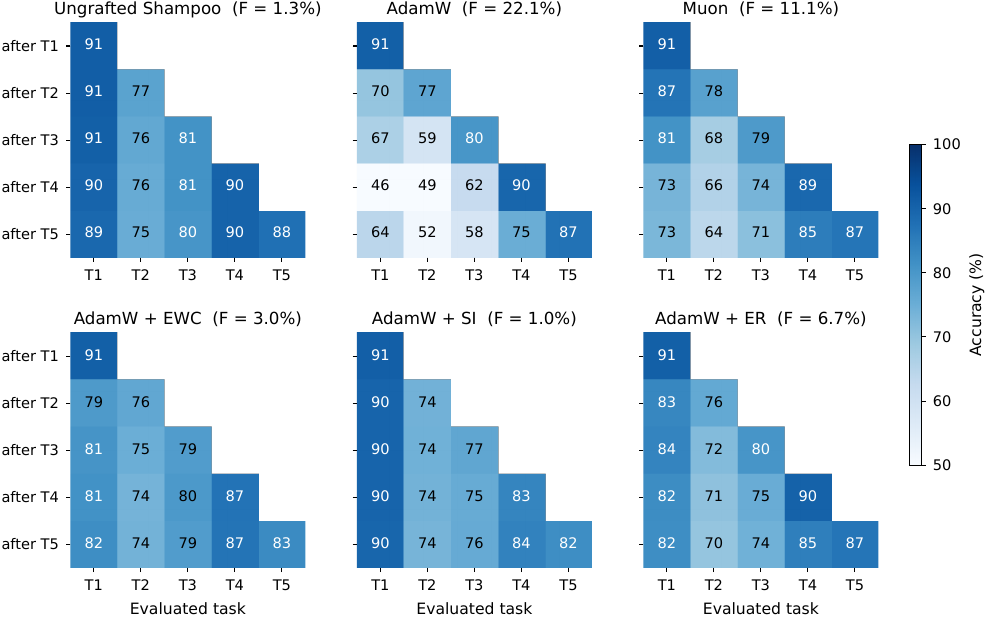}
\caption{\textbf{Accuracy matrices of Ungrafted Shampoo, other optimizers, and continual learning methods for the MLP on Split \cifarTEN, two classes per task.} Test accuracy (\%) on each task (columns) after training each task (rows), mean over three seeds; $\Forget$ is the final forgetting. Top: optimizers at the rates of Table~\ref{tab:clmain}. Bottom: EWC, SI, and ER on AdamW, each at the configuration of Table~\ref{tab:clmain}.}
\label{fig:clmatrices}
\end{figure*}

\paragraph{Results on the full sequence, \cifarTEN.} Table~\ref{tab:clmain} compares the selected configurations with Ungrafted Shampoo, AdamW, and Muon. All three methods reduce the forgetting of AdamW, but in this setting none of them reaches the final accuracy of Ungrafted Shampoo. SI matches its low forgetting, but its learning accuracy drops to $81.4\%$. EWC shows the same trade-off across its sweep. As $\lambda$ grows, forgetting falls from $20.4\%$ to $0.2\%$, while the learning accuracy falls from $84.8\%$ to $80.1\%$. ER keeps the learning accuracy of AdamW, but it still forgets $6.7\%$. \textbf{Ungrafted Shampoo combines low forgetting with the highest learning accuracy.}
Figure~\ref{fig:clmatrices} shows the accuracy matrices. The diagonals show the cost of the penalties. Under EWC and SI, later tasks reach a lower accuracy right after they are learned than under AdamW. ER keeps the diagonal of AdamW, but the accuracy of earlier tasks still drops in their columns. Muon, which follows the direction of Shampoo without accumulated statistics, learns as well as Ungrafted Shampoo but also loses accuracy in the columns. \textbf{Ungrafted Shampoo keeps both the diagonal and the columns high}. This is consistent with Proposition~\ref{prop:fresh}. A quadratic penalty slows every parameter with a large importance, whereas Ungrafted Shampoo slows only the directions with large accumulated energy and leaves fresh directions free.

\begin{table}[t]
\centering
\caption{\textbf{Hyperparameter sweep of the continual learning methods for the MLP on Split \cifarTEN, two classes per task.} Final forgetting, final accuracy, and learning accuracy (\%), mean $\pm$ s.d.\ over three seeds, and the forgetting of each seed. All methods run on AdamW. The first rows of each method sweep its strength at $\lr=10^{-4}$, and the remaining rows run its best strength at the other rates. Shaded rows are the configurations reported in Table~\ref{tab:clmain}.}
\label{tab:clall}
\resizebox{0.60\textwidth}{!}{%
\begin{tabular}{lllcccl}
\toprule
 & & & Forgetting\,$\downarrow$ & \multicolumn{2}{c}{Accuracy\,$\uparrow$} & \\
\cmidrule(lr){4-4}\cmidrule(lr){5-6}
\textbf{Method} & \textbf{Config} & \textbf{lr} & \textbf{F} & \textbf{Final} & \textbf{Learn} & \textbf{F per seed}\\
\midrule
EWC & $\lambda=10^{1}$ & $10^{-4}$ & 20.4 $\pm$ 3.6 & 68.5 $\pm$ 2.6 & 84.8 $\pm$ 0.3 & 24.5, 18.9, 17.7\\
EWC & $\lambda=10^{2}$ & $10^{-4}$ & 11.7 $\pm$ 4.5 & 74.8 $\pm$ 3.5 & 84.2 $\pm$ 0.3 & 8.0, 16.7, 10.5\\
\rowcolor{softpurple} EWC & $\lambda=10^{3}$ & $10^{-4}$ & 3.0 $\pm$ 0.1 & 80.8 $\pm$ 0.3 & 83.1 $\pm$ 0.3 & 2.9, 2.9, 3.1\\
EWC & $\lambda=10^{4}$ & $10^{-4}$ & 1.0 $\pm$ 0.7 & 80.2 $\pm$ 0.2 & 80.9 $\pm$ 0.5 & 1.7, 0.8, 0.4\\
EWC & $\lambda=10^{5}$ & $10^{-4}$ & 0.2 $\pm$ 0.1 & 80.1 $\pm$ 0.6 & 80.1 $\pm$ 0.6 & 0.3, 0.2, 0.1\\
EWC & $\lambda=10^{3}$ & $3{\times}10^{-5}$ & 3.6 $\pm$ 0.3 & 78.3 $\pm$ 0.2 & 81.2 $\pm$ 0.1 & 3.9, 3.4, 3.5\\
EWC & $\lambda=10^{3}$ & $3{\times}10^{-4}$ & 4.4 $\pm$ 1.4 & 79.2 $\pm$ 0.4 & 82.7 $\pm$ 0.8 & 6.0, 3.5, 3.8\\
EWC & $\lambda=10^{3}$ & $10^{-3}$ & 6.6 $\pm$ 0.9 & 78.0 $\pm$ 0.7 & 83.3 $\pm$ 0.2 & 6.7, 7.5, 5.7\\
EWC & $\lambda=10^{3}$ & $3{\times}10^{-3}$ & 20.6 $\pm$ 4.4 & 64.3 $\pm$ 3.6 & 80.7 $\pm$ 0.9 & 21.2, 24.7, 15.9\\
\midrule
SI & $c=0.1$ & $10^{-4}$ & 24.5 $\pm$ 5.3 & 65.3 $\pm$ 3.9 & 84.9 $\pm$ 0.4 & 29.8, 24.6, 19.2\\
SI & $c=1$ & $10^{-4}$ & 19.2 $\pm$ 1.5 & 69.5 $\pm$ 0.9 & 84.9 $\pm$ 0.3 & 19.6, 20.4, 17.6\\
SI & $c=10$ & $10^{-4}$ & 16.6 $\pm$ 3.3 & 70.0 $\pm$ 3.1 & 83.3 $\pm$ 0.5 & 14.0, 20.4, 15.4\\
SI & $c=100$ & $10^{-4}$ & 6.6 $\pm$ 1.5 & 78.0 $\pm$ 1.7 & 83.3 $\pm$ 0.6 & 6.1, 5.5, 8.3\\
SI & $c=100$ & $3{\times}10^{-5}$ & 24.5 $\pm$ 5.9 & 63.6 $\pm$ 5.0 & 83.2 $\pm$ 0.2 & 31.3, 20.4, 21.8\\
\rowcolor{softpurple} SI & $c=100$ & $3{\times}10^{-4}$ & 1.0 $\pm$ 0.3 & 81.0 $\pm$ 0.6 & 81.4 $\pm$ 0.9 & 1.1, 1.2, 0.7\\
SI & $c=100$ & $10^{-3}$ & 2.8 $\pm$ 1.3 & 77.3 $\pm$ 2.0 & 79.3 $\pm$ 0.9 & 1.4, 3.2, 3.8\\
SI & $c=100$ & $3{\times}10^{-3}$ & 3.4 $\pm$ 2.7 & 73.8 $\pm$ 1.8 & 76.5 $\pm$ 0.5 & 6.1, 3.6, 0.6\\
\midrule
ER & 20/class & $10^{-4}$ & 14.5 $\pm$ 1.8 & 73.2 $\pm$ 1.2 & 84.8 $\pm$ 0.4 & 16.6, 13.5, 13.4\\
\rowcolor{softpurple} ER & 100/class & $10^{-4}$ & 6.7 $\pm$ 1.6 & 79.5 $\pm$ 1.0 & 84.8 $\pm$ 0.4 & 8.5, 6.0, 5.5\\
ER & 100/class & $3{\times}10^{-5}$ & 8.0 $\pm$ 1.1 & 78.1 $\pm$ 1.0 & 84.5 $\pm$ 0.2 & 8.5, 8.7, 6.7\\
ER & 100/class & $3{\times}10^{-4}$ & 7.5 $\pm$ 0.9 & 78.8 $\pm$ 0.7 & 84.8 $\pm$ 0.2 & 8.2, 8.0, 6.5\\
ER & 100/class & $10^{-3}$ & 8.5 $\pm$ 0.4 & 77.3 $\pm$ 0.3 & 84.1 $\pm$ 0.1 & 8.9, 8.3, 8.1\\
ER & 100/class & $3{\times}10^{-3}$ & 12.3 $\pm$ 1.8 & 73.3 $\pm$ 1.2 & 83.1 $\pm$ 0.9 & 14.4, 11.2, 11.4\\
\bottomrule
\end{tabular}
}
\end{table}

The next subsection repeats the MLP comparison with three classes per task, to check that the results do not depend on binary classification tasks.
\subsubsection{Three Classes per Task}
\label{app:three}
To check that the above findings are not specific to binary classification tasks, we repeat the full protocol with three classes per task. The classes are grouped in order, $(0,1,2)$, $(3,4,5)$, and $(6,7,8)$, which gives three tasks on each dataset; class $9$ is not used. Every task has a three-way head. The model, training length, learning-rate grids and selection, seeds, and all optimizer settings are those of Appendix~\ref{app:details}. Forgetting is averaged over the two earlier tasks.

\paragraph{Results on the full sequence.} The shaded rows in Table~\ref{tab:threeall} give the main comparison, with Ungrafted Shampoo at its stable rate with the most forgetting and every baseline at its rate with the least forgetting. The table also lists every other rate run on the full sequence. On \FMINST, Ungrafted Shampoo forgets $0.2\%$ at $\lr=0.01$ and $0.3\%$ at $\lr=0.02$. At their rates with the least forgetting, Muon forgets $4.2\%$, AdamW $30.9\%$ and Grafted Shampoo $33.1\%$; over all their stable candidate rates, the forgetting ranges from $4.2\%$ to $58.9\%$ for Muon, from $30.9\%$ to $47.2\%$ for AdamW and from $33.1\%$ to $53.5\%$ for Grafted Shampoo. On \cifarTEN, Ungrafted Shampoo forgets $1.1\%$, compared with $16.8\%$ for Muon, $22.1\%$--$27.0\%$ for Grafted Shampoo and $25.2\%$--$25.4\%$ for AdamW.

Learning quality is matched on both datasets: the mean accuracy of a task when it is learned lies between $97.7\%$ and $98.1\%$ for all optimizers on \FMINST and between $76.8\%$ and $78.1\%$ on \cifarTEN. As in the binary setting, Ungrafted Shampoo forgets much less than all baselines on both datasets.

\begin{table}[t]
\caption{\textbf{Learning-rate sweep for the MLP, three classes per task.} Top: Split \FMINST. Bottom: Split \cifarTEN. Final forgetting, final accuracy, and learning accuracy (\%), mean $\pm$ s.d.\ over three seeds, and the forgetting of each seed, for all stable rates run on the full sequence. {Rows marked $^\dagger$ are additional rates for Muon with lower Task~1 accuracy, included as a robustness check.}}
\label{tab:threeall}
\begin{center}\small
\resizebox{0.70\textwidth}{!}{%
\begin{tabular}{llcccl}
\toprule
 & & Forgetting\,$\downarrow$ & \multicolumn{2}{c}{Accuracy\,$\uparrow$} & \\
\cmidrule(lr){3-3}\cmidrule(lr){4-5}
\textbf{Optimizer} & \textbf{lr} & \textbf{F} & \textbf{Final} & \textbf{Learn} & \textbf{F per seed}\\
\midrule
Ungrafted Shampoo & 0.01 & 0.2 $\pm$ 0.1 & 97.6 $\pm$ 0.1 & 97.7 $\pm$ 0.0 & 0.3, 0.2, 0.1\\
\rowcolor{softpurple} Ungrafted Shampoo & 0.02 & 0.3 $\pm$ 0.1 & 97.7 $\pm$ 0.0 & 97.9 $\pm$ 0.1 & 0.3, 0.4, 0.3\\
\midrule
\rowcolor{softpurple} Grafted Shampoo & $3{\times}10^{-5}$ & 33.1 $\pm$ 11.3 & 75.8 $\pm$ 7.6 & 97.9 $\pm$ 0.0 & 45.6, 30.3, 23.4\\
Grafted Shampoo & $10^{-4}$ & 41.6 $\pm$ 3.4 & 70.2 $\pm$ 2.3 & 98.0 $\pm$ 0.0 & 43.5, 37.7, 43.6\\
Grafted Shampoo & $3{\times}10^{-4}$ & 53.5 $\pm$ 9.0 & 62.4 $\pm$ 5.9 & 98.0 $\pm$ 0.1 & 52.8, 44.9, 62.7\\
Grafted Shampoo & $10^{-3}$ & 35.6 $\pm$ 15.2 & 74.3 $\pm$ 10.1 & 98.0 $\pm$ 0.0 & 27.6, 26.1, 53.1\\
Grafted Shampoo & $3{\times}10^{-3}$ & 45.1 $\pm$ 8.2 & 67.8 $\pm$ 5.6 & 97.8 $\pm$ 0.1 & 54.2, 38.4, 42.6\\
\midrule
Muon & $5{\times}10^{-4}$ & 50.6 $\pm$ 11.7 & 64.3 $\pm$ 7.8 & 98.1 $\pm$ 0.0 & 44.1, 64.1, 43.7\\
Muon & $10^{-3}$ & 34.8 $\pm$ 12.0 & 74.9 $\pm$ 8.1 & 98.1 $\pm$ 0.1 & 39.6, 43.7, 21.1\\
Muon & $2{\times}10^{-3}$ & 10.8 $\pm$ 6.5 & 90.8 $\pm$ 4.3 & 98.0 $\pm$ 0.1 & 17.9, 5.3, 9.3\\
\rowcolor{softpurple} Muon & $5{\times}10^{-3}$ & 4.2 $\pm$ 1.2 & 95.2 $\pm$ 1.0 & 98.0 $\pm$ 0.2 & 3.6, 3.5, 5.6\\
Muon & 0.01 & 8.0 $\pm$ 4.3 & 92.7 $\pm$ 2.8 & 98.0 $\pm$ 0.1 & 3.6, 8.1, 12.2\\
Muon & 0.02 & 23.8 $\pm$ 12.3 & 82.0 $\pm$ 8.4 & 97.8 $\pm$ 0.2 & 9.6, 31.8, 29.9\\
Muon & 0.05 & 58.9 $\pm$ 9.3 & 58.6 $\pm$ 6.1 & 97.9 $\pm$ 0.2 & 65.5, 62.9, 48.3\\
\midrule
AdamW & $10^{-4}$ & 47.2 $\pm$ 12.1 & 66.3 $\pm$ 8.0 & 97.8 $\pm$ 0.1 & 35.3, 46.9, 59.4\\
AdamW & $3{\times}10^{-4}$ & 44.7 $\pm$ 9.3 & 68.2 $\pm$ 6.3 & 98.0 $\pm$ 0.1 & 35.8, 54.4, 43.9\\
\rowcolor{softpurple} AdamW & $10^{-3}$ & 30.9 $\pm$ 3.1 & 77.3 $\pm$ 1.9 & 97.9 $\pm$ 0.2 & 28.2, 30.1, 34.2\\
AdamW & $3{\times}10^{-3}$ & 36.3 $\pm$ 13.4 & 73.6 $\pm$ 8.9 & 97.8 $\pm$ 0.1 & 49.9, 23.1, 36.0\\
\bottomrule
\end{tabular}

}
\vspace{10pt}
\resizebox{0.70\textwidth}{!}{%
\begin{tabular}{llcccl}
\toprule
 & & Forgetting\,$\downarrow$ & \multicolumn{2}{c}{Accuracy\,$\uparrow$} & \\
\cmidrule(lr){3-3}\cmidrule(lr){4-5}
\textbf{Optimizer} & \textbf{lr} & \textbf{F} & \textbf{Final} & \textbf{Learn} & \textbf{F per seed}\\
\midrule
\rowcolor{softpurple}  Ungrafted Shampoo & 0.01 & 1.1 $\pm$ 0.6 & 77.4 $\pm$ 0.1 & 78.1 $\pm$ 0.3 & 0.9, 1.8, 0.6\\
\midrule
Grafted Shampoo & $3{\times}10^{-4}$ & 27.0 $\pm$ 1.6 & 59.6 $\pm$ 0.7 & 77.6 $\pm$ 0.4 & 28.8, 25.7, 26.6\\
\rowcolor{softpurple} Grafted Shampoo & $10^{-3}$ & 22.1 $\pm$ 1.8 & 62.5 $\pm$ 1.2 & 77.2 $\pm$ 0.4 & 23.7, 22.3, 20.2\\
\midrule
Muon & $10^{-3}$ & 16.8 $\pm$ 6.0 & 66.9 $\pm$ 4.2 & 78.1 $\pm$ 0.2 & 21.0, 9.9, 19.3\\
\rowcolor{softpurple}  Muon & $2{\times}10^{-3}$$^\dagger$ & 10.1 $\pm$ 2.9 & 70.5 $\pm$ 1.7 & 77.2 $\pm$ 0.3 & 13.4, 8.9, 8.0\\
Muon & $5{\times}10^{-3}$$^\dagger$ & 14.1 $\pm$ 3.7 & 67.0 $\pm$ 2.0 & 76.4 $\pm$ 0.4 & 18.2, 11.3, 12.9\\
\midrule
\rowcolor{softpurple}  AdamW & $10^{-4}$ & 25.2 $\pm$ 2.4 & 60.0 $\pm$ 1.2 & 76.8 $\pm$ 0.5 & 27.1, 22.5, 25.9\\
AdamW & $3{\times}10^{-4}$ & 25.4 $\pm$ 1.4 & 60.9 $\pm$ 0.9 & 77.8 $\pm$ 0.2 & 25.9, 26.3, 23.8\\
\bottomrule
\multicolumn{6}{@{}l}
{}\\
\end{tabular}

}
\end{center}
\end{table}







\subsection{ViT}
\label{app:vit}
The experiments above use an MLP. Here, we test whether the retention behavior extends to another architecture, using a Vision Transformer~\citep{dosovitskiy2021image} trained from scratch on Split \cifarTEN, with two classes per task. The learning rates are selected with the same rule as for the MLP; the settings that differ are given below.

\paragraph{Data.}
We construct five binary tasks from the class pairs \((0,1),(2,3),(4,5),(6,7),(8,9)\), with 10{,}000 training images and 2{,}000 test images per task. Images are normalized channel-wise, and no data augmentation is used. 

\paragraph{Model.} Each \(32{\times}32\) image is divided into \(64\) non-overlapping \(4{\times}4\) patches, which are linearly projected into a \(384\)-dimensional embedding space. A learned class token is added to the sequence, along with the learned positional embeddings. The transformer contains six pre-LayerNorm blocks with six-head self-attention and a GELU MLP of hidden width \(1536\), followed by a final LayerNorm, and no dropout is used. The class-token representation is passed to a task-specific two-way linear classifier, with a separate head for each task. The resulting model contains approximately \(10.7\) million parameters. Each task is trained for 50 epochs with a batch size of 128, corresponding to 3{,}900 optimization steps per task, which is comparable to the number of steps used in the MLP experiments. We use the same seeds and evaluation protocol as for the MLP, and we verify that the heads of earlier tasks remain unchanged during later training.

\paragraph{Optimizers.} All optimizers use the settings of Appendix~\ref{app:details}, with three modifications. First, the damping of both Shampoo variants is increased from $\damp=10^{-6}$ to $\damp=10^{-4}$. With $\damp=10^{-6}$, Ungrafted Shampoo at $\lr=5{\times}10^{-3}$ diverged on Task~1 in one of three seeds; with $\damp=10^{-4}$, Task~1 trains without divergence up to $\lr=0.015$, and its Task~1 accuracy at smaller learning rates is unaffected ($90.1\%$ at $\lr=3{\times}10^{-3}$ for both values). Second, the maximum preconditioner dimension is set to $1536$. Third, Muon is applied to the weight matrices of the transformer blocks, that is, the attention and MLP projections, while the patch and position embeddings, the class token, the LayerNorm parameters, all biases, and the task heads are trained by AdamW with learning rate $10^{-4}$. As in all other experiments, both Shampoo variants are applied to all parameters.

\paragraph{Learning-rate grids.} The learning rates are chosen from the following grids: 
\begin{itemize}
    \item Ungrafted Shampoo: $\{5{\times}10^{-4}\,,10^{-3}\,,2{\times}10^{-3}\,,3{\times}10^{-3}\,,5{\times}10^{-3}\,,7{\times}10^{-3}\,,0.01\,,0.015\,,0.02\,,0.03\,,0.05\,,0.1\}$;
    \item Grafted Shampoo: $\{10^{-5}\,,3{\times}10^{-5}\,,10^{-4}\,,3{\times}10^{-4}\,,10^{-3}\,,3{\times}10^{-3}\}$; 
    \item Muon: $\{2{\times}10^{-4}\,,5{\times}10^{-4}\,,10^{-3}\,,2{\times}10^{-3}\,,5{\times}10^{-3}\,,0.01\,,0.02\,,0.05\}$;
    \item AdamW: $\{10^{-5}\,,3{\times}10^{-5}\,,10^{-4}\,,3{\times}10^{-4}\,,10^{-3}\,,3{\times}10^{-3}\}$; 
\end{itemize}
Table~\ref{tab:vitstage1} gives the Task~1 accuracy of every rate. The best accuracies are $92.9\%$ (Muon), $91.6\%$ (grafted Shampoo), $90.9\%$ (AdamW) and $90.4\%$ (Ungrafted Shampoo). The selected rates are $\{3{\times}10^{-3}\,,5{\times}10^{-3}\,,7{\times}10^{-3}\,,0.015\}$ for Ungrafted Shampoo, $\{3{\times}10^{-5}\,,10^{-4}\}$ for Grafted Shampoo, $\{3{\times}10^{-5}\,,10^{-4}\,,3{\times}10^{-4}\}$ for AdamW and $\{5{\times}10^{-4}\,,10^{-3}\}$ for Muon. Ungrafted Shampoo diverges on Task~1 for $\lr\ge0.02$, shortly after preconditioning starts at step 500. 
\begin{table}[t]
\caption{\textbf{Learning-rate selection for the ViT on Split \cifarTEN, two classes per task.} Task~1 accuracy (\%) of every rate in the grid, mean $\pm$ s.d.\ over three seeds. Rates marked ``pass'' are within $0.5$ percentage points of the best rate of that optimizer and qualify as candidates for the full-sequence runs; ``diverged'' rates did not complete Task~1.}
\label{tab:vitstage1}
\begin{center}\small
\begin{tabular}{@{}llcl@{}}
\toprule
\textbf{Optimizer} & \textbf{lr} & \textbf{Task-1 acc.}\,$\uparrow$ & \textbf{Status}\\
\midrule
Ungrafted Shampoo & $5{\times}10^{-4}$ & 84.5 $\pm$ 0.2 & \\
Ungrafted Shampoo & $10^{-3}$ & 87.4 $\pm$ 0.2 & \\
Ungrafted Shampoo & $2{\times}10^{-3}$ & 89.5 $\pm$ 0.3 & \\
Ungrafted Shampoo & $3{\times}10^{-3}$ & 90.1 $\pm$ 0.2 & pass\\
Ungrafted Shampoo & $5{\times}10^{-3}$ & 90.2 $\pm$ 0.3 & pass\\
Ungrafted Shampoo & $7{\times}10^{-3}$ & 90.4 $\pm$ 0.6 & pass\\
Ungrafted Shampoo & 0.01 & 89.9 $\pm$ 0.3 & \\
Ungrafted Shampoo & 0.015 & 90.4 $\pm$ 0.4 & pass\\
Ungrafted Shampoo & 0.02 & -- & diverged\\
Ungrafted Shampoo & 0.03 & -- & diverged\\
Ungrafted Shampoo & 0.05 & -- & diverged\\
Ungrafted Shampoo & 0.1 & -- & diverged\\
\midrule
Grafted Shampoo & $10^{-5}$ & 89.9 $\pm$ 0.4 & \\
Grafted Shampoo & $3{\times}10^{-5}$ & 91.6 $\pm$ 0.3 & pass\\
Grafted Shampoo & $10^{-4}$ & 91.1 $\pm$ 0.1 & pass\\
Grafted Shampoo & $3{\times}10^{-4}$ & 90.5 $\pm$ 0.4 & \\
Grafted Shampoo & $10^{-3}$ & 83.1 $\pm$ 1.6 & \\
Grafted Shampoo & $3{\times}10^{-3}$ & 77.2 $\pm$ 7.8 & \\
\midrule
Muon & $2{\times}10^{-4}$ & 91.6 $\pm$ 0.2 & \\
Muon & $5{\times}10^{-4}$ & 92.9 $\pm$ 0.8 & pass\\
Muon & $10^{-3}$ & 92.8 $\pm$ 0.2 & pass\\
Muon & $2{\times}10^{-3}$ & 92.0 $\pm$ 0.6 & \\
Muon & $5{\times}10^{-3}$ & 89.0 $\pm$ 1.4 & \\
Muon & 0.01 & 87.5 $\pm$ 0.3 & \\
Muon & 0.02 & 85.7 $\pm$ 0.7 & \\
Muon & 0.05 & 81.9 $\pm$ 1.1 & \\
\midrule
AdamW & $10^{-5}$ & 89.5 $\pm$ 1.2 & \\
AdamW & $3{\times}10^{-5}$ & 90.9 $\pm$ 0.9 & pass\\
AdamW & $10^{-4}$ & 90.6 $\pm$ 0.6 & pass\\
AdamW & $3{\times}10^{-4}$ & 90.8 $\pm$ 0.7 & pass\\
AdamW & $10^{-3}$ & 84.4 $\pm$ 2.4 & \\
AdamW & $3{\times}10^{-3}$ & 76.7 $\pm$ 7.9 & \\
\bottomrule
\end{tabular}

\end{center}
\end{table}

\begin{table}[t]
\caption{\textbf{Optimizer comparison for the ViT on Split \cifarTEN, two classes per task.} Final forgetting, final accuracy, and learning accuracy (\%) after five tasks, mean $\pm$ s.d.\ over three seeds. Ungrafted Shampoo is shown at the only stable rate among the candidate rates that were run, and the baselines at their stable rate with the least forgetting.}
\label{tab:vitmain}
\begin{center}\small
\begin{tabular}{lcccc}
\toprule
 & & Forgetting\,$\downarrow$ & \multicolumn{2}{c}{Accuracy\,$\uparrow$}\\
\cmidrule(lr){3-3}\cmidrule(l){4-5}
\textbf{Optimizer} & \textbf{lr} & \textbf{F} & \textbf{Final} & \textbf{Learn}\\
\midrule
\rowcolor{softpurple} Ungrafted Shampoo  & $3{\times}10^{-3}$ & \textbf{4.7 $\pm$ 0.7} & 82.9 $\pm$ 0.6 & 86.7 $\pm$ 0.2\\
Grafted Shampoo  & $3{\times}10^{-5}$ & 15.2 $\pm$ 2.3 & 76.8 $\pm$ 2.0 & 89.0 $\pm$ 0.2\\
Muon & $5{\times}10^{-4}$ & 26.5 $\pm$ 2.2 & 67.9 $\pm$ 1.9 & 89.0 $\pm$ 0.3\\
AdamW & $3{\times}10^{-5}$ & 17.2 $\pm$ 2.5 & 75.1 $\pm$ 1.8 & 88.9 $\pm$ 0.5\\
\bottomrule
\end{tabular}

\end{center}
\end{table}

\begin{figure}[t]
\centering
\fig{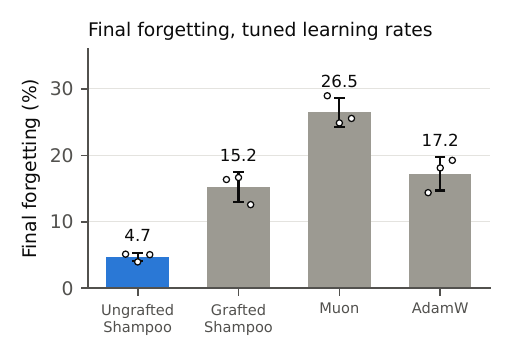}{0.36\textwidth}\hspace{0.04\textwidth}
\fig{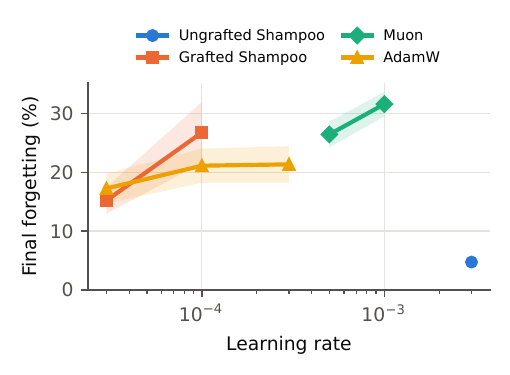}{0.36\textwidth}
\caption{\textbf{Forgetting of each optimizer for the ViT on Split \cifarTEN, two classes per task.} Left: final forgetting at the rates of Table~\ref{tab:vitmain}, with one dot per seed and the standard deviation as an error bar. Right: final forgetting at every stable rate run on the full sequence, mean over three seeds with the standard deviation as a shaded band; Ungrafted Shampoo has a single stable rate.}
\label{fig:vit}
\end{figure}

\begin{figure}[t]
\centering
\fig{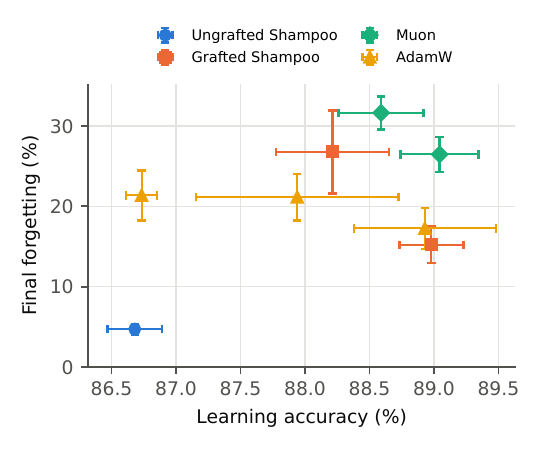}{0.36\textwidth}
\caption{\textbf{Forgetting against learning accuracy for the ViT on Split \cifarTEN, two classes per task.} Each point is one stable candidate rate, with final forgetting against learning accuracy, that is, the mean accuracy of each task directly after it is learned. Points show the mean over three seeds and error bars the standard deviation; Ungrafted Shampoo has a single stable rate.}
\label{fig:vitlearn}
\end{figure}

\paragraph{Results on the full sequence.} Table~\ref{tab:vitall} lists every learning rate run on the full sequence; Ungrafted Shampoo at $\lr=0.015$, although its Task~1 accuracy is close to the best, was not run. At $\lr=5{\times}10^{-3}$ and $\lr=7{\times}10^{-3}$, Ungrafted Shampoo breaks down at the first task boundary in every seed: within the first steps of Task~2, the accuracy on Task~1 falls to chance or close to it. These rows are marked $\ddagger$ and are not used, so $\lr=3{\times}10^{-3}$ is the only stable rate of Ungrafted Shampoo and is used in place of the stable rate with the most forgetting. As Tables~\ref{tab:vitmain} and~\ref{tab:vitall} and Figures~\ref{fig:vit} and~\ref{fig:vitlearn} show, the learning accuracy of Ungrafted Shampoo is comparable with the baselines; however, it forgets significantly less than every baseline ( the lowest forgetting among the baselines is $\VitRatio$ times that of Ungrafted Shampoo). Both observations are consistent with our theory: Theorem~\ref{thm:persistent} predicts that the directions used by earlier tasks remain protected, and Proposition~\ref{prop:fresh} shows that progress remains possible along directions with little accumulated energy.

\begin{figure}[t]
\centering
\fig{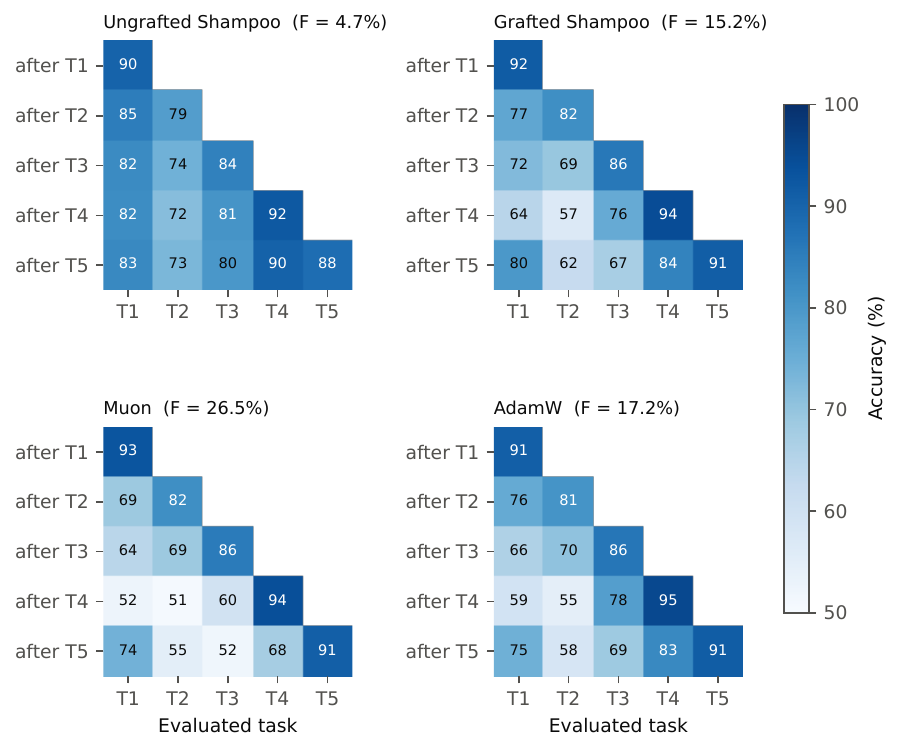}{0.55\textwidth}
\caption{\textbf{Accuracy matrices for the ViT on Split \cifarTEN, two classes per task.} Test accuracy (\%) on each task (columns) after training each task (rows), mean over three seeds; $\Forget$ is the final forgetting. Each optimizer is shown at the rate reported in Table~\ref{tab:vitmain}. Task~5 (ship, truck) contains vehicles like Task~1 (airplane, automobile), which may explain why the accuracy on Task~1 rises again in the last row.}
\label{fig:vitacc}
\end{figure}

Figure~\ref{fig:vitacc} shows the accuracy matrices. Comparing them column by column shows both the retention of earlier tasks (stability) and the learning of new ones (plasticity). Under Ungrafted Shampoo, the accuracy on each earlier task stays close to its value when the task was learned, whereas under the baselines it drops by much more in the later rows. At the same time, diagonal entries of Ungrafted Shampoo are slightly lower; that is, it learns each new task slightly less well. This difference in learning is much smaller than the difference in forgetting, which is the focus of our work.


\begin{table}[t]
\caption{\textbf{Learning-rate sweep for the ViT on Split \cifarTEN, two classes per task.} Final forgetting, final accuracy, and learning accuracy (\%), mean $\pm$ s.d.\ over three seeds, and the forgetting of each seed, for all candidate rates run on the full sequence. Shaded rows are the rates reported in {Table~\ref{tab:vitmain}. Rows marked $^\ddagger$ break down at the first task boundary and are not used in the comparison.}}
\label{tab:vitall}
\begin{center}\small
\begin{tabular}{llcccl}
\toprule
 & & Forgetting\,$\downarrow$ & \multicolumn{2}{c}{Accuracy\,$\uparrow$} & \\
\cmidrule(lr){3-3}\cmidrule(lr){4-5}
\textbf{Optimizer} & \textbf{lr} & \textbf{F} & \textbf{Final} & \textbf{Learn} & \textbf{F per seed}\\
\midrule
\rowcolor{softpurple} Ungrafted Shampoo & $3{\times}10^{-3}$ & 4.7 $\pm$ 0.7 & 82.9 $\pm$ 0.6 & 86.7 $\pm$ 0.2 & 5.1, 4.0, 5.1\\
Ungrafted Shampoo & $5{\times}10^{-3}$$^\ddagger$ & 17.2 $\pm$ 7.1 & 69.3 $\pm$ 8.7 & 83.0 $\pm$ 3.2 & 21.7, 9.0, 20.9\\
Ungrafted Shampoo & $7{\times}10^{-3}$$^\ddagger$ & 16.0 $\pm$ 3.8 & 64.6 $\pm$ 10.7 & 77.4 $\pm$ 8.3 & 16.0, 19.8, 12.2\\
\midrule
\rowcolor{softpurple} Grafted Shampoo & $3{\times}10^{-5}$ & 15.2 $\pm$ 2.3 & 76.8 $\pm$ 2.0 & 89.0 $\pm$ 0.2 & 16.4, 16.7, 12.6\\
Grafted Shampoo  & $10^{-4}$ & 26.8 $\pm$ 5.2 & 66.8 $\pm$ 3.9 & 88.2 $\pm$ 0.4 & 30.6, 20.9, 28.8\\
\midrule
\rowcolor{softpurple} Muon & $5{\times}10^{-4}$ & 26.5 $\pm$ 2.2 & 67.9 $\pm$ 1.9 & 89.0 $\pm$ 0.3 & 29.0, 24.9, 25.6\\
Muon & $10^{-3}$ & 31.6 $\pm$ 2.1 & 63.3 $\pm$ 1.9 & 88.6 $\pm$ 0.3 & 32.4, 33.2, 29.3\\
\midrule
\rowcolor{softpurple} AdamW & $3{\times}10^{-5}$ & 17.2 $\pm$ 2.5 & 75.1 $\pm$ 1.8 & 88.9 $\pm$ 0.5 & 14.4, 18.1, 19.2\\
AdamW & $10^{-4}$ & 21.1 $\pm$ 2.9 & 71.0 $\pm$ 2.8 & 87.9 $\pm$ 0.8 & 24.0, 18.2, 21.2\\
AdamW & $3{\times}10^{-4}$ & 21.4 $\pm$ 3.1 & 69.6 $\pm$ 2.4 & 86.7 $\pm$ 0.1 & 24.6, 21.2, 18.4\\
\bottomrule
\end{tabular}

\end{center}
\end{table}

\subsection{\resnet}
\label{app:resnet}

This section gives the details of the \resnet experiment of Section~\ref{sec:main}. We first describe the setting and then report the results in Appendix~\ref{app:resnet20}.

\paragraph{Data.} We split \cifarHUN{} into twenty tasks of five consecutive classes, $(0,\dots,4),(5,\dots,9),\dots,(95,\dots,99)$, with $2{,}500$ training images and $500$ test images per task. Images are normalized channel-wise, and no data augmentation is used. Chance accuracy on each task is $20\%$.

\paragraph{Model.} We use \resnet{} of \citet{lopez2017gradient} with base width $\nf=20$, so that the four stages have $20$, $40$, $80$, and $160$ channels. Table~\ref{tab:resnetarch} lists its layers in detail. The shared backbone, which consists of all layers except the task heads, has $1.09$ million parameters, and each task has its own linear five-way head. To isolate forgetting caused by the optimizer, we replace every BatchNorm layer by GroupNorm with four groups~\citep{wu2018group}. BatchNorm stores running estimates of the activation mean and variance and uses them at test time. While later tasks are trained, these estimates move towards the new data, so the predictions on earlier tasks can change even if the weights do not. GroupNorm normalizes each sample with its own activations and stores no statistics, which removes this additional source of change. All optimizers use the same backbone. We train each task for $100$ epochs with batch size $128$, which is about $2{,}000$ steps. The seeds, the evaluation, and the check that old heads stay unchanged are the same as in previous experiments.
\label{app:resnetsetup}
\begin{table}[t]
\caption{\textbf{Architecture of the \resnet{} for base width $\nf$.} Each stage has two residual blocks; the first block of stages 2--4 has stride 2 and a $1{\times}1$ shortcut convolution. The last column gives the optimizer that updates each part when Muon is used; Ungrafted Shampoo, Grafted Shampoo, and AdamW update all parameters.}
\label{tab:resnetarch}
\begin{center}\small
\begin{tabular}{@{}lcccc@{}}
\toprule
\textbf{Part} & \textbf{Output size} & \textbf{Channels} & $\boldsymbol{\nf=20}$ & \textbf{With Muon}\\
\midrule
Stem convolution & $32{\times}32$ & $\nf$ & 20 & AdamW\\
Stage 1 (2 blocks) & $32{\times}32$ & $\nf$ & 20 & Muon\\
Stage 2 (2 blocks) & $16{\times}16$ & $2\nf$ & 40 & Muon\\
Stage 3 (2 blocks) & $8{\times}8$ & $4\nf$ & 80 & Muon\\
Stage 4 (2 blocks) & $4{\times}4$ & $8\nf$ & 160 & Muon\\
Average pooling & $1{\times}1$ & $8\nf$ & 160 & --\\
Task head (one per task) & -- & 5 & 5 & AdamW\\
\midrule
GroupNorm after every convolution & & & & AdamW\\
Backbone parameters & & & $1.09$M & \\
\bottomrule
\end{tabular}
\end{center}
\end{table}

\paragraph{Optimizers.} We use the settings of Appendix~\ref{app:details} with some modifications: we set $\damp=10^{-4}$ for both Shampoo variants and use a maximum preconditioner dimension of 1536, so no factor is split into blocks. For Shampoo, we treat each $3{\times}3$ convolution filter of shape $(c_{\mathrm{out}},c_{\mathrm{in}},3,3)$ as a matrix of shape $(c_{\mathrm{out}},9c_{\mathrm{in}})$ with two Kronecker factors. As in the default of Distributed Shampoo, we merge every tensor with at most $1536$ entries in total, namely the task heads, the first convolution and the smallest shortcut convolution, into a single dimension and precondition it with one full matrix and exponent $1/2$. We apply Muon to the 19 convolution filters of the four residual stages, including the shortcut convolutions, and reshape each filter to $(c_{\mathrm{out}},9c_{\mathrm{in}})$ or $(c_{\mathrm{out}},c_{\mathrm{in}})$ for the Newton--Schulz iteration; we train the first convolution, the GroupNorm parameters and the heads with AdamW at a learning rate of $10^{-4}$. As in all other experiments, we apply both Shampoo variants to all parameters.

\paragraph{Learning-rate grids.} The grids are those of Appendix~\ref{app:vit}. The selected learning rates are $\{3{\times}10^{-3}\,,7{\times}10^{-3}\,,0.015\,,0.03\}$ for Ungrafted Shampoo, $\{10^{-3}\}$ for Grafted Shampoo and AdamW, and $\{0.01\,,0.05\}$ for Muon. Ungrafted Shampoo diverges on Task~1 at $\lr\in\{0.05\,,0.1\}$, and at $\lr=0.03$ it diverges on the full sequence in all three seeds. Table~\ref{tab:resnetstage1} gives the Task~1 accuracy of every rate.

\begin{table}[t]
\caption{\textbf{Learning-rate selection for the \resnet on Split \cifarHUN, twenty tasks of five classes.} Task~1 accuracy (\%) of every rate in the grid, mean $\pm$ s.d.\ over three seeds. Rates marked ``pass'' are within $0.5$ percentage points of the best rate of that optimizer and qualify as candidates for the full-sequence runs; ``diverged'' rates did not complete Task~1.}
\label{tab:resnetstage1}
\begin{center}\small
\begin{tabular}{@{}llcl@{}}
\toprule
\textbf{Optimizer} & \textbf{lr} & \textbf{Task-1 acc.}\,$\uparrow$ & \textbf{Status}\\
\midrule
Ungrafted Shampoo & $5{\times}10^{-4}$ & 61.6 $\pm$ 1.0 & \\
Ungrafted Shampoo & $10^{-3}$ & 66.6 $\pm$ 0.6 & \\
Ungrafted Shampoo & $2{\times}10^{-3}$ & 72.1 $\pm$ 0.8 & \\
Ungrafted Shampoo & $3{\times}10^{-3}$ & 74.3 $\pm$ 1.1 & pass\\
Ungrafted Shampoo & $5{\times}10^{-3}$ & 72.9 $\pm$ 0.1 & \\
Ungrafted Shampoo & $7{\times}10^{-3}$ & 74.5 $\pm$ 1.9 & pass\\
Ungrafted Shampoo & 0.01 & 73.9 $\pm$ 2.1 & \\
Ungrafted Shampoo & 0.015 & 74.5 $\pm$ 1.3 & pass\\
Ungrafted Shampoo & 0.02 & 73.0 $\pm$ 1.5 & \\
Ungrafted Shampoo & 0.03 & 74.4 $\pm$ 0.7 & pass\\
Ungrafted Shampoo & 0.05 & -- & diverged\\
Ungrafted Shampoo & 0.1 & -- & diverged\\
\midrule
Grafted Shampoo & $10^{-5}$ & 69.3 $\pm$ 2.1 & \\
Grafted Shampoo & $3{\times}10^{-5}$ & 68.9 $\pm$ 1.8 & \\
Grafted Shampoo & $10^{-4}$ & 69.2 $\pm$ 1.3 & \\
Grafted Shampoo & $3{\times}10^{-4}$ & 74.0 $\pm$ 1.7 & \\
Grafted Shampoo & $10^{-3}$ & 75.9 $\pm$ 0.6 & pass\\
Grafted Shampoo & $3{\times}10^{-3}$ & 73.9 $\pm$ 0.4 & \\
\midrule
Muon & $2{\times}10^{-4}$ & 72.6 $\pm$ 1.4 & \\
Muon & $5{\times}10^{-4}$ & 69.3 $\pm$ 2.6 & \\
Muon & $10^{-3}$ & 69.1 $\pm$ 1.7 & \\
Muon & $2{\times}10^{-3}$ & 71.5 $\pm$ 3.8 & \\
Muon & $5{\times}10^{-3}$ & 71.6 $\pm$ 1.4 & \\
Muon & 0.01 & 74.4 $\pm$ 2.2 & pass\\
Muon & 0.02 & 73.9 $\pm$ 0.4 & \\
Muon & 0.05 & 74.3 $\pm$ 2.9 & pass\\
\midrule
AdamW & $10^{-5}$ & 68.6 $\pm$ 1.6 & \\
AdamW & $3{\times}10^{-5}$ & 68.5 $\pm$ 1.3 & \\
AdamW & $10^{-4}$ & 68.9 $\pm$ 0.7 & \\
AdamW & $3{\times}10^{-4}$ & 72.7 $\pm$ 3.4 & \\
AdamW & $10^{-3}$ & 77.0 $\pm$ 0.4 & pass\\
AdamW & $3{\times}10^{-3}$ & 74.3 $\pm$ 0.9 & \\
\bottomrule
\end{tabular}

\end{center}
\end{table}

\begin{figure}[t]
\centering
\fig{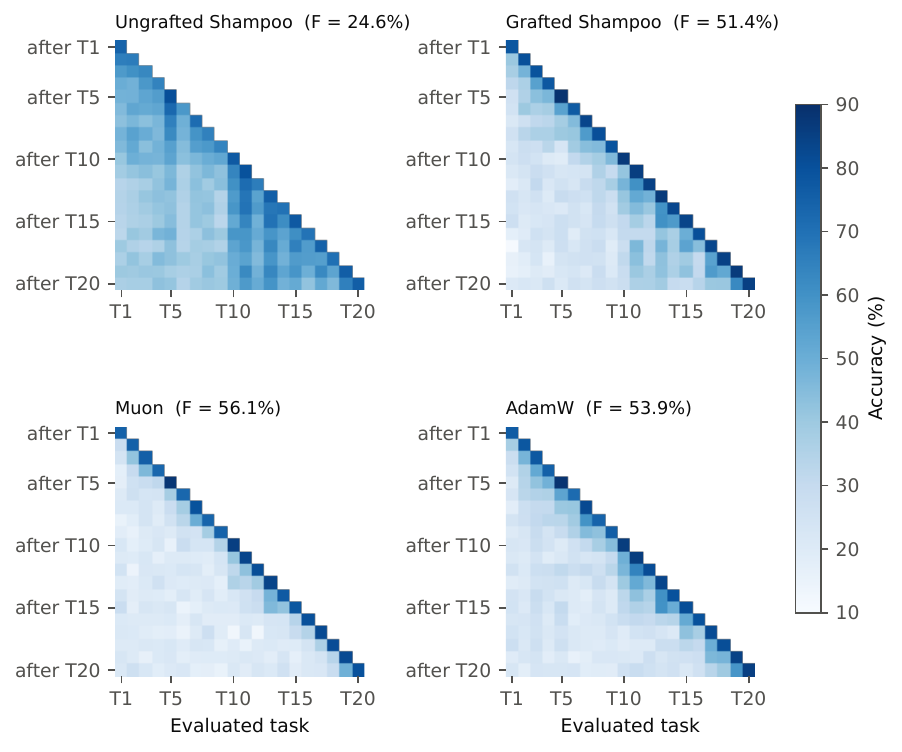}{0.6\textwidth}
\caption{\textbf{Accuracy matrices for the \resnet{} on Split \cifarHUN, twenty tasks of five classes.} Test accuracy (\%) on each task (columns) after training each task (rows), mean over three seeds; $\Forget$ is the final forgetting. Each optimizer is shown at its rate with the least forgetting, which for Ungrafted Shampoo is $\lr=3{\times}10^{-3}$, the shaded row of Table~\ref{tab:resnet}; at $\lr=7{\times}10^{-3}$, the rate of Figure~\ref{fig:Forget_scratch}, it forgets $31.1\%$.}
\label{fig:resnetacc}
\end{figure}

\begin{figure}[t]
\centering
\fig{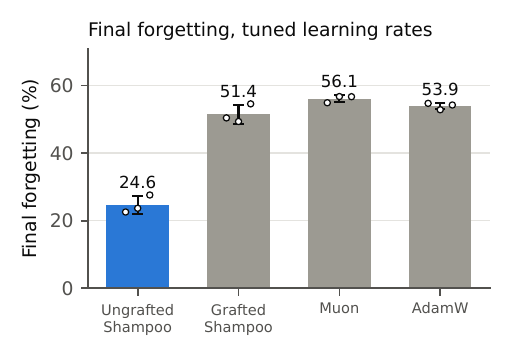}{0.36\textwidth}\hspace{0.04\textwidth}
\fig{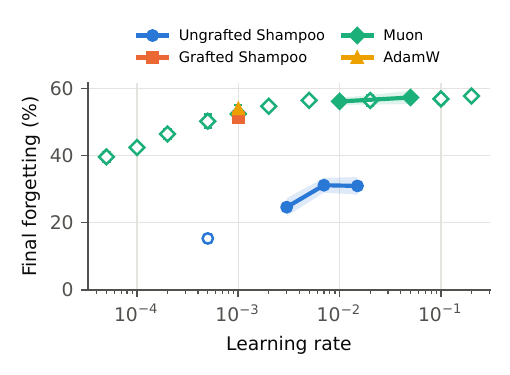}{0.36\textwidth}
\caption{\textbf{Forgetting of each optimizer for the \resnet{} on Split \cifarHUN, twenty tasks of five classes.} Left: final forgetting at each optimizer's rate with the least forgetting, with one dot per seed and the standard deviation as an error bar; for Ungrafted Shampoo this is $\lr=3{\times}10^{-3}$, the shaded row of Table~\ref{tab:resnet}. Right: final forgetting at every rate run on the full sequence, mean over three seeds with the standard deviation as a shaded band; hollow markers are additional rates with lower Task~1 accuracy.}
\label{fig:resnetbars}
\end{figure}

\begin{figure}[t]
\centering
\fig{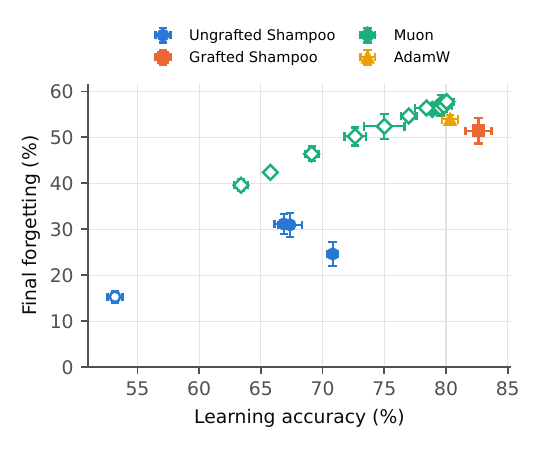}{0.4\textwidth}
\caption{\textbf{Forgetting against learning accuracy for the \resnet{} on Split \cifarHUN, twenty tasks of five classes.} Each point is one rate run on the full sequence, with final forgetting against learning accuracy, that is, the mean accuracy of each task directly after it is learned. Points show the mean over three seeds and error bars the standard deviation; unfilled markers are additional rates with lower Task~1 accuracy.}
\label{fig:resnetlearn}
\end{figure}

\paragraph{Results on the full sequence.} Table~\ref{tab:resnet} gives the selected learning rates, and Table~\ref{tab:resnetall} lists every rate run on the full sequence. Since Muon is selected only at the large rates $0.01$ and $0.05$ of its grid, we also ran it at every rate of its grid extended by $\{5{\times}10^{-5}\,,10^{-4}\,,0.1\,,0.2\}$, that is, at twelve rates over a $4{,}000$-fold range (Table~\ref{tab:resnetmuon}). Over this range, the learning accuracy of Muon lies between $63.4\%$ and $80.1\%$, and its forgetting between $39.6\%$ and $57.7\%$. Smaller Muon steps forget less only because they learn less: the chance-normalized forgetting stays between $91.7\%$ and $97.0\%$, and the final accuracy between $24.9\%$ and $26.0\%$. In contrast, Ungrafted Shampoo at $\lr=5{\times}10^{-4}$, which has a lower Task~1 accuracy, learns $53.2\%$ and forgets $15.3\%$, with a chance-normalized forgetting of $46.3\%$. Figure~\ref{fig:resnetacc} shows the accuracy matrices. The diagonals are comparable, with slightly lower values for Ungrafted Shampoo, but a column-by-column comparison shows a clear difference: under the baselines, the accuracy on each earlier task drops close to chance within a few tasks, whereas under Ungrafted Shampoo it stays well above chance until the end of the sequence. With twenty tasks, this difference is even more visible than in the MLP and ViT settings. Figure~\ref{fig:resnetbars} shows the main comparison and the forgetting of every stable learning rate. In Figure~\ref{fig:resnetlearn}, the rates of Muon form a curve in which lower learning accuracy comes with lower forgetting, and all points of Ungrafted Shampoo lie well below this curve. At a learning accuracy of about $70\%$, for example, Ungrafted Shampoo forgets $24.6\%$ and Muon $46.4\%$. The rows marked $^*$ in Table~\ref{tab:resnet} show one such matched pair.

\begin{table}[t]
\caption{\textbf{Learning-rate sweep for the \resnet on Split \cifarHUN, twenty tasks of five classes.} Final forgetting, final accuracy, and learning accuracy (\%), mean $\pm$ s.d.\ over three seeds, and the forgetting of each seed, for all candidate rates run on the full sequence. Shaded rows are the rates reported in Figure~\ref{fig:resnetbars}.}
\label{tab:resnetall}
\begin{center}\small
\begin{tabular}{llcccl}
\toprule
 & & Forgetting\,$\downarrow$ & \multicolumn{2}{c}{Accuracy\,$\uparrow$} & \\
\cmidrule(lr){3-3}\cmidrule(lr){4-5}
\textbf{Optimizer} & \textbf{lr} & \textbf{F} & \textbf{Final} & \textbf{Learn} & \textbf{F per seed}\\
\midrule
Ungrafted Shampoo & $5{\times}10^{-4}$ & 15.3 $\pm$ 1.3 & 38.7 $\pm$ 1.4 & 53.2 $\pm$ 0.6 & 15.0, 14.2, 16.7\\
\rowcolor{softpurple} Ungrafted Shampoo  & $3{\times}10^{-3}$ & 24.6 $\pm$ 2.6 & 47.4 $\pm$ 2.6 & 70.8 $\pm$ 0.4 & 22.6, 23.7, 27.6\\
Ungrafted Shampoo  & $7{\times}10^{-3}$ & 31.1 $\pm$ 2.2 & 37.3 $\pm$ 1.9 & 66.9 $\pm$ 0.8 & 33.6, 30.5, 29.3\\
Ungrafted Shampoo  & 0.015 & 30.9 $\pm$ 2.6 & 38.0 $\pm$ 2.7 & 67.4 $\pm$ 1.0 & 31.3, 33.4, 28.2\\
Ungrafted Shampoo  & 0.03 & -- & -- & -- & 3/3 diverged\\
\midrule
\rowcolor{softpurple}  Grafted Shampoo & $10^{-3}$ & 51.4 $\pm$ 2.8 & 33.8 $\pm$ 1.7 & 82.6 $\pm$ 1.0 & 50.4, 49.3, 54.6\\
\midrule
Muon & $5{\times}10^{-5}$ & 39.6 $\pm$ 1.3 & 25.8 $\pm$ 0.9 & 63.4 $\pm$ 0.6 & 39.9, 38.2, 40.7\\
Muon & $10^{-4}$ & 42.4 $\pm$ 0.6 & 25.5 $\pm$ 0.4 & 65.8 $\pm$ 0.3 & 42.6, 41.7, 42.8\\
Muon & $2{\times}10^{-4}$ & 46.4 $\pm$ 1.6 & 25.0 $\pm$ 1.0 & 69.1 $\pm$ 0.5 & 45.3, 45.8, 48.2\\
Muon & $5{\times}10^{-4}$ & 50.2 $\pm$ 2.0 & 24.9 $\pm$ 1.0 & 72.6 $\pm$ 0.9 & 50.4, 48.1, 52.1\\
Muon & $10^{-3}$ & 52.4 $\pm$ 2.7 & 25.2 $\pm$ 1.0 & 75.0 $\pm$ 1.6 & 49.3, 53.5, 54.3\\
Muon & $2{\times}10^{-3}$ & 54.7 $\pm$ 0.7 & 25.1 $\pm$ 0.2 & 77.0 $\pm$ 0.6 & 54.6, 54.0, 55.4\\
Muon & $5{\times}10^{-3}$ & 56.4 $\pm$ 0.5 & 24.8 $\pm$ 0.6 & 78.4 $\pm$ 0.9 & 56.0, 56.3, 56.9\\
\rowcolor{softpurple}  Muon & 0.01 & 56.1 $\pm$ 1.0 & 25.6 $\pm$ 1.1 & 78.9 $\pm$ 0.2 & 54.9, 56.7, 56.7\\
Muon & 0.02 & 56.4 $\pm$ 1.6 & 26.0 $\pm$ 1.3 & 79.5 $\pm$ 0.3 & 55.9, 55.1, 58.2\\
Muon & 0.05 & 57.3 $\pm$ 2.0 & 25.2 $\pm$ 1.5 & 79.6 $\pm$ 0.4 & 59.0, 55.1, 57.7\\
Muon & 0.1 & 56.9 $\pm$ 1.4 & 25.8 $\pm$ 0.7 & 79.8 $\pm$ 0.7 & 56.4, 55.8, 58.4\\
Muon & 0.2 & 57.7 $\pm$ 0.6 & 25.2 $\pm$ 1.1 & 80.1 $\pm$ 0.6 & 57.4, 57.3, 58.4\\
\midrule
\rowcolor{softpurple}  AdamW & $10^{-3}$ & 53.9 $\pm$ 1.0 & 29.1 $\pm$ 1.2 & 80.3 $\pm$ 0.6 & 54.7, 52.8, 54.2\\
\bottomrule
\end{tabular}

\end{center}
\end{table}

\begin{table}[t]
\caption{\textbf{Learning-rate sweep for Muon on the \resnet{}, Split \cifarHUN, twenty tasks of five classes.} Final forgetting (F), chance-normalized forgetting (norm.F), final accuracy, and learning accuracy (\%), mean over three seeds, for every rate run on the full sequence. Shaded rows are the rates reported in Table~\ref{tab:resnet}. Rows marked $^\dagger$ are additional rates with lower Task~1 accuracy, included as a robustness check.}
\label{tab:resnetmuon}
\begin{center}\small
\begin{tabular}{llcccc}
\toprule
 & & \multicolumn{2}{c}{Forgetting\,$\downarrow$} & \multicolumn{2}{c}{Accuracy\,$\uparrow$}\\
\cmidrule(lr){3-4}\cmidrule(l){5-6}
\textbf{Optimizer} & \textbf{lr} & \textbf{F} & \textbf{norm.F} & \textbf{Final} & \textbf{Learn}\\
\midrule
\multirow{12}{*}{Muon}
 &
$5{\times}10^{-5}$ $\dagger$ & $39.6$ & $91.7$ & $25.8$ & $63.4$\\
\rowcolor{softpurple} & $10^{-4}$ $\dagger$ & $42.4$ & $93.1$ & $25.5$ & $65.8$\\
\rowcolor{softpurple} & $2{\times}10^{-4}$ $\dagger$ & $46.4$ & $95.3$ & $25.0$ & $69.1$\\
& $5{\times}10^{-4}$ $\dagger$ & $50.2$ & $96.1$ & $25.0$ & $72.6$\\
& $10^{-3}$ $\dagger$ & $52.4$ & $96.1$ & $25.2$ & $75.0$\\
& $2{\times}10^{-3}$ $\dagger$ & $54.7$ & $96.5$ & $25.1$ & $77.0$\\
& $5{\times}10^{-3}$ $\dagger$ & $56.4$ & $97.0$ & $24.9$ & $78.4$\\
\rowcolor{softpurple} & $0.01$ & $56.1$ & $95.5$ & $25.6$ & $78.9$\\
& $0.02$ $\dagger$ & $56.4$ & $95.0$ & $26.0$ & $79.6$\\
\rowcolor{softpurple} & $0.05$ & $57.3$ & $96.7$ & $25.2$ & $79.6$\\
& $0.1$ $\dagger$ & $56.9$ & $95.3$ & $25.8$ & $79.9$\\
& $0.2$ $\dagger$ & $57.7$ & $96.4$ & $25.2$ & $80.1$\\
\bottomrule
\end{tabular}
\end{center}
\end{table}

\subsubsection{Ablations of the Optimizer State}
\label{app:resnet20}
This subsection gives the details of the \resnet{} ablations in Section~\ref{sec:state}, which follow the construction of Appendix~\ref{app:ablations}.

\begin{figure}[t]
\centering
\fig{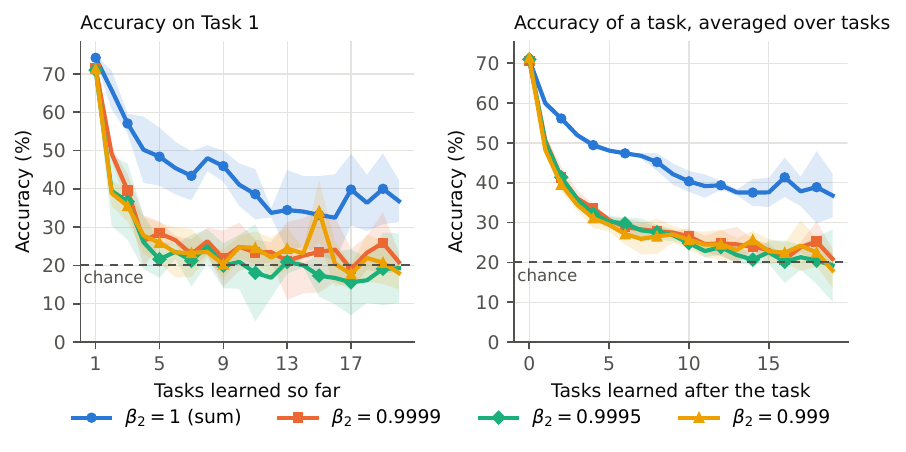}{0.8\textwidth}
\caption{\textbf{Sum versus EMA statistics for the \resnet{} on Split \cifarHUN, twenty tasks of five classes.} Ungrafted Shampoo at $\lr=3{\times}10^{-3}$ with summed statistics ($\beta_2=1$) and with EMA statistics for three values of $\beta_2$. Left: accuracy on Task~1 after each later task. Right: accuracy of a task as a function of the number of tasks learned after it, averaged over tasks. Curves show the mean over three seeds and shaded bands the standard deviation; the dashed line marks chance ($20\%$).}
\label{fig:retentionbeta}
\end{figure}

\paragraph{EMA statistics.} This ablation changes only $\beta_2$, with no grafting and no momentum. Table~\ref{tab:ablations} gives the results at $\lr=3{\times}10^{-3}$. With $\beta_2=0.999$ at $\lr=0.01$, all seeds diverge at step 513, shortly after preconditioning starts. With EMA, a gradient from $k$ steps ago enters the statistics with weight $\beta_2^k \approx e^{-k(1-\beta_2)}$, so its weight falls by a factor of $e$ every $1/(1-\beta_2)$ steps, and we call this number the ``time constant''. The time constant $1/(1-\beta_2)$ is about $10{,}000$, $2{,}000$, and $1{,}000$ steps for $\beta_2=0.9999$, $0.9995$, and $0.999$, so a task of about $2{,}000$ steps lasts about $0.2$, $1$, and $2$ time constants. By Proposition~\ref{cor:ema}, the contribution of a task that is not refreshed decays to about $e^{-0.2}$, $e^{-1}$, and $e^{-2}$ of its value by the end of the next task. Figure~\ref{fig:retentionbeta} shows the resulting retention curves. With every value of $\beta_2$, the accuracy of earlier tasks falls close to chance within a few tasks, and the three EMA curves nearly coincide, whereas with the sum it stays well above chance for the whole sequence. Within this range of $\beta_2$, a longer EMA memory does not recover the retention of the sum.
\paragraph{Scale of the sum with the geometry of EMA.} We use the construction of Appendix~\ref{app:ablations}, with $\beta_2=0.9999$ and all other settings as above. As Table~\ref{tab:ablations} shows, under this ablation at $\lr=3{\times}10^{-3}$, the model forgets $24.4\%\pm4.3\%$, about as much as with the sum ($24.6\%$) and much less than EMA alone ($41.0\%$), while the learning accuracy is almost unchanged. Its final accuracy is $46.8\%$, against $47.4\%$ for the sum and $31.5\%$ for EMA. As in the MLP setting (Appendix~\ref{app:ablations}), the scale of the sum alone recovers the retention of the sum, although the geometry still comes from EMA. In both settings, restoring the cumulative scale alone recovers most of the retention lost under EMA. Together with the isotropic reset, which removes the geometry and increases forgetting, this indicates that both channels contribute, but their relative weight depends on the intervention: the scale accounts for most of the additional forgetting of EMA, whereas removing the geometry alone increases forgetting from $1.4\%$ to $17.6\%$ on the \FMINST MLP (at $\lr=0.05$).

\subsection{Pretrained \gptTWO on a Sequence of Datasets}
\label{app:gpt2}
So far, we have examined three architectures trained from scratch, with different numbers of classes per task and different numbers of tasks; in all of them, each task uses classes from a single dataset. In this section, we change both of these conditions. First, we start from a pretrained model instead of training from scratch. Second, every task is a different text-classification dataset, with its own domain, label set, and number of classes. We fine-tune a pretrained \gptTWO model on this sequence and ask whether Ungrafted Shampoo still protects earlier tasks.

\paragraph{Data.} The five tasks are five text-classification datasets \citep{zhang2015character}, in the order Yelp, AG News, DBpedia, Amazon, and Yahoo Answers, which is the first task order of \citet{demasson2019episodic}. Each task uses all classes of its dataset. The classes are the review ratings of Yelp and Amazon (five classes each), the news topics of AG News (four classes), the Wikipedia entity types of DBpedia (fourteen classes), and the question topics of Yahoo Answers (ten classes). From the official splits of each dataset, we draw \(1{,}000\) training and \(500\) test samples per class. To isolate optimizer-dependent effects, we keep other sources of variation fixed whenever possible. In particular, all runs use the same subsampled dataset. As inputs, we use the review text (Yelp), the title and review text (Amazon), the article text (AG News), the title and abstract (DBpedia), the question title, question body, and best answer (Yahoo Answers) and tokenize them with the \gptTWO tokenizer and truncate or pad them to \(128\) tokens. We train every task for \(6\) epochs with batch size \(64\). Every run starts from the same pretrained weights and then trains on the five tasks in sequence. The seeds change only the initialization of the head, and the order of the minibatches.

\paragraph{Model.} We use the pretrained \gptTWO small model \citep{radford2019language} as the backbone, with approximately $124$M parameters, $12$ pre-LayerNorm transformer blocks, $12$ attention heads and width $768$. We represent a sequence by the final hidden state of its last non-padding token; each task has its own linear head on this representation, and the protocol is that of Section~\ref{app:details} and we do not use dropout.

\paragraph{Optimizers.} We use the optimizer settings from Appendix~\ref{app:details}, with some modifications. For both Shampoo variants, we set the damping to $\damp=10^{-4}$, refresh the inverse roots every $50$ steps starting from step $100$, and set the maximum preconditioner dimension to $3{,}072$. We split the token-embedding matrix into blocks of at most $3{,}072$ rows, each with its own factors $\StatL$ and $\StatR$, so Theorem~\ref{thm:persistent} applies to each block separately. Muon is applied to the weight matrices of the transformer blocks, while the remaining parameters are handled by AdamW.

\paragraph{Learning-rate grids.} The Task~1 accuracies are $50.5\%\pm3.3\%$ for Ungrafted Shampoo at $\lr=1.5{\times}10^{-3}$, $50.7\%$ for Muon at $\lr=10^{-3}$, $53.3\%$ for AdamW, and $53.5\%$ for Grafted Shampoo at $\lr=3{\times}10^{-5}$. Table~\ref{tab:gpt2all} lists every rate that runs on the full sequence: $\lr\in\{10^{-3}\,,1.5{\times}10^{-3}\}$ for Ungrafted Shampoo, $\lr\in\{10^{-3}\,,2{\times}10^{-3}\}$ for Muon, and $\lr=3{\times}10^{-5}$ for AdamW and Grafted Shampoo. In the main comparison, we use Ungrafted Shampoo at $\lr=1.5{\times}10^{-3}$, its best rate on Task~1, and Muon at the rate with less forgetting.

\begin{figure}[t]
\centering
\fig{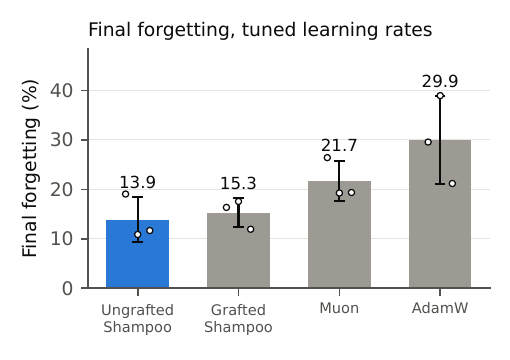}{0.4\textwidth}\hspace{0.04\textwidth}
\fig{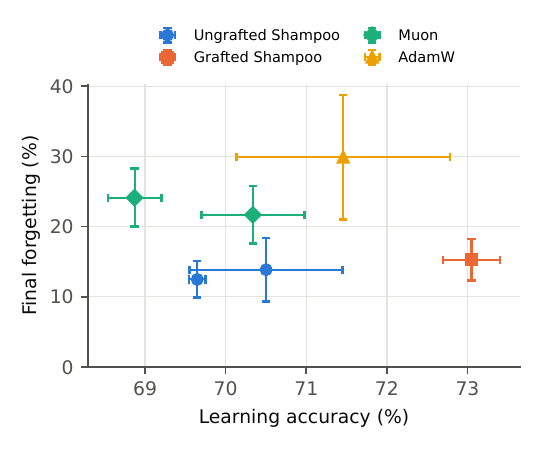}{0.4\textwidth}
\caption{\textbf{Forgetting of each optimizer for the pretrained \gptTWO{} on five text-classification datasets, one dataset per task.} Left: final forgetting at the rates of Table~\ref{tab:gpt2main}, with one dot per seed and the standard deviation as an error bar. Right: final forgetting against learning accuracy at every stable candidate rate; points show the mean over three seeds and error bars the standard deviation.}
\label{fig:gpt2}
\end{figure}

\begin{table}[t]
\centering
\caption{\textbf{Optimizer comparison for the pretrained GPT-2 on five text-classification datasets, one dataset per task.} Final forgetting, final accuracy, and learning accuracy (\%), mean $\pm$ s.d.\ over three seeds. Ungrafted Shampoo is shown at its stable rate with the most forgetting, and the baselines at their stable rate with the least forgetting.}
\label{tab:gpt2main} \small
\begin{tabular}{@{}lcccc@{}}
\toprule
 & & Forgetting\,$\downarrow$ & \multicolumn{2}{c}{Accuracy\,$\uparrow$}\\
\cmidrule(lr){3-3}\cmidrule(l){4-5}
\textbf{Optimizer} & \textbf{lr} & \textbf{F} & \textbf{Final} & \textbf{Learn}\\
\midrule
Ungrafted Shampoo & $1.5{\times}10^{-3}$ & \textbf{13.9 $\pm$ 4.5} & 59.4 $\pm$ 3.1 & 70.5 $\pm$ 0.9\\
Grafted Shampoo & $3{\times}10^{-5}$ & 15.3 $\pm$ 3.0 & 60.8 $\pm$ 2.0 & 73.1 $\pm$ 0.4\\
Muon & $10^{-3}$ & 21.7 $\pm$ 4.1 & 53.0 $\pm$ 3.9 & 70.3 $\pm$ 0.6\\
AdamW & $3{\times}10^{-5}$ & 29.9 $\pm$ 8.9 & 47.5 $\pm$ 8.3 & 71.5 $\pm$ 1.3\\
\bottomrule
\end{tabular}

\end{table}

\begin{figure}[t]
\centering
\fig{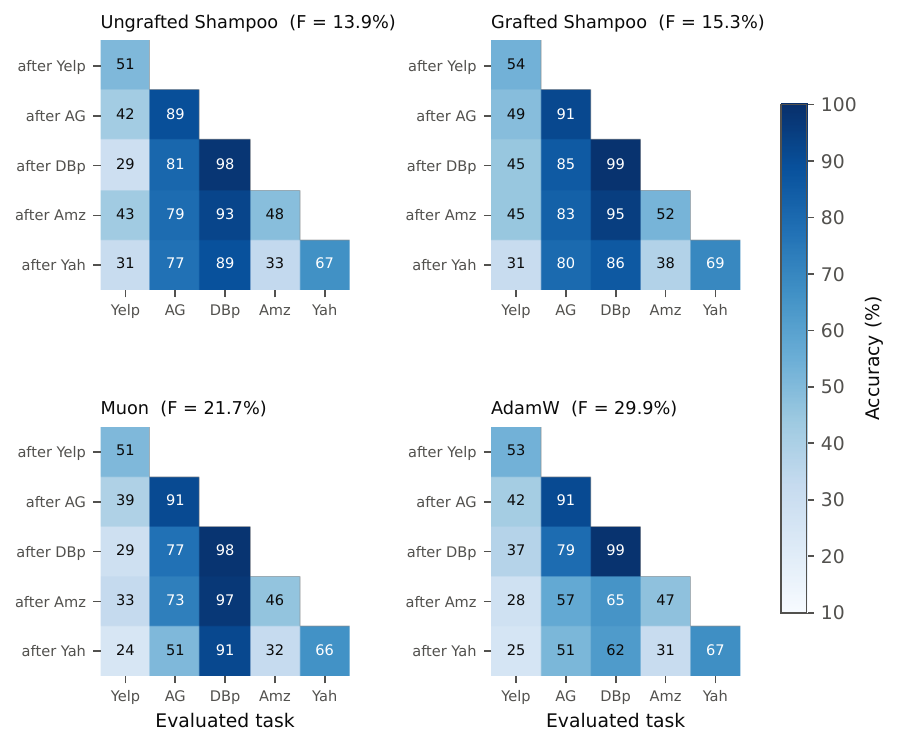}{0.5\textwidth}
\caption{\textbf{Accuracy matrices for the pretrained \gptTWO{} on five text-classification datasets, one dataset per task.} Test accuracy (\%) on each task (columns) after training each task (rows), mean over three seeds; $\Forget$ is the final forgetting. Each optimizer is shown at the rate reported in Table~\ref{tab:gpt2main}.}
\label{fig:gpt2mat}
\end{figure}

\paragraph{Results on the full sequence.} As Table~\ref{tab:gpt2main} and Figure~\ref{fig:gpt2} show, Ungrafted Shampoo forgets less than Muon and AdamW, while the three optimizers learn the new tasks almost equally well. It also ends with the highest final accuracy of the three. The most direct comparison is with Muon, which follows the direction of Shampoo without accumulated statistics (Section~\ref{sec:theory}). The two optimizers learn equally well, both on Task~1 and over the sequence, and Muon forgets about $1.6$ times as much, which is consistent with the protective role of accumulated optimizer statistics at comparable learning accuracy. 
Figure~\ref{fig:gpt2mat} shows the accuracy matrices. The diagonal entries are similar across optimizers, and the differences appear in the columns. The gap is largest on AG News, the task followed by the large DBpedia task. Its final accuracy is $77.1\%$ under Ungrafted Shampoo and $50.8\%$ under Muon. Both Shampoo variants and Muon retain DBpedia well, whereas AdamW loses much of it after training on Amazon, and the two review tasks, which are fine-grained and ordinal, start from low accuracy. For Ungrafted Shampoo, part of the accuracy that is lost on Yelp is recovered after training on Amazon, the other review task.

Unlike in the experiments trained from scratch, the gap between Grafted and Ungrafted Shampoo is small. Grafted Shampoo forgets $\GptSeqGraftF\%$ and learns slightly better ($\GptSeqGraftLearn\%$). It also forgets less than AdamW ($\GptSeqGraftF\%$ against $\GptSeqAdamF\%$), although its per-block step norm is set by AdamW. Grafted and Ungrafted Shampoo also differ in momentum and in the memory of their statistics (using EMA), so this comparison does not isolate the scale channel. In this fine-tuning setting, the Shampoo direction, even with EMA statistics, appears to carry much of the protection.

\begin{table}[H]
\centering
\caption{\textbf{Learning-rate sweep for \gptTWO, on five text-classification datasets, one dataset per task.} Final forgetting, final accuracy, and learning accuracy (\%), mean $\pm$ s.d.\ over three seeds, and the forgetting of each seed, for all candidate rates run on the full sequence. Shaded rows are the rates reported in Figure~\ref{fig:gpt2mat}.}
\label{tab:gpt2all} \small   
\begin{tabular}{llcccl}
\toprule
 & & Forgetting\,$\downarrow$ & \multicolumn{2}{c}{Accuracy\,$\uparrow$} & \\
\cmidrule(lr){3-3}\cmidrule(lr){4-5}
\textbf{Optimizer} & \textbf{lr} & \textbf{F} & \textbf{Final} & \textbf{Learn} & \textbf{F per seed}\\
\midrule
Ungrafted Shampoo & $10^{-3}$ & 12.5 $\pm$ 2.6 & 59.7 $\pm$ 2.0 & 69.6 $\pm$ 0.1 & 10.1, 12.1, 15.2\\
\rowcolor{softpurple} Ungrafted Shampoo & $1.5{\times}10^{-3}$ & 13.9 $\pm$ 4.5 & 59.4 $\pm$ 3.1 & 70.5 $\pm$ 0.9 & 19.1, 10.9, 11.7\\
\midrule
\rowcolor{softpurple} Grafted Shampoo & $3{\times}10^{-5}$ & 15.3 $\pm$ 3.0 & 60.8 $\pm$ 2.0 & 73.1 $\pm$ 0.4 & 16.4, 17.6, 11.9\\
\midrule
\rowcolor{softpurple} Muon & $10^{-3}$ & 21.7 $\pm$ 4.1 & 53.0 $\pm$ 3.9 & 70.3 $\pm$ 0.6 & 26.4, 19.3, 19.4\\
Muon & $2{\times}10^{-3}$ & 24.1 $\pm$ 4.1 & 49.6 $\pm$ 3.3 & 68.9 $\pm$ 0.3 & 27.1, 25.8, 19.4\\
\midrule
\rowcolor{softpurple} AdamW & $3{\times}10^{-5}$ & 29.9 $\pm$ 8.9 & 47.5 $\pm$ 8.3 & 71.5 $\pm$ 1.3 & 29.6, 38.9, 21.2\\
\bottomrule
\end{tabular}

\end{table}

\subsection{Compressed Statistics}
\label{app:lowrank}
In this section, we investigate how much
of Shampoo's accumulated matrix geometry is needed
to retain earlier tasks. Here, we describe the
compression procedure in more detail and report
additional results and memory requirements.

\paragraph{Construction.} For every Kronecker factor of dimension $d>512$, we maintain a sketch of $c$ leading eigenpairs
of the summed factor, with $c=128$ for MLP,
 ViT, and \resnet, and $c=256$ for
\gptTWO. The sketch and the exact trace are
updated at each optimization step. At each step, we combine the stored low-rank factor
with the new gradient contribution and retain the
leading eigenpairs of the resulting matrix, subject to the storage cap $c$. The exact trace is tracked separately, including the energy of discarded directions. At every refresh of the inverse roots, the active rank $r\le c$ is the smallest number of stored directions holding $90\%$ of the exact trace, or all stored directions are
used if this threshold cannot be reached. The remaining spectral mass is spread uniformly
as in Equation~\eqref{eq:lowrank}. Stored directions are never deleted when $r$ decreases. Factors with $d\le512$ and the merged vector parameters (preconditioned by one full matrix with exponent $1/2$) keep their exact statistics. All other settings, including the learning rates, damping, and the refresh schedule, are those of the corresponding full-state runs, and the training scripts are unchanged; only the preconditioner is modified. 

\paragraph{Additional results.} Forgetting of the three seeds, full / compressed: \cifarTEN MLP (mean $\pm$ s.d.) $1.32\pm0.12$ / $0.99\pm0.28$; \resnet $22.6, 23.7, 27.6$ / $22.6, 24.1, 23.3$; ViT $5.1, 4.0, 5.1$ / $5.4, 4.4, 4.7$; \gptTWO $19.1, 10.9, 11.7$ / $19.1, 10.5, 12.4$. On the ViT at the larger rate $\lr=5\times10^{-3}$, the compressed state forgets $8.2\%\pm3.4\%$, against $17.2\%\pm7.1\%$ for the full state.

\paragraph{Memory.} The compressed matrix factors are $15$ to $20$ times smaller than the full ones. The total optimizer state is then dominated by the exact statistics of the merged vector parameters: on the ViT, it is $290$\,MB against $549$\,MB for the full state, and on \gptTWO $2076$\,MB against $5490$\,MB, with the same accounting (factors and inverse roots in single precision, unpacked). On \gptTWO, the storage of $256$ directions is reached in the embedding matrices, where the $90\%$ threshold cannot be met, yet the protection is largely preserved. We did not optimize the implementation for speed.

\end{document}